\documentclass[12pt,a4paper]{article}
\usepackage[margin=25mm]{geometry}
\usepackage[T1]{fontenc}
\usepackage{lmodern,microtype,amsmath,amssymb,amsthm,mathtools,booktabs}
\usepackage[authoryear,round]{natbib}
\usepackage{xcolor,graphicx,hyperref}
\hypersetup{hidelinks}
\usepackage{setspace}
\usepackage{placeins}
\mathtoolsset{showonlyrefs=true}
\usepackage{authblk}

\newcommand{\mat}[1]{\mathbf{#1}}
\newcommand{\E}{\mathbb E}
\newcommand{\R}{\mathbb R}
\newcommand{\op}{\mathrm{op}}
\newcommand{\calE}{\mathcal E}
\newcommand{\pto}{\xrightarrow{p}}
\newcommand{\TV}{\mathrm{TV}}
\newcommand{\diag}{\operatorname{diag}}
\newcommand{\supp}{\operatorname{supp}}
\newtheorem{theorem}{Theorem}
\newtheorem{lemma}{Lemma}
\newtheorem{proposition}{Proposition}

\theoremstyle{definition}
\newtheorem{condition}{Condition}
\title{\Large Synthetic Outcome-Augmented Recursive Learning as a Checkpoint Ensemble: Optimal Weight Selection and Oracle Prediction}

\author[1]{Ruoyu Wang}
\author[2]{Qiushi Bu}
\author[2,\textdagger]{Zhonghua Liu}

\affil[1]{Department of Statistics and Data Science, Tsinghua University, Beijing, China}
\affil[2]{Department of Biostatistics, Columbia University, New York, NY, USA}

\date{}

\begin{document}

\maketitle
\pagenumbering{arabic}
\renewcommand{\thepage}{\arabic{page}}

\vspace{-4em}
\begin{center}
\small 
\textsuperscript{\textdagger}Correspondence: zl2509@cumc.columbia.edu
\end{center}
\vspace{-1em}

\begin{abstract}
	Recursive learning, which trains a model on synthetic data generated by the model itself, is an important training paradigm in machine learning. Understanding why and when such self-feedback improves model performance remains an intriguing challenge. To provide insights into this phenomenon, we consider recursive learning with least-squares gradient flow under a high-dimensional linear model. We show that, although synthetic outcomes generated by the model itself add no new measurements, they can improve prediction through implicit ensembling. Specifically, we derive an exact representation of the recursive predictor as a signed ensemble of predictions at different training times along the original training path. Combining these predictions can offset prediction errors and provide greater flexibility than selecting a single stopping time. Building on this representation, we propose Adaptively Weighted synthetic outcome-Augmented Recursive Ensembling (AWARE). The procedure jointly selects the weights assigned to predictions at different training times using a leave-one-out criterion. Under suitable conditions, we establish asymptotic prediction optimality of AWARE relative to the best bounded signed ensemble along the training path. Simulations and real-data analyses predicting B-cell and CD4 T-cell proportions from DNA methylation measurements demonstrate the predictive gains of AWARE.
\end{abstract}

{\small\textbf{Keywords}: Gradient flow; High-dimensional data; Model averaging; Prediction; Synthetic data\par}

\newpage
\setstretch{1.7}
\section{Introduction}\label{sec:introduction}

Recursive learning, which trains a model on synthetic data generated by the model itself, is an important training paradigm in machine learning and artificial intelligence (AI). Self-distillation uses this principle while retaining the model architecture \citep{furlanello2018,pareek2024}, and recursive generative training extends it to successive generations of synthetic data \citep{shumailov2024,gerstgrasser2024}. The recursive use of synthetic data generated from the trained model creates feedback between model training and data generation, which complicates our understanding of the role of synthetic data. Synthetic data generated by the model itself provide no new measurements, yet including them in training can either improve the model performance \citep{furlanello2018} or lead to model collapse \citep{shumailov2024}. These phenomena motivate two linked questions about the mechanism of recursive learning: what mechanism allows recursive learning to improve prediction, and how can we realize that improvement? 

\begin{figure}[!htbp]
\centering
\includegraphics[width=\linewidth]{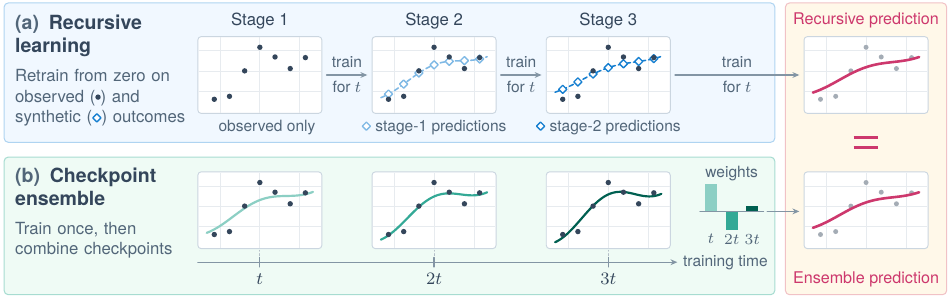}
\caption{Synthetic outcome-augmented recursive learning as a training-time ensemble. (a) Recursive learning in three stages. Each stage runs gradient flow from zero for the same time $t$: stage~1 on the observed outcomes, and stages~2 and~3 on a weighted combination of the observed outcomes and synthetic outcomes, which are the previous stage's predictions at the observed predictors. The synthetic outcomes receive weight $0.8$ in stage~2 and $0.5$ in stage~3. (b) A single gradient-flow run on the observed outcomes. Its checkpoints at times $t$, $2t$, and $3t$ are combined with weights $1.9$, $-1.3$, and $0.4$ (bars), which sum to one and are determined by the weights on the synthetic outcomes in (a). The recursive and ensemble predictions coincide at every value of the predictors (Theorem~\ref{thm:forward}). }\label{fig:recursive-ensemble-intro}
\end{figure}

We investigate these questions in multi-stage least-squares linear regression trained with gradient flow. At each stage, the current model generates synthetic outcomes on the observed predictors, and the next stage starts from zero using a weighted combination of those synthetic outcomes and the original outcomes. The procedure can be repeated multiple times. 
Our main insight is that recursive learning acts as implicit training-time or checkpoint ensembling \citep{huang2017,wang2021boost}. Specifically, a \emph{checkpoint} is the fitted model at a specified time along the training path. We show that the output of the synthetic outcome-augmented recursive learning can be represented as a weighted average of different checkpoints in least-squares linear regression trained with gradient flow (Figure~\ref{fig:recursive-ensemble-intro}). 
In gradient flow training, one checkpoint links the amount of fitting across all sample eigenvalue directions. Different checkpoints can have complementary prediction errors, while a weighted average of them can potentially reduce the prediction error by offsetting prediction errors and exploring a larger model space. We demonstrate the advantage of checkpoint ensembling over checkpoint selection through some specific examples. These insights explain how synthetic outcomes can improve prediction without new measurements.

Building on the above representation, we propose \emph{Adaptively Weighted synthetic outcome-Augmented Recursive Ensembling} (AWARE). AWARE jointly selects checkpoint weights through a convex leave-one-out criterion and recovers the perturbed ensemble exactly as a finite recursive learning procedure. We establish the asymptotic prediction optimality of AWARE within a class of bounded signed ensembles: its risk approaches the best risk in this class. Simulation studies and real-data analyses predicting B-cell and CD4 T-cell proportions from DNA methylation measurements show when AWARE predicts better than checkpoint selection. Its gains are largest when the signal lies in directions that gradient flow fits slowly, or when selection is limited by its grid of training times or by the training horizon; otherwise the two methods have similar risk, and AWARE is sometimes worse.

\subsection{Related Literature}\label{sec:related-literature}
We relate AWARE to self-distillation and checkpoint ensembling, statistical model averaging, and recursive learning with additional data or supervision.

\paragraph{Self-distillation, checkpoint ensembles, and early stopping.}
Knowledge distillation transfers a teacher's predictions to a student \citep{hinton2015}, and students with the same architecture can outperform their teachers \citep{furlanello2018}. Explanations include instance-specific regularization and label smoothing \citep{zhang_sabuncu2020}, as well as the implicit combination of complementary features under a multi-view model \citep{allenzhu2023}.
Regression analyses show that repeated self-distillation can strengthen regularization \citep{mobahi2020}, while retaining the original outcomes moderates this effect and permits real mixing weights selected by stagewise validation \citep{borup2021}. \citet{pareek2024} characterize gains from repeated ridge distillation and exploit a quadratic reparameterization for validation-based tuning; \citet{dang2026} develop consistent generalized-cross-validation tuning for unconstrained ridge mixing at a fixed penalty. Our analysis gives an exact ensemble interpretation in least-squares gradient flow: for each observed sample, every finite recursive predictor is a signed combination of checkpoints on the original training path. This identity links recursive stage weights to checkpoint weights and expresses predictive gains through the cross-products of checkpoint errors.

Explicit checkpoint ensembles also combine predictions along a training trajectory. Snapshot Ensembles \citep{huang2017} average neural-network predictions obtained with a cyclic learning-rate schedule. \citet{wang2021boost} adaptively reweight training observations and assign checkpoint weights from training errors, with a decreasing bound on empirical exponential loss. Early stopping has a spectral interpretation in least squares \citep{ali}, and \citet{patil} study cross-validation along gradient-descent trajectories. \citet{dong2019} connect distillation to direction-dependent convergence rates and develop label refinement that can improve on early stopping. AWARE connects these ideas by jointly estimating signed checkpoint weights and recovering a finite recursive procedure. Under certain conditions, the fitted predictor improves on every checkpoint selection rule on the fixed training-time interval with probability tending to one; the improvement can come from extrapolating the training path beyond the end of that interval.

\paragraph{Model averaging and prediction guarantees.}
AWARE's weight selection builds on statistical model averaging. \citet{hansen2007} establishes asymptotic optimality of Mallows averaging for least-squares fits with different predictor sets, and \citet{wan2010} extend the analysis to nonnested candidates and continuous simplex weights. \citet{hansenracine2012} select weights through a quadratic jackknife criterion; for high-dimensional linear regression, \citet{ando2014} establish loss-ratio optimality of delete-one cross-validation with nonnegative hypercube weights. AWARE instead indexes its candidates by training time along a single gradient-flow path. Leave-one-out residual cross-products estimate interactions among checkpoint errors, and a convex quadratic criterion selects the weights jointly. Theoretical analysis establishes the prediction optimality of AWARE.

\paragraph{Recursive learning with additional data or supervision.}
Other recursive learning schemes draw on additional covariates or supervision. \citet{wu2026} study fresh covariates labeled by the current estimator, characterize denoising and signal forgetting, and use iterated generalized cross-validation to select regularization and the number of iterations. \citet{wei2021} analyze self-training on unlabeled data through neighborhood expansion and input-consistency regularization, while STaR \citep{zelikman2022} generates reasoning traces and uses given correct answers to filter and refine them. Related studies examine model collapse \citep{shumailov2024}, accumulation of real and synthetic data \citep{gerstgrasser2024}, asymptotic recursive estimation \citep{dey2024}, and weighting new real observations with synthetic observations \citep{he2026}. Our recursion keeps the same observed predictors and original outcomes available at every stage. It therefore isolates the predictive gains from combining fits to the same observations and connects those gains to adaptive checkpoint weighting.

\subsection{Our Contributions}\label{sec:contributions}
We establish a connection between the predictive gains of recursive learning and checkpoint ensembling, and leverage this connection to develop AWARE. Our contributions are threefold.

\begin{enumerate}
	\item \textbf{Exact ensemble representation and recursive recovery.}
	We establish a precise connection between synthetic outcome-augmented recursive learning and checkpoint ensembling for linear models trained by least-squares gradient flow. Specifically, we show that every finite-stage recursive predictor can be represented exactly as a signed ensemble of checkpoints along the original training path (Theorem~\ref{thm:forward}). Conversely, on regular checkpoint grids, we develop a constructive recovery procedure, together with an observable perturbation, that recovers feasible ensembles exactly under the recovery condition and to arbitrary accuracy otherwise (Theorem~\ref{thm:forward} and Proposition~\ref{prop:perturb}). We further show that checkpoint ensembling can improve over optimal checkpoint selection in terms of prediction errors in various settings. These results provide theoretical explanations for why recursive learning can improve prediction even though synthetic outcomes generated by the model itself introduce no new measurements.
	
	\item \textbf{Joint leave-one-out weighting and recursive implementation.}
	Motivated by the ensemble representation, we propose AWARE, which adaptively selects checkpoint weights along the original gradient-flow path by minimizing a joint convex leave-one-out criterion. The weights are constrained to sum to one and satisfy an absolute-sum bound, allowing signed combinations while controlling error amplification. The leave-one-out residual cross-products account for interactions among checkpoint prediction errors, while the common noise term remains constant over the feasible weight class. Consequently, weight optimization requires neither the population second-moment matrix nor the noise variance. Combined with the recursive recovery procedure, AWARE provides a practical approach to realizing the predictive gains of checkpoint ensembling through recursive learning.
	
	\item \textbf{Oracle optimality and gains over checkpoint selection.}
	We establish the prediction optimality of AWARE over the class of bounded signed ensembles on a fixed training interval. Our theoretical guarantee applies to the fitted recursive predictor under random design with a possibly nonzero mean and an unknown, potentially singular population covariance, and jointly accounts for weight estimation, numerical approximation, grid refinement, and recursive recovery. Under additional conditions, we further show that AWARE achieves better prediction performance than any single-checkpoint selection rule on the interval with probability tending to one. Simulations and two real-data analyses show that the gains over checkpoint selection are largest when the signal lies in directions with small eigenvalues or when selection is limited by its time grid or training horizon.
\end{enumerate}

Section~\ref{sec:synthetic-averaging} establishes the ensemble representation, Section~\ref{sec:weight-estimator} introduces AWARE, and Section~\ref{sec:continuous-weights} gives its theoretical guarantees. Section~\ref{sec:numerics} reports simulations and Section~\ref{sec:real-data}  applies the proposed procedure to predict B-cell and CD4 T-cell proportions using ADNI data. All proofs are provided in the Supplementary Material.

\paragraph{Notation}
Let $n$ and $p$ denote the sample size and the number of covariates. The vectors $\boldsymbol{1}$ and $\boldsymbol{0}$ have all entries equal to one and zero, respectively; $\boldsymbol{e}_k$ is the $k$th coordinate vector, and $\mat I_d$ is the $d\times d$ identity matrix. Their dimensions are determined by context. The indicator of a set or event $A$ is $\mathbf1_A$. A dot denotes differentiation with respect to time, and $\pto$ denotes convergence in probability.
For vectors, $\|\cdot\|$ is the Euclidean norm and $\|\cdot\|_1$ is the absolute-sum norm. We fix a finite time horizon $T>0$; suprema and infima over time are taken over $[0,T]$ unless stated otherwise. For a scalar random variable $U$, write
$\|U\|_{\psi_2}=\inf\{a>0:\E\exp(U^2/a^2)\le2\}$.
The constants $K_Z$ and $K_\varepsilon$ are positive and do not depend on $n$ or $p$.

\section[Synthetic Outcome-Augmented Recursive Learning Is an Implicit Checkpoint Ensemble]{Synthetic Outcome-Augmented Recursive Learning Is an Implicit Checkpoint Ensemble}\label{sec:synthetic-averaging}
In this section, we define the recursive procedure, identify its equivalent checkpoint ensemble, and compare the ensemble oracle risk with that of the best checkpoint.

\subsection{Model, Gradient Flow, and Synthetic Outcome-Augmented Recursive Learning}\label{sec:model-flow}
We consider the linear model
\begin{equation}\label{eq:model}
	\boldsymbol{Y}=\mat X\boldsymbol{\beta}_*+\boldsymbol{\varepsilon},
\end{equation}
where $\mat X\in\R^{n\times p}$, $\boldsymbol{Y}=(Y_i)_{i=1}^n,\boldsymbol{\varepsilon}=(\varepsilon_i)_{i=1}^n\in\R^n$, and $\boldsymbol{\beta}_*\in\R^p$ are the predictor matrix, outcome vector, error vector, and regression coefficient vector, respectively. Assume $\mat X=\mat Z\mat C_n^{1/2}$ for some random matrix $\mat Z$ satisfying the condition introduced below. Let $\boldsymbol{X}_i^\top$ and $\boldsymbol{Z}_i^\top$ be the $i$th row of $\mat X$ and $\mat Z$, respectively. Write $Z_{ij}$ for the $j$th coordinate of $\boldsymbol{Z}_i$, equivalently the $(i,j)$ entry of $\mat Z$.
Both $\mat C_n$ and $\boldsymbol{\beta}_*$ may vary with $n$, and $\mat C_n$ may be singular. We impose the following conditions on $\boldsymbol{\varepsilon}$, $\mat Z$, $\mat C_n$, and $\boldsymbol{\beta}_*$.

\begin{condition}\label{cond:model}
\emph{(a) Sub-Gaussian sampling.} The rows $\boldsymbol{Z}_i^\top$ of $\mat Z$ are independent and identically distributed, with
\begin{equation}\label{eq:subgaussian-design}
 \operatorname{Cov}(\boldsymbol{Z}_i)=\mat I_p,\qquad
 \|\boldsymbol{u}^\top\boldsymbol{Z}_i\|_{\psi_2}\le K_Z\|\boldsymbol{u}\|
 \quad\text{for every }\boldsymbol{u}\in\R^p.
\end{equation}
The errors are independent and identically distributed, independently of $\mat Z$, and satisfy
$\E\varepsilon_i=0$, $\E\varepsilon_i^2=\sigma^2>0$,
$\|\varepsilon_i\|_{\psi_2}\le K_\varepsilon\sigma$.

\emph{(b) Asymptotic bounds.} For fixed finite constants $C,B$ and fixed noise variance $\sigma^2$,
$p/n\to\gamma\in(0,\infty)$, $0\preceq\mat C_n\preceq C\mat I_p$, and
$\|\boldsymbol{\beta}_*\|\le B$.
\end{condition}
Write $\boldsymbol{m}_n=\E\boldsymbol{X}_i$. Then $\operatorname{Cov}(\boldsymbol{X}_i)=\mat C_n$, and prediction risk is governed by the second-moment matrix
$\mat R_n=\E\boldsymbol{X}_i\boldsymbol{X}_i^\top
 =\mat C_n+\boldsymbol{m}_n\boldsymbol{m}_n^\top$,
which equals $\mat C_n$ when the covariates have mean zero. For a $p$-dimensional vector $\boldsymbol{b}$, write $\|\boldsymbol{b}\|_{\mat R_n}^2=\boldsymbol{b}^\top\mat R_n\boldsymbol{b}$.

The linear model \eqref{eq:model} is widely studied in statistical analysis. Standard regularization methods, including ridge regression and the lasso, define estimators by minimizing penalized least-squares objectives \citep{hoerl1970,tibshirani1996}. In gradient-based machine learning, the training dynamics also influence the statistical properties of the fitted predictor: stopping before convergence can provide regularization without an explicit penalty \citep{yao2007}. Moreover, the optimization algorithm can induce an implicit bias by favoring particular solutions among multiple minimizers of the same training objective \citep{gunasekar2018}. To study the statistical implications of training dynamics in a tractable setting, we consider least-squares gradient flow for the linear model \citep{ali}.

Gradient flow is the continuous-time counterpart of gradient descent, in which the parameter evolves according to the negative gradient of the loss. It is obtained by letting the step size tend to zero while keeping elapsed time, defined as the step size multiplied by the number of updates, fixed. This continuous-time formulation facilitates theoretical analysis. For least-squares regression, training time controls the extent of fitting along the eigendirections of the sample second-moment matrix, so early stopping acts as a form of implicit regularization \citep{ali}.

Let $\mat S=\mat X^\top\mat X/n$ and $\mat H=\mat X\mat X^\top/n$. We use $\mu_j$ for population eigenvalues and $\widehat{\mu}_j$ for the eigenvalues of $\mat S$. Write $\mat S=\mat U\diag(\widehat{\mu}_j)\mat U^\top$, where $\mat U=(\boldsymbol{U}_1,\ldots,\boldsymbol{U}_p)$ is orthogonal. For a scalar function $f$, write $f(\mat S)=\mat U\diag(f(\widehat{\mu}_j))\mat U^\top$. Define $g_t(\mu)=(1-e^{-t\mu})/\mu$ for $\mu>0$, $g_t(0)=t$, and $h_t(\mu)=\mu g_t(\mu)=1-e^{-t\mu}$.
Gradient flow for the loss $\|\boldsymbol{Y}-\mat X\boldsymbol{\beta}\|^2/(2n)$, started at zero, is \citep{ali}
\begin{equation}\label{eq:flow}
 \dot{\widehat{\boldsymbol{\beta}}}_t=\mat X^\top(\boldsymbol{Y}-\mat X\widehat{\boldsymbol{\beta}}_t)/n,
 \quad \widehat{\boldsymbol{\beta}}_0=\boldsymbol{0},
 \quad \widehat{\boldsymbol{\beta}}_t=g_t(\mat S)\mat X^\top\boldsymbol{Y}/n.
\end{equation}
We call $\widehat{\boldsymbol{\beta}}_t$ the \emph{checkpoint at time $t$}. Its component along the eigenvector $\boldsymbol{U}_j$ is that of the minimum-norm least-squares solution multiplied by $h_t(\widehat{\mu}_j)=1-e^{-t\widehat{\mu}_j}$. Training time therefore controls how far each direction is fitted: directions with large eigenvalues are fitted early and those with small eigenvalues late, so that early stopping acts as implicit regularization \citep{ali}.

We evaluate an estimator $\widehat{\boldsymbol{\beta}}$ by its \emph{excess risk}. For a new observation $(\boldsymbol{X}^{\rm new},Y^{\rm new})$ drawn independently from the distribution of the training data,
\begin{equation}\label{eq:risk}
	\begin{aligned}
		\calE_n(\widehat{\boldsymbol{\beta}})
		&:=
		\E\!\left[(Y^{\rm new} - \boldsymbol{X}^{\rm new\top}\widehat{\boldsymbol{\beta}})^2
		\mid\mat X,\boldsymbol{Y},\widehat{\boldsymbol{\beta}}\right]
		-
		\E\!\left[(Y^{\rm new} - \boldsymbol{X}^{\rm new\top}\boldsymbol{\beta}_*)^2
		\mid\mat X,\boldsymbol{Y},\widehat{\boldsymbol{\beta}}\right]
		\\
		&=\E\!\left[\{\boldsymbol{X}^{\rm new\top}(\widehat{\boldsymbol{\beta}}-\boldsymbol{\beta}_*)\}^2
		\mid\mat X,\boldsymbol{Y},\widehat{\boldsymbol{\beta}}\right]
		=\|\widehat{\boldsymbol{\beta}}-\boldsymbol{\beta}_*\|_{\mat R_n}^2.
	\end{aligned}
\end{equation}
This is the expected squared prediction error of $\widehat{\boldsymbol{\beta}}$, given the training data, in excess of the noise variance $\sigma^2$. Throughout, ``risk'' means this excess risk, and we write $\calE_n(t)=\calE_n(\widehat{\boldsymbol{\beta}}_t)$.

Next, we introduce the synthetic outcome-augmented recursive learning procedure.
The recursive procedure has $K\ge1$ stages. Stage~1 is an ordinary gradient-flow fit. Each later stage uses the preceding fit to generate synthetic outcomes at the original predictors, mixes them with the original outcomes, and trains again from zero on the mixed outcomes. For stage durations $\tau_1,\ldots,\tau_K>0$ and real stage weights $\xi_2,\ldots,\xi_K$, define
\begin{align}\label{eq:cascade}
 \widehat{\boldsymbol{\beta}}^{(1)}&=\widehat{\boldsymbol{\beta}}_{\tau_1},\qquad
 \widehat{\boldsymbol{y}}_{k-1}=\mat X\widehat{\boldsymbol{\beta}}^{(k-1)},\nonumber\\
 \widetilde{\boldsymbol{Y}}_k&=(1-\xi_k)\boldsymbol{Y}+\xi_k\mat X\widehat{\boldsymbol{\beta}}^{(k-1)},\qquad
 \widehat{\boldsymbol{\beta}}^{(k)}=g_{\tau_k}(\mat S)\mat X^\top\widetilde{\boldsymbol{Y}}_k/n,
\end{align}
for $k=2,\ldots,K$. Here $\widehat{\boldsymbol{y}}_{k-1}$ are the synthetic outcomes, $\widetilde{\boldsymbol{Y}}_k$ the mixed outcomes, and $\widehat{\boldsymbol{\beta}}^{(k)}$ the output of stage $k$. We refer to this procedure as a \emph{cascade}.
Equivalently, stage $k\ge2$ runs gradient flow from zero for duration $\tau_k$ on the weighted objective
\begin{equation}\label{eq:weighted-synthetic-loss}
 \mathcal L_k(\boldsymbol{\beta})=\frac{1-\xi_k}{2n}\|\boldsymbol{Y}-\mat X\boldsymbol{\beta}\|^2
       +\frac{\xi_k}{2n}\|\widehat{\boldsymbol{y}}_{k-1}-\mat X\boldsymbol{\beta}\|^2,
\end{equation}
in which $\xi_k$ is the weight on the synthetic outcomes.

\subsection{Ensembles of Checkpoints and Equivalence Between Recursive Learning and Checkpoint Ensembling}\label{sec:checkpoint-ensembles}
A checkpoint ensemble combines the checkpoints at several training times. For checkpoint times $t_1,\ldots,t_K\in[0,T]$ and weights $\boldsymbol{w}=(w_1,\ldots,w_K)^\top$ summing to one, the checkpoint ensemble coefficient is
\[
 \widehat{\boldsymbol{\beta}}_{\boldsymbol{w}}=\sum_{k=1}^K w_k\widehat{\boldsymbol{\beta}}_{t_k},
\]
so its prediction is the weighted average of the checkpoint predictions. Nonnegative weights give a convex average; allowing negative weights gives a \emph{signed} ensemble. Selecting a single checkpoint is the special case in which one weight equals one and the others are zero.

We call the set of checkpoint times the \emph{dictionary}, and a dictionary of equally spaced times $t_k=kt$, $t>0$, a \emph{regular grid}. We use $K$ for both the number of stages and the number of checkpoints because, as shown next, a $K$-checkpoint ensemble on a regular grid satisfying the recovery condition corresponds to a $K$-stage recursive learning procedure.

\subsection{Equivalence and Recovery}\label{sec:equivalence-recovery}
We next show that recursive learning produces a checkpoint ensemble and give a sufficient condition for exact recovery of a recursive learning procedure from a checkpoint ensemble on a regular grid.

A two-stage recursive learning procedure shows the mechanism. Substituting the first stage into the second in \eqref{eq:cascade} gives
\[
 \widehat{\boldsymbol{\beta}}^{(2)}
 =\widehat{\boldsymbol{\beta}}_{\tau_2}
  +\xi_2\bigl(\widehat{\boldsymbol{\beta}}_{\tau_1}-\widehat{\boldsymbol{\beta}}_{\tau_1+\tau_2}\bigr),
\]
a combination of three checkpoints on the original path, with weights $1$, $\xi_2$, and $-\xi_2$ that sum to one. The weights $\xi_2$ and $-\xi_2$ have opposite signs when $\xi_2\ne0$, which is why we allow ensembles with negative weights.


For the general statement, we record an ensemble by the weight it places on each training time. Write $\nu=\sum_j w_j\delta_{u_j}$ for the ensemble with weight $w_j$ on the checkpoint at time $u_j\ge0$, where $\delta_u$ is unit mass at $u$; then $\int\widehat{\boldsymbol{\beta}}_u\,d\nu(u)=\sum_j w_j\widehat{\boldsymbol{\beta}}_{u_j}$. The mass of $\nu$ is $\sum_j w_j$, and its total variation $\|\nu\|_{\TV}$ is the sum of the absolute weights after weights at equal times have been combined. For $a\in\mathbb R$, let $\mathsf T_a\nu$ denote $\nu$ with every time shifted by $a$.

\begin{theorem}[Equivalence and recovery]\label{thm:forward}
The following hold for the recursive learning procedure \eqref{eq:cascade} and any data $(\mat X,\boldsymbol{Y})$.

\emph{(i) Forward representation.} Define
\begin{equation}\label{eq:measure}
 \nu_1=\delta_{\tau_1},\qquad\nu_k=\delta_{\tau_k}+\xi_k(\nu_{k-1}-\mathsf T_{\tau_k}\nu_{k-1}),\quad 2\le k\le K.
\end{equation}
For $1\le k\le K$, the measure $\nu_k$ has mass one, is supported on nonempty subset sums of $\tau_1,\ldots,\tau_k$, and
\begin{equation}\label{eq:forward}
 \widehat{\boldsymbol{\beta}}^{(k)}=\int\widehat{\boldsymbol{\beta}}_u\,d\nu_k(u).
\end{equation}
All checkpoint times in the average are at most $\sum_{j=1}^k\tau_j$, and
$\|\nu_k\|_{\TV}\le1+2|\xi_k|\|\nu_{k-1}\|_{\TV}$ for $2\le k\le K$.

\emph{(ii) Recovery on a regular grid.} Let $t_k=kt$ for $k=1,\ldots,K$ and $t>0$. Suppose $\boldsymbol{w}=(w_1,\ldots,w_K)^\top$ satisfies $\boldsymbol{1}^\top\boldsymbol{w}=1$ and $w_K\ne0$. Define
\begin{equation}\label{eq:moments}
 M_j(\boldsymbol{w})=\sum_{k=j}^K\binom{k-1}{j-1}w_k,\qquad 1\le j\le K.
\end{equation}
If the \emph{recovery condition} $M_j(\boldsymbol{w})\ne0$ for every $j=1,\ldots,K$ holds, then $\widehat{\boldsymbol{\beta}}_{\boldsymbol{w}}$ is the output of the $K$-stage recursive learning procedure with $\tau_1=\cdots=\tau_K=t$ and
\begin{equation}\label{eq:recover}
 \xi_{K-j+1}=-M_{j+1}(\boldsymbol{w})/M_j(\boldsymbol{w}),\qquad1\le j<K.
\end{equation}
\end{theorem}
The proof is in Supplementary Section~\ref{supp:proof-thm:forward}. Part (i) represents each stage as an ensemble on the original path, with all checkpoints in $[0,T]$ if $\sum_{j=1}^K\tau_j\le T$. Under the recovery condition in part (ii), the stage weights are explicit ratios of the binomial moments $M_j(\boldsymbol{w})$. Convex weights with $w_K>0$ always satisfy the recovery condition.

\paragraph{Signed weights and recovery.}
Signed weights need not satisfy the recovery condition, but a small adjustment restores it. We work with weights of bounded absolute sum: for $M\ge1$, define the compact convex class
\begin{equation}\label{eq:weightclass}
 \mathcal W_{K,M}=\{\boldsymbol{w}\in\R^K:\boldsymbol{1}^\top\boldsymbol{w}=1,\ \|\boldsymbol{w}\|_1\le M\}.
\end{equation}
For $M=1$ the weights are convex. For $M>1$ negative weights are allowed, and $M$ limits how much a signed combination can amplify the errors of individual checkpoints. The next proposition shows that moving a small amount of weight to the last checkpoint yields weights in $\mathcal W_{K,M}$ that satisfy the recovery condition.

\begin{proposition}[Recovery after perturbation]\label{prop:perturb}
On a regular grid $t_k=kt$ with $t>0$, for $\boldsymbol{w}\in\mathcal W_{K,M}$ and $0<\rho<1$, consider
\begin{equation}\label{eq:perturb}
 \widetilde{\boldsymbol{w}}=(1-\alpha)\boldsymbol{w}+\alpha\boldsymbol{e}_K,
 \qquad\alpha\in\{\rho,\rho/2,\ldots,\rho/K\},
\end{equation}
where $\boldsymbol{e}_K$ is the last coordinate vector. At least one candidate has every $M_j(\widetilde{\boldsymbol{w}})\ne0$. All candidates satisfy
$\|\widetilde{\boldsymbol{w}}-\boldsymbol{w}\|_1\le\rho(M+1)$.
\end{proposition}
The proof of Proposition~\ref{prop:perturb} is in Supplementary Section~\ref{supp:proof-prop:perturb}. On a regular grid, every feasible weight vector can thus be approximated arbitrarily closely by feasible weights satisfying the recovery condition.

\subsection{How Ensembling Can Improve Prediction}\label{sec:time-advantage}
This section studies how much an ensemble can gain over a single checkpoint. For weights summing to one, write the excess risk as
\begin{equation}\label{eq:signal-loss}
 \calE_n(\boldsymbol{w}):=\calE_n(\widehat{\boldsymbol{\beta}}_{\boldsymbol{w}})
 =\|\widehat{\boldsymbol{\beta}}_{\boldsymbol{w}}-\boldsymbol{\beta}_*\|_{\mat R_n}^2.
\end{equation}
The smallest risk attainable on a given dictionary, and weights attaining it, are
\begin{equation}\label{eq:finite-oracle}
 \mathcal L_n^{\rm or}=\min_{\boldsymbol{w}\in\mathcal W_{K,M}}\calE_n(\boldsymbol{w}),\qquad
 \boldsymbol{w}_n^*\in\mathop{\arg\min}_{\boldsymbol{w}\in\mathcal W_{K,M}}\calE_n(\boldsymbol{w}).
\end{equation}
We call $\mathcal L_n^{\rm or}$ the \emph{oracle} risk because it depends on the unknown $\boldsymbol{\beta}_*$ and $\mat R_n$. Selecting a checkpoint is a special case of ensembling, so $\mathcal L_n^{\rm or}\le\min_{1\le k\le K}\calE_n(t_k)$. We first give a condition for strict improvement using two checkpoints. We then show that an ensemble can outperform every stopping time in $[0,T]$ under both low-rank and full-rank covariance, and compare the ensemble with optimally tuned ridge regression.

\subsubsection{The Gain from Combining Two Checkpoints}
Start from the best single checkpoint on $[0,T]$ and add a second one. With $M>1$, the ensemble can move the fitted coefficient a short distance in either direction along the line joining the two checkpoints. The risk decreases in one of these directions unless the error of the best checkpoint is orthogonal to the difference between the two checkpoints under the bilinear form defined by $\mat R_n$.

\begin{proposition}[Strict improvement from two checkpoints]\label{prop:twomodel}
Let $t_{\rm opt}$ minimize $\calE_n(t)$ over $[0,T]$, let $t^{\prime}\in[0,T]$ be another time, and consider $\mathcal W_{2,M}$ on the dictionary $\{t_{\rm opt},t^{\prime}\}$. Suppose $M>1$ and
$(\widehat{\boldsymbol{\beta}}_{t_{\rm opt}}-\boldsymbol{\beta}_*)^\top
 \mat R_n
 (\widehat{\boldsymbol{\beta}}_{t^{\prime}}-\widehat{\boldsymbol{\beta}}_{t_{\rm opt}})\ne0$.
Then
\[
 \min_{\boldsymbol{w}\in\mathcal W_{2,M}}\calE_n(\boldsymbol{w})
 <\calE_n(t_{\rm opt})=\min_{t\in[0,T]}\calE_n(t).
\]
\end{proposition}
The proof is in Supplementary Section~\ref{supp:proof-prop:twomodel}. Nonorthogonality ensures that a small change in the weights reduces risk. If the two checkpoint errors are linearly independent after multiplication by $\mat R_n^{1/2}$, no combination can eliminate the error, so the improved risk is strictly positive.

\subsubsection{Low-Rank Covariance}\label{sec:lowrank-oracle}
Under low-rank covariance, a signed ensemble can reduce the shrinkage bias in every signal direction even when it cannot eliminate the bias in all directions simultaneously. At time $T$, the population gradient flow leaves a fraction $e^{-T\mu_j}$ of the signal unfitted in direction $j$. Subtracting a small multiple of an earlier checkpoint and adding the same multiple of the final checkpoint reduces each of these fractions. We use at most as many checkpoints as there are distinct signal eigenvalues.

We consider the Gaussian model
\begin{equation}\label{eq:gaussian-examples}
 Z_{ij}\stackrel{\rm iid}{\sim}N(0,1),\qquad
 \varepsilon_i\stackrel{\rm iid}{\sim}N(0,\sigma^2),\qquad
 \boldsymbol{\varepsilon}\ \text{independent of }\mat Z,
\end{equation}
for which $\boldsymbol{m}_n=\boldsymbol{0}$ and $\mat R_n=\mat C_n$, with the low-rank covariance
\begin{equation}\label{eq:lowrank-covariance}
 \mat C_n=\sum_{j=1}^r\mu_j\boldsymbol{v}_{j,n}\boldsymbol{v}_{j,n}^\top,
 \qquad \mu_j>0,\qquad
 \boldsymbol{v}_{j,n}^\top\boldsymbol{v}_{k,n}=\mathbf1_{\{j=k\}},
 \qquad 1\le r\le n,\quad r<p.
\end{equation}
Let $\mat P_n=\sum_{j=1}^r\boldsymbol{v}_{j,n}\boldsymbol{v}_{j,n}^\top$ be the projector onto the range of $\mat C_n$. Almost surely, the positive sample eigenvalues $\widehat{\mu}_1,\ldots,\widehat{\mu}_r$ are distinct and their eigenvectors $\boldsymbol{U}_1,\ldots,\boldsymbol{U}_r$ span this range. Let $\Theta_j=\boldsymbol{U}_j^\top\boldsymbol{\beta}_*$ be the coordinates of the signal in the sample eigenbasis, with least-squares estimates
$\widehat\Theta_j=\boldsymbol{U}_j^\top\mat X^\top\boldsymbol{Y}/(n\widehat{\mu}_j)
        =\Theta_j+\eta_j$, where
$\eta_j\mid\mat X\ \stackrel{\rm ind}{\sim}
 N\!\left\{0,\sigma^2/(n\widehat{\mu}_j)\right\}$.
An ensemble with weights $\boldsymbol{w}\in\mathcal W_{K,M}$ multiplies the $j$th estimate by $Q_j(\boldsymbol{w})$:
\[
 Q_j(\boldsymbol{w})=\sum_{k=1}^K w_k h_{t_k}(\widehat{\mu}_j),\qquad
 \widehat{\boldsymbol{\beta}}_{\boldsymbol{w}}
 =\sum_{j=1}^r Q_j(\boldsymbol{w})\widehat\Theta_j\boldsymbol{U}_j.
\]
Let $\mat U_r=(\boldsymbol{U}_1,\ldots,\boldsymbol{U}_r)$, $\mat C_{n,r}=\mat U_r^\top\mat C_n\mat U_r\succ0$, and $\boldsymbol{D}_n(\boldsymbol{w})=(Q_j(\boldsymbol{w})\widehat\Theta_j-\Theta_j)_{j=1}^r$. In these coordinates the excess risk is
\begin{equation}\label{eq:lowrank-realized-risk}
 \calE_n(\boldsymbol{w})
 =\|\widehat{\boldsymbol{\beta}}_{\boldsymbol{w}}-\boldsymbol{\beta}_*\|_{\mat C_n}^2
 =\boldsymbol{D}_n(\boldsymbol{w})^\top\mat C_{n,r}\boldsymbol{D}_n(\boldsymbol{w}).
\end{equation}

\begin{proposition}[Strict improvement under low-rank covariance]\label{prop:lowrank-oracle}
Assume Condition~\ref{cond:model}, \eqref{eq:gaussian-examples}, and \eqref{eq:lowrank-covariance}.

\emph{(i) The bounded weight oracle.} For any deterministic dictionary in $[0,T]$, almost surely,
\begin{equation}\label{eq:lowrank-oracle}
 \calE_n(\boldsymbol{w}_n^*)=\mathcal L_n^{\rm or}
 =\min_{\boldsymbol{w}\in\mathcal W_{K,M}}
   \boldsymbol{D}_n(\boldsymbol{w})^\top\mat C_{n,r}\boldsymbol{D}_n(\boldsymbol{w}).
\end{equation}

\emph{(ii) Separation from the whole path.} Let $r$ and $0<\mu_1<\cdots<\mu_r$ be fixed, with $\boldsymbol{v}_{j,n}^\top\boldsymbol{\beta}_*\to b_j\ne0$ for each $j$. Fix $2\le K\le r$ and $M>1$, and take $t_k=kT/K$. Then
\begin{equation}\label{eq:lowrank-consistency}
 \mathcal L_n^{\rm or}\pto\ell_{K,M},\qquad
 \inf_{0\le t\le T}\calE_n(t)\pto d_T,\qquad
 0<\ell_{K,M}<d_T,
\end{equation}
where
$\ell_{K,M}=\min_{\boldsymbol{w}\in\mathcal W_{K,M}}
 \sum_{j=1}^r\mu_j b_j^2
 \left(\sum_{k=1}^K w_ke^{-t_k\mu_j}\right)^2$ and $d_T=\sum_{j=1}^r\mu_j b_j^2 e^{-2T\mu_j}$.
Consequently,
\begin{equation}\label{eq:lowrank-separation}
 \Pr\!\left\{\mathcal L_n^{\rm or}
       <\inf_{0\le t\le T}\calE_n(t)\right\}\longrightarrow1.
\end{equation}
\end{proposition}
The proof is in Supplementary Section~\ref{supp:proof-prop:lowrank-oracle}.

\subsubsection{Full-Rank Covariance}\label{sec:fullrank-oracle}
In this section, we show that the gain from ensembling requires neither low rank nor negative weights. Our third example has isotropic covariance and a convex ensemble. In this example, $\calE$ without the subscript $n$ denotes the limiting risk as $n\to \infty$.

\begin{proposition}[Strict improvement over every checkpoint]\label{prop:strict}
	Assume \eqref{eq:gaussian-examples} with $\mat C_n=\mat I_p$, $p/n\to1$, $\|\boldsymbol{\beta}_*\|=1$, and $\sigma^2=1$. Let $F$ be the Marchenko--Pastur law with aspect ratio one, which has density $\sqrt{(4-\mu)/\mu}/(2\pi)$ on $(0,4)$. The function $\calE_n(t)$ converges uniformly in probability on $[0,6]$ to
	$ \calE(t)=\int[e^{-2t\mu}+(1-e^{-t\mu})^2/\mu]dF(\mu)$.
	For the regular grid $t_k=6k/K$, define convex weights $\boldsymbol{w}^{(K)}$ by
	$w_k^{(K)}=e^{-6(k-1)/K}-e^{-6k/K}$,
	$w_K^{(K)}=e^{-6(K-1)/K}$, $1\le k<K$.
	Write $\phi_K(\mu)=\sum_{k=1}^K w_k^{(K)}e^{-t_k\mu}$. For each fixed $K$,
	\[
	\calE_n(\boldsymbol{w}^{(K)})\pto\calE(\boldsymbol{w}^{(K)})
	:=\int[\phi_K(\mu)^2+(1-\phi_K(\mu))^2/\mu]dF(\mu).
	\]
	For all sufficiently large fixed $K$, the above limiting risk is strictly below $\inf_{0\le t\le6}\calE(t)$. Consequently, for every fixed $M\ge1$,
	\begin{equation}\label{eq:fullrank-finite-separation}
		\Pr\!\left\{1/2<\mathcal L_n^{\rm or}<\inf_{0\le t\le6}\calE_n(t)\right\}\longrightarrow1.
	\end{equation}
\end{proposition}
The proof is in Supplementary Section~\ref{app:strict}. 

\subsubsection{Dominance over Ridge Regression}\label{sec:ridge-comparison}
\citet[Theorem~3(b)]{ali} show that optimally tuned ridge regression has Bayes prediction risk no greater than that of gradient flow stopped at the optimal time. This motivates our comparison of the best checkpoint ensemble, ridge penalty and stopping time under the realized excess risk in \eqref{eq:risk}. For ridge regression, write
$\widehat{\boldsymbol{\beta}}^{\rm ridge}_\lambda
 =(\mat S+\lambda\mat I_p)^{-1}\mat X^\top\boldsymbol{Y}/n$, $\mathcal L_n^{\rm ridge}
 =\inf_{\lambda>0}\calE_n(\widehat{\boldsymbol{\beta}}^{\rm ridge}_\lambda)$.
R.~J. Tibshirani (Oberwolfach Report No.~46/2022, Proposition~1) represents ridge as an average of checkpoints over an exponentially distributed training time with mean $1/\lambda$. For a fixed design, a single finite grid can reproduce the entire ridge path. When the population spectrum separates into a few distinct leading eigenvalues and many small eigenvalues, a much smaller ensemble can strictly improve on the best ridge fit.

\begin{proposition}[Oracle comparison with ridge regression and early stopping]\label{prop:ridge-comparison}
\emph{(i)}
Fix $\mat X$ and let $q$ be the number of distinct positive eigenvalues of $\mat S$. Take $K=q+1$ checkpoints at $t_k=k\Delta$ with $0<\Delta\le T/K$. There exists a finite $M_{\rm ridge}$, depending only on the sample eigenvalues and $\Delta$, such that for every $\lambda>0$ there are weights $\boldsymbol{w}(\lambda)\in\mathcal W_{K,M_{\rm ridge}}$ satisfying
$\widehat{\boldsymbol{\beta}}_{\boldsymbol{w}(\lambda)}=\widehat{\boldsymbol{\beta}}^{\rm ridge}_\lambda$ for every $\boldsymbol{Y}$. Consequently, for $M\ge M_{\rm ridge}$,
$\mathcal L_n^{\rm or}\le\mathcal L_n^{\rm ridge}$. 

\emph{(ii)}
Assume Condition~\ref{cond:model} and \eqref{eq:gaussian-examples}. In a population eigenbasis, assume the block structure
$\mat C_n=\diag(\boldsymbol{\Lambda}_n,\eta\boldsymbol{\Psi}_n)$ for the covariance of predictors and write
$\boldsymbol{\beta}_*=(\boldsymbol{\beta}_{1n}^\top,\boldsymbol{\beta}_{2n}^\top)^\top$.
The first block has dimension $r=o(n)$ and $d$ distinct fixed eigenvalues $\mu_1,\ldots,\mu_d>0$, with possibly growing multiplicities. Assume $\liminf_n\|\boldsymbol{\beta}_{1n}\|>0$ and that the eigenvalues of $\boldsymbol{\Psi}_n$ lie in a fixed compact subinterval of $(0,\infty)$. Fix $K\ge d+1$, take $t_k=kT/K$, and set $z_j=e^{-\mu_j T/K}$. For any fixed $M\ge\prod_{j=1}^d\frac{1+z_j}{1-z_j}$ and every sufficiently small fixed $\eta>0$,
\[
 \Pr\!\left\{\mathcal L_n^{\rm or}<\mathcal L_n^{\rm ridge}
 <\inf_{0\le t\le T}\calE_n(t)\right\}\longrightarrow1.
\]
\end{proposition}
The proof is in Supplementary Section~\ref{supp:ridge-comparison}.
Part~(i) shows that the ensemble can reproduce the ridge estimator at every penalty. Part~(ii) shows that $d+1$ checkpoints suffice for a strict gain, even when the number of leading directions grows. The weights constructed in the proof of part~(ii) satisfy the recovery condition in Theorem~\ref{thm:forward}(ii). A finite recursive procedure therefore reproduces this ensemble exactly and achieves the strict improvement in Proposition~\ref{prop:ridge-comparison}(ii).

\section{AWARE: Adaptive Weight Selection and Recursive Recovery}\label{sec:weight-estimator}
The examples above use specific weights to demonstrate possible gains. In general, the optimal weights depend on unknown population quantities. We propose AWARE to estimate these weights from the data. Given a horizon $T$, a regular grid of $K$ checkpoint times, and a bound $M$, it selects $\boldsymbol{w}\in\mathcal W_{K,M}$ by minimizing a convex quadratic criterion, and then recovers the stage weights $\xi_k$ through Theorem~\ref{thm:forward}(ii) and Proposition~\ref{prop:perturb}.

\subsection{Leave-One-Out Risk Criterion}\label{sec:loo-intuition}
The risk of an ensemble is a quadratic form in its weights. Let $\boldsymbol{B}_t=\boldsymbol{\beta}_*-\widehat{\boldsymbol{\beta}}_t$ denote the error of the checkpoint at time $t$, and define the \emph{cross-risk} of two checkpoints and the matrix of cross-risks on the dictionary by
\begin{equation}\label{eq:truekernel}
 K_n(s,t)=\boldsymbol{B}_s^\top\mat R_n\boldsymbol{B}_t,\qquad
 \mat A_n=(A_{k\ell})_{k,\ell},\quad A_{k\ell}=K_n(t_k,t_\ell).
\end{equation}
The diagonal entry $A_{kk}$ is the risk of checkpoint $k$, and $A_{k\ell}$ measures how the errors of checkpoints $k$ and $\ell$ align. For weights summing to one, $\calE_n(\boldsymbol{w})=\boldsymbol{w}^\top\mat A_n\boldsymbol{w}$, with $\mat A_n\succeq0$. Selecting the weights therefore requires an estimate of $\mat A_n$. We obtain one from cross-products of leave-one-out residuals, following the jackknife model-averaging principle \citep{hansenracine2012,ando2014}.

\paragraph{Leave-one-out residuals.}
For each observation $i$, let $\widehat{\boldsymbol{\beta}}_t^{(-i)}$ be the gradient-flow path fitted without observation $i$, started at zero, and let $e_i(t)$ be its prediction error at that observation:
\begin{equation}\label{eq:loo}
 \dot{\widehat{\boldsymbol{\beta}}}_t^{(-i)}=\frac1n\sum_{j\ne i}\boldsymbol{X}_j(Y_j-\boldsymbol{X}_j^\top\widehat{\boldsymbol{\beta}}_t^{(-i)}),
 \quad e_i(t)=Y_i-\boldsymbol{X}_i^\top\widehat{\boldsymbol{\beta}}_t^{(-i)}.
\end{equation}
The factor $1/n$ is kept, so that deleting an observation removes exactly its term from the gradient. Let $\mathcal D_{-i}$ denote the sample without $(\boldsymbol{X}_i,Y_i)$, and put $\boldsymbol{B}_t^{(-i)}=\boldsymbol{\beta}_*-\widehat{\boldsymbol{\beta}}_t^{(-i)}$. Because observation $i$ is independent of the fits that omit it, for fixed times $s$ and $t$,
\begin{equation}\label{eq:heldout-cross-risk}
 \E[e_i(s)e_i(t)\mid\mathcal D_{-i}]
 =\sigma^2+(\boldsymbol{B}_s^{(-i)})^\top\mat R_n\boldsymbol{B}_t^{(-i)}.
\end{equation}
The product of two leave-one-out residuals is thus an unbiased estimate of the noise variance plus the cross-risk of the two deleted fits, and it requires no knowledge of $\mat R_n$. Training residuals lack this property because each fit adapts to the noise in its own responses; see Supplementary Section~\ref{supp:heldout}.

\paragraph{The criterion.}
Collect the residuals in $\boldsymbol{e}(t)=(e_1(t),\ldots,e_n(t))^\top$ and average the cross-products over observations:
\begin{equation}\label{eq:crossestimate}
 \widehat K_n(s,t)=\boldsymbol{e}(s)^\top\boldsymbol{e}(t)/n,\quad
 \widehat A_{k\ell}=\widehat K_n(t_k,t_\ell),\quad
 \widehat{\mat A}_n=(\widehat A_{k\ell}).
\end{equation}
For fixed checkpoint times and weights summing to one, $\boldsymbol{w}^\top\widehat{\mat A}_n\boldsymbol{w}$ is the mean squared leave-one-out residual of the ensemble $\widehat{\boldsymbol{\beta}}_{\boldsymbol{w}}$; see \eqref{eq:loo-average-residual} in Supplementary Section~\ref{supp:heldout}. The criterion is therefore leave-one-out cross-validation applied to the ensemble. Supplementary Lemma~\ref{thm:kernel} shows that $\widehat A_{k\ell}-\sigma^2$ estimates the cross-risk $A_{k\ell}$ consistently, uniformly over all pairs of times in $[0,T]$.

The unknown noise variance does not affect the choice of weights. For any symmetric $\mat A\in\mathbb R^{K\times K}$,
\begin{equation}\label{eq:noise-shift}
 \boldsymbol{w}^\top(\mat A-\sigma^2\boldsymbol{1}\boldsymbol{1}^\top)\boldsymbol{w}
 =\boldsymbol{w}^\top\mat A\boldsymbol{w}-\sigma^2
 \quad\text{when }\boldsymbol{1}^\top\boldsymbol{w}=1.
\end{equation}
Hence $\boldsymbol{w}^\top\widehat{\mat A}_n\boldsymbol{w}$ estimates $\calE_n(\boldsymbol{w})+\sigma^2$, and minimizing it over $\boldsymbol{w}$ amounts to minimizing an estimate of the risk.

\paragraph{Computed weights.}
In practice the residuals are computed numerically, as will be elaborated in Section~\ref{sec:rank-one}. Let $\check{\boldsymbol{e}}(t)=(\check e_1(t),\ldots,\check e_n(t))^\top$ denote the computed residuals and
\begin{equation}\label{eq:computed-gram}
 \check{\mat A}_n=(\check A_{k\ell})_{k,\ell},\qquad
 \check A_{k\ell}=\frac1n\check{\boldsymbol{e}}(t_k)^\top\check{\boldsymbol{e}}(t_\ell)
\end{equation}
the resulting matrix. AWARE selects the weights
\begin{equation}\label{eq:estimator}
 \widehat{\boldsymbol{w}}\in\arg\min_{\boldsymbol{w}\in\mathcal W_{K,M}}
                         \boldsymbol{w}^\top\check{\mat A}_n\boldsymbol{w}.
\end{equation}
Since $\check{\mat A}_n$ is positive semidefinite and $\mathcal W_{K,M}$ is convex, this is a convex quadratic program. Supplementary Condition~\ref{cond:computation} specifies the numerical accuracy requirements.

\subsection{Residual Computation by Rank-One Spectral Updates}\label{sec:rank-one}
Computed directly, the leave-one-out residuals would require $n$ separate gradient-flow fits. Deleting one observation changes $\mat S$ by a rank-one matrix, however, so all of them can be obtained from a single spectral decomposition of the full data.

\paragraph{Deleted-flow expression.}
Put $\boldsymbol{F}=\mat X^\top\boldsymbol{Y}/n$,
$\boldsymbol{F}_{-i}=\boldsymbol{F}-\boldsymbol{X}_iY_i/n$, and
$\mat S_{-i}=\mat S-\boldsymbol{X}_i\boldsymbol{X}_i^\top/n$.
Solving the deleted flow in \eqref{eq:loo} gives
\begin{equation}\label{eq:explicit-loo-residual}
 e_i(t)=Y_i-\boldsymbol{X}_i^\top g_t(\mat S_{-i})\boldsymbol{F}_{-i}.
\end{equation}

\paragraph{One shared decomposition.}
Let $R_n=\operatorname{rank}(\mat X)$ and write
\begin{equation}\label{eq:rank-one-coordinates}
 \begin{split}
 \mat S&=\mat U_+\mat D\mat U_+^\top,
 \qquad \mat D=\diag(\widehat{\mu}_1,\ldots,\widehat{\mu}_{R_n}),\qquad \widehat{\mu}_j>0,\\
 \boldsymbol{V}_i&=\mat U_+^\top\boldsymbol{X}_i/\sqrt n,
 \qquad \boldsymbol{C}_i=\mat U_+^\top\boldsymbol{F}_{-i},
 \qquad \mat J_i=\mat D-\boldsymbol{V}_i\boldsymbol{V}_i^\top.
 \end{split}
\end{equation}
Here $\mat U_+$ contains the orthonormal eigenvectors of $\mat S$ with positive eigenvalues; a thin singular value decomposition of $\mat X/\sqrt n$ supplies these quantities. Both $\boldsymbol{X}_i$ and $\boldsymbol{F}_{-i}$ lie in the range of $\mat U_+$, so
\begin{equation}\label{eq:reduced-loo-residual}
 e_i(t)=Y_i-\sqrt n\,\boldsymbol{V}_i^\top g_t(\mat J_i)\boldsymbol{C}_i.
\end{equation}
Each residual thus depends on a diagonal matrix minus a rank-one matrix, whose eigenvalues solve a scalar equation.

\paragraph{Scalar secular equations and residual coefficients.}
First suppose $\widehat{\mu}_1>\cdots>\widehat{\mu}_{R_n}>0$ and every $V_{ij}\ne0$. The eigenvalues $\widehat{\mu}_{-i,k}$ of $\mat J_i$ are the roots of the secular equation
\begin{equation}\label{eq:secular-equation}
 1-\sum_{j=1}^{R_n}\frac{V_{ij}^2}{\widehat{\mu}_j-\mu}=0,
 \qquad
 \widehat{\mu}_1>\widehat{\mu}_{-i,1}>\widehat{\mu}_2>\cdots>\widehat{\mu}_{R_n}>\widehat{\mu}_{-i,R_n}\ge0,
\end{equation}
one in each of the indicated intervals. Define
\begin{equation}\label{eq:secular-coefficients}
 \boldsymbol{W}_{ik}=(\mat D-\widehat{\mu}_{-i,k}\mat I)^{-1}\boldsymbol{V}_i,
 \qquad
 A_{ik}^{\rm loo}=\sqrt n\,
 \frac{\boldsymbol{W}_{ik}^\top\boldsymbol{C}_i}
      {\boldsymbol{W}_{ik}^\top\boldsymbol{W}_{ik}}.
\end{equation}
Then
\begin{equation}\label{eq:rank-one-residual}
 e_i(t)=Y_i-\sum_{k=1}^{R_n}A_{ik}^{\rm loo}g_t(\widehat{\mu}_{-i,k}).
\end{equation}
The roots and coefficients do not depend on $t$, so they are computed once and reused at every checkpoint time. For numerical stability we compute the coefficients with the secular solver of \citet{gueisenstat1994}, as
$A_{ik}^{\rm loo}=\sqrt n(\boldsymbol{V}_i^\top\boldsymbol{Q}_{ik})(\boldsymbol{Q}_{ik}^\top\boldsymbol{C}_i)$ with $\boldsymbol{Q}_{ik}$ the normalized eigenvectors of $\mat J_i$.

\subsection{Implementation and Recovery}
We summarize the AWARE workflow in three steps.

\paragraph{Step 1: compute the residual criterion.}
Compute the decomposition and projections in \eqref{eq:rank-one-coordinates}. For each observation, apply the deflation in Supplementary Section~\ref{supp:rank-one} if needed, then solve \eqref{eq:secular-equation} and compute the coefficients in \eqref{eq:secular-coefficients}. Evaluate the residuals \eqref{eq:rank-one-residual} at the checkpoint times and form $\check{\mat A}_n$. Supplementary Section~\ref{app:residual-accuracy} bounds the numerical error of this step.

\paragraph{Step 2: optimize the ensemble weights.}
We solve \eqref{eq:estimator} using a fully corrective Frank--Wolfe algorithm. At the current weights $\boldsymbol{w}$, put $\boldsymbol{C}=\check{\mat A}_n\boldsymbol{w}$, $a_+=(M+1)/2$, and $a_-=(M-1)/2$. The linearized criterion is minimized over $\mathcal W_{K,M}$ at
$\boldsymbol{v}=a_+\boldsymbol{e}_{\arg\min_k C_k}-a_-\boldsymbol{e}_{\arg\max_k C_k}$,
and we reoptimize over the convex hull of the active vertices and $\boldsymbol{v}$. The Frank--Wolfe gap
\begin{equation}\label{eq:gap}
 G(\boldsymbol{w})=2\{\boldsymbol{w}^\top\check{\mat A}_n\boldsymbol{w}-a_+\min_k C_k+a_-\max_k C_k\}
\end{equation}
is an upper bound on $\boldsymbol{w}^\top\check{\mat A}_n\boldsymbol{w}-\min_{\boldsymbol{u}\in\mathcal W_{K,M}}\boldsymbol{u}^\top\check{\mat A}_n\boldsymbol{u}$ (Supplementary Section~\ref{supp:optimization}). Stopping when $G(\boldsymbol{w})\le\delta_n$ for a tolerance $\delta_n\ge0$ therefore guarantees Supplementary Condition~\ref{cond:computation}(a).

\paragraph{Step 3: recover the synthetic stage weights.}
Take $t_k=kT/K$ and a small $\rho\in(0,1)$. Apply Proposition~\ref{prop:perturb} to $\widehat{\boldsymbol{w}}$, and let $\widetilde{\boldsymbol{w}}$ be the first candidate maximizing $\min_{2\le j\le K}|M_j(\widetilde{\boldsymbol{w}})|/\binom{K-1}{j-1}$ for $K\ge2$. For $K=1$, set $\widetilde w_1=1$. The AWARE predictor $\widehat{\boldsymbol{\beta}}_{\rm syn}$ and its stage weights are
\begin{equation}\label{eq:synthetic-estimator}
 \begin{aligned}
 \widehat{\boldsymbol{\beta}}_{\rm syn}
 &:=\widehat{\boldsymbol{\beta}}_{\widetilde{\boldsymbol{w}}}
 =\sum_{k=1}^K\widetilde w_k\widehat{\boldsymbol{\beta}}_{kT/K},\\
 \widehat\xi_{K-j+1}&=-\frac{M_{j+1}(\widetilde{\boldsymbol{w}})}{M_j(\widetilde{\boldsymbol{w}})},
 \qquad1\le j<K.
 \end{aligned}
\end{equation}
Write $\widehat{\boldsymbol{\xi}}=(\widehat\xi_2,\ldots,\widehat\xi_K)^\top$. By Theorem~\ref{thm:forward}(ii), $\widehat{\boldsymbol{\beta}}_{\rm syn}$ is exactly the output of the $K$-stage recursive learning procedure with stage weights $\widehat{\boldsymbol{\xi}}$ and $\tau_1=\cdots=\tau_K=T/K$. In computation we can evaluate the ensemble directly, which gives the same predictor without running the recursive learning procedure.

\section{Prediction Guarantees for AWARE}\label{sec:continuous-weights}
We first establish oracle optimality on a fixed checkpoint grid, using the finite-dictionary benchmark $\mathcal L_n^{\rm or}$ in \eqref{eq:finite-oracle}. We then show how refining the grid extends the comparison to the best bounded signed ensemble over all training times in $[0,T]$. Finally, we give conditions under which AWARE strictly outperforms every single checkpoint.

\begin{condition}[Checkpoint dictionary and weight class]\label{cond:dictionary}
\emph{(a) Bounded class.} The horizon $0<T<\infty$ and the bound $1\le M<\infty$ do not depend on $n$. The number of checkpoints $K=K(n)\ge1$ may grow with $n$, all checkpoint times lie in $[0,T]$, and the weights belong to $\mathcal W_{K,M}$ in \eqref{eq:weightclass}. The checkpoint times may depend on the data.

\emph{(b) Deterministic dictionary.} In addition, the checkpoint times and their number are deterministic. This part yields the sharper rate used for fixed-grid optimality and the supplementary finite-dictionary comparisons.
\end{condition}

\subsection{Oracle Optimality on a Fixed Grid}\label{sec:fixed-grid-optimality}
For a fixed regular grid, the benchmark is the best ensemble on those same checkpoints. Its risk may depend on the observed sample and may tend to zero. A risk-ratio guarantee therefore requires the statistical, computational, and recovery errors to be small relative to that oracle risk. The computational errors $\mathsf E_n$ and $\delta_n$ are specified in Supplementary Condition~\ref{cond:computation}.

\begin{theorem}[Oracle optimality on a fixed grid]\label{thm:fixed-grid}
Assume Conditions~\ref{cond:model}, \ref{cond:computation}, and \ref{cond:dictionary}. Fix an integer $K\ge1$, use the regular grid $t_k=kT/K$, and construct $\widehat{\boldsymbol{\beta}}_{\rm syn}$ by \eqref{eq:synthetic-estimator} with a deterministic $0<\rho_n<1$ satisfying $\rho_n\to0$. Suppose there are a deterministic sequence $r_n>0$ and a constant $c>0$ such that
\begin{equation}\label{eq:fixed-grid-relative-condition}
 \begin{gathered}
 \Pr\{\mathcal L_n^{\rm or}\ge cr_n\}\to1,\\
 n^{-1/4}+\rho_n=o(r_n),\qquad
 \mathsf E_n+\delta_n=o_p(r_n).
 \end{gathered}
\end{equation}
Then
\begin{equation}\label{eq:fixed-grid-relative-optimality}
 \frac{\calE_n(\widehat{\boldsymbol{\beta}}_{\rm syn})}{\mathcal L_n^{\rm or}}\pto1.
\end{equation}
\end{theorem}
The proof is in Supplementary Section~\ref{supp:proof-thm:fixed-grid}. Equation~\eqref{eq:fixed-grid-relative-optimality} compares the recovered AWARE predictor with the best feasible ensemble on the chosen grid. The $n^{-1/4}$ term in \eqref{eq:fixed-grid-relative-condition} comes from estimating finitely many residual cross-products. When the grid-oracle risk stays above a positive constant with probability tending to one, the condition holds with $r_n=1$. Supplementary Section~\ref{sec:statistical-properties} gives additional comparisons with noise-averaged risk and conditions for consistency of the weights.

The fixed grids in Propositions~\ref{prop:lowrank-oracle}(ii), \ref{prop:strict} (for sufficiently large fixed $K$), and~\ref{prop:ridge-comparison}(ii) all admit $r_n=1$. Since $\mathcal L_n^{\rm or}=O_p(1)$ in each case, \eqref{eq:fixed-grid-relative-optimality} gives an $o_p(1)$ risk difference. The fixed positive margins in the proofs thus ensure that, with probability tending to one, AWARE outperforms the best stopping time and, in Proposition~\ref{prop:ridge-comparison}(ii), optimally tuned ridge for sufficiently small fixed $\eta$.

\subsection{Oracle Optimality Along the Training Path}\label{sec:path-optimality}

Theorem~\ref{thm:fixed-grid} compares AWARE with the best ensemble on a chosen grid. In this section, we extend this comparison to the whole training path. To this end, we first bound the cost of restricting the ensemble to finitely many times. The larger benchmark allows weight at any training time in $[0,T]$. Let $\nu$ be a finite signed measure on $[0,T]$ with total variation $\|\nu\|_{\TV}$, and define
\begin{equation}\label{eq:measureclass}
 \begin{aligned}
 \mathcal V_{T,M}&=\{\nu:\supp\nu\subset[0,T],\ \nu([0,T])=1,\ \|\nu\|_{\TV}\le M\},\\
 \widehat{\boldsymbol{\beta}}_\nu&=\int_0^T\widehat{\boldsymbol{\beta}}_t\,d\nu(t).
 \end{aligned}
\end{equation}
The estimator $\widehat{\boldsymbol{\beta}}_\nu$ admits an explicit form. For $\nu\in\mathcal V_{T,M}$, let $\phi_\nu(\mu)=\int_0^T e^{-t\mu}\,d\nu(t)$ denote its Laplace transform. Because $\nu([0,T])=1$, integrating \eqref{eq:flow} gives
\[
 \widehat{\boldsymbol{\beta}}_\nu=g_\nu(\mat S)\frac{\mat X^\top\boldsymbol{Y}}{n},
 \ \text{with}
 g_\nu(\mu)=
 \begin{cases}
 \dfrac{1-\phi_\nu(\mu)}{\mu}, & \mu>0,\\[4pt]
 \displaystyle\int_0^T t\,d\nu(t), & \mu=0.
 \end{cases}
\]%
This class is the continuous analogue of $\mathcal W_{K,M}$: weights $\boldsymbol{w}\in\mathcal W_{K,M}$ on a dictionary correspond to $\nu=\sum_k w_k\delta_{t_k}$, and a single checkpoint corresponds to $\nu=\delta_t$. Write $\calE_n(\nu)=\calE_n(\widehat{\boldsymbol{\beta}}_\nu)$ and define the \emph{path oracle}
\begin{equation}\label{eq:path-oracle-definition}
 \mathcal L_n^{\rm path}:=\inf_{\nu\in\mathcal V_{T,M}}
                 \calE_n(\widehat{\boldsymbol{\beta}}_\nu),
\end{equation}
the smallest risk attainable by a bounded signed ensemble along the path. It is no larger than the risk of the best checkpoint or of the best ensemble on any dictionary:
$\mathcal L_n^{\rm path}\le\inf_{0\le t\le T}\calE_n(t)$ and $\mathcal L_n^{\rm path}\le\mathcal L_n^{\rm or}$.

The next proposition shows that restricting the ensemble to a regular grid costs little.

\begin{proposition}[Discretization preserves the signed bound]\label{prop:measure-grid}
For any data, $T>0$, and $M\ge1$, consider the regular grid $t_k=kT/K$, $1\le k\le K$. Every ensemble in $\mathcal V_{T,M}$ can be approximated by grid weights in $\mathcal W_{K,M}$, with the coefficient error tending to zero uniformly over $\mathcal V_{T,M}$ as $K\to\infty$. The path oracle is attained, and the grid oracle converges to it:
\[
 \mathcal L_n^{\rm or}-\mathcal L_n^{\rm path}\longrightarrow0
 \qquad\text{as }K\to\infty.
\]
Under Conditions~\ref{cond:model} and~\ref{cond:dictionary}(a), the difference is $O_p(T/K)$.
\end{proposition}
The proof is in Supplementary Section~\ref{supp:proof-prop:measure-grid}.

The path-oracle comparison combines estimation on the grid with the approximation in Proposition~\ref{prop:measure-grid}. Its error has four sources: statistical estimation of the cross-risks, numerical computation and optimization, restriction to a finite grid, and the recovery perturbation. On the regular grid $t_k=kT/K$, the proof of Theorem~\ref{thm:relative} bounds these terms as
\[
 0\le\calE_n(\widehat{\boldsymbol{\beta}}_{\rm syn})-\mathcal L_n^{\rm path}
 \le O_p\bigl(n^{-1/12}+T/K+\rho\bigr)+2M^2\mathsf E_n+\delta_n.
\]
Here $n^{-1/12}$ is the rate for estimating the cross-risks uniformly over $[0,T]$, allowing the number of checkpoints to grow. The fixed-grid rate in Theorem~\ref{thm:fixed-grid} only requires control at finitely many times. The next condition makes all errors small relative to the path-oracle risk.

\begin{condition}[Grid refinement and oracle scale]\label{cond:continuum}
\emph{(a) Refinement and recovery.} The dictionary is the regular grid $t_{k,n}=kT/K(n)$ with deterministic size $K(n)\to\infty$, and $\widehat{\boldsymbol{\beta}}_{\rm syn}$ is constructed by \eqref{eq:synthetic-estimator} with $K=K(n)$ and $\rho=\rho_n$, where $0<\rho_n<1$ is deterministic and $\rho_n\to0$.

\emph{(b) Oracle scale.} There are a deterministic sequence $r_n>0$ and a constant $c>0$ such that
\begin{equation}\label{eq:path-relative-condition}
 \begin{gathered}
 \Pr\{\mathcal L_n^{\rm path}\ge cr_n\}\to1,\\
 n^{-1/12}+T/K(n)+\rho_n=o(r_n),\qquad
 \mathsf E_n+\delta_n=o_p(r_n).
 \end{gathered}
\end{equation}
\end{condition}
Part (b) requires the oracle risk to be of larger order than the combined error. Given part (a) and Condition~\ref{cond:computation}(b), it holds with $r_n=1$ whenever the oracle risk stays above a positive constant with probability tending to one. It plays the same role as the conditions relating model complexity to oracle risk in the model-averaging literature \citep{hansen2007,wan2010,ando2014}.

\begin{theorem}[Oracle optimality along the training path]\label{thm:relative}
Assume Conditions~\ref{cond:model}, \ref{cond:computation}, \ref{cond:dictionary}(a), and \ref{cond:continuum}. Then the AWARE predictor $\widehat{\boldsymbol{\beta}}_{\rm syn}$ in \eqref{eq:synthetic-estimator} and the path oracle $\mathcal L_n^{\rm path}$ in \eqref{eq:path-oracle-definition} satisfy
\begin{equation}\label{eq:path-relative-optimality}
 \frac{\calE_n(\widehat{\boldsymbol{\beta}}_{\rm syn})}{\mathcal L_n^{\rm path}}\pto1.
\end{equation}
\end{theorem}
The proof is in Supplementary Section~\ref{supp:proof-thm:relative}. The theorem states that AWARE predicts as well, to first order, as the best bounded signed ensemble along the path, although that ensemble depends on the unknown $\boldsymbol{\beta}_*$ and $\mat R_n$. By Theorem~\ref{thm:forward}(ii), the same guarantee holds for the recursive learning procedure that AWARE recovers. Thus Theorems~\ref{thm:fixed-grid} and~\ref{thm:relative} give the fixed-grid and whole-path risk-ratio guarantees, respectively.

\subsection{Strict Improvement over Checkpoint Selection}
The preceding results compare AWARE with ensemble oracles. We next compare it with the best single checkpoint over the whole time interval. The additive comparison underlying Theorem~\ref{thm:relative} transfers any fixed positive path-oracle advantage to AWARE, without requiring the risk-ratio assumption. The following condition lists three settings with such an advantage.

\begin{condition}[Sufficient conditions for strict improvement]\label{cond:checkpoint-improvement}
At least one of the following holds.

\emph{(a) Fixed-rank covariance and signed weights.} The covariance $\mat C_n=\mat P_n$ is an orthogonal projector of fixed rank $r\ge1$, $\|\mat P_n\boldsymbol{\beta}_*\|\to b>0$, and $M>1$.

\emph{(b) Isotropic Gaussian sampling.} The entries $Z_{ij}$ and errors $\varepsilon_i$ are mutually independent standard Gaussian variables, $\mat C_n=\mat I_p$, $p/n\to1$, $\|\boldsymbol{\beta}_*\|=1$, and $T=6$.

\emph{(c) Limiting cross-risk.} There is a deterministic continuous symmetric function $K:[0,T]^2\to\R$ such that
\[
 \sup_{s,t\in[0,T]}|K_n(s,t)-K(s,t)|\pto0.
\]
For some fixed $a,b\in[0,T]$ with $K(a,a)=\min_{t\in[0,T]}K(t,t)$,
\[
 \begin{cases}
 K(a,b)\ne K(a,a),&M>1,\\
 K(a,b)<K(a,a),&M=1.
 \end{cases}
\]
\end{condition}
Part (a) is an equal-eigenvalue low-rank setting, while part (b) is the full-rank setting of Proposition~\ref{prop:strict}. Part (c) is the limiting form of the two-checkpoint condition in Proposition~\ref{prop:twomodel}: the cross-risk between the best checkpoint $a$ and some other checkpoint $b$ differs from the risk of $a$, and is smaller when only convex weights are available ($M=1$).

\begin{theorem}[Strict improvement over checkpoint selection]\label{thm:checkpoint-dominance}
Assume Conditions~\ref{cond:model}, \ref{cond:computation}, \ref{cond:dictionary}(a), \ref{cond:continuum}(a), and \ref{cond:checkpoint-improvement}. Then there is a constant $c>0$ such that
\begin{equation}\label{eq:checkpoint-separation}
 \Pr\left\{\inf_{0\le t\le T}\calE_n(t)-\mathcal L_n^{\rm path}\ge c\right\}\longrightarrow1,
\end{equation}
and consequently
\begin{equation}\label{eq:checkpoint-dominance}
 \Pr\left\{\calE_n(\widehat{\boldsymbol{\beta}}_{\rm syn})
       <\inf_{0\le t\le T}\calE_n(t)\right\}\longrightarrow1.
\end{equation}
In particular, the comparison holds for every checkpoint selection rule $\widehat t_n\in[0,T]$, including rules that depend on the responses.
\end{theorem}
The proof is in Supplementary Section~\ref{supp:proof-thm:checkpoint-dominance}. The comparison in \eqref{eq:checkpoint-dominance} holds simultaneously over the whole interval: with probability tending to one, AWARE outperforms every checkpoint selection rule, including the oracle choice. The theorem does not use Condition~\ref{cond:continuum}(b), so it also covers settings in which the oracle risk tends to zero. 

\renewcommand{\topfraction}{0.9}
\renewcommand{\textfraction}{0.08}
\renewcommand{\floatpagefraction}{0.8}
\section{Numerical Studies}\label{sec:numerics}
We compare AWARE with checkpoint selection and with ordinary least squares (OLS) across covariance structures, signal directions, and sample sizes. We also report the oracle ensemble: its risk shows the gain available from ensembling, and its gap to AWARE shows the cost of estimating the weights.

\subsection{Design and Comparisons}\label{sec:simulation-design}
In every experiment $\boldsymbol{\beta}_*$ is fixed, and the excess risk of each fitted predictor is computed exactly from \eqref{eq:risk}, so no test sample is needed. We compare four predictors.
\begin{itemize}
	\item \emph{AWARE}: the predictor $\widehat{\boldsymbol{\beta}}_{\rm syn}$ in \eqref{eq:synthetic-estimator}, with $M=3$ unless otherwise specified.
	\item \emph{Checkpoint selection}: the single checkpoint with the smallest mean squared leave-one-out residual.
	\item \emph{OLS}: the minimum-norm least-squares estimator $\widehat{\boldsymbol{\beta}}_{\rm OLS}=\mat X^+\boldsymbol Y$, where $\mat X^+$ is the Moore--Penrose pseudoinverse. It is the limit of the gradient-flow path as $t\to\infty$.
	\item \emph{Oracle average}: the ensemble that minimizes the true risk $\calE_n$ over $\mathcal W_{K,M}$ with $M=3$, whose risk is $\mathcal L_n^{\rm or}$.
\end{itemize}
AWARE, checkpoint selection, and the oracle average use the same regular grid $t_k=kT/K$, $k=1,\ldots,K$. AWARE uses optimization tolerance $10^{-7}$ in \eqref{eq:gap} and $\rho=10^{-8}$ in the recovery step. The grid starts at $T/K$ and ends at $T$, so checkpoint selection can neither return the zero predictor $\widehat{\boldsymbol{\beta}}_0=\boldsymbol 0$ at the start of the path nor stop after $T$, whereas signed weights can extrapolate the path beyond either end of the grid. Every signal below is scaled so that $\boldsymbol{\beta}_*^\top\mat C_n\boldsymbol{\beta}_*=1$, and the simulated predictors have mean zero, so the zero predictor has excess risk exactly one; we use this value as a reference level.

We report mean excess risks and their standard errors (SE) over independent repetitions; intervals in the figures are mean $\pm1.96$ SE. Supplementary Section~\ref{supp:simulation-extension} gives implementation details, exact values, and numerical checks.

\subsection{Learning the Low-Rank Improvement}\label{sec:simulation-lowrank}
We examine prediction under rank-two covariance with equal nonzero eigenvalues and positive variance in every covariate. For each $n\in\{32,128,512,2048\}$, we generate 400 Gaussian samples with $p=2n$. Define
\begin{equation}\label{eq:lowrank-simulation-design}
 \begin{aligned}
 \boldsymbol{v}_{1,n}&=p^{-1/2}\boldsymbol{1}_p,\qquad
 \boldsymbol{v}_{2,n}=p^{-1/2}(\boldsymbol{1}_{p/2}^{\top},-\boldsymbol{1}_{p/2}^{\top})^{\top},\\
 \mat C_n=\mat P_n&=\boldsymbol{v}_{1,n}\boldsymbol{v}_{1,n}^{\top}
                    +\boldsymbol{v}_{2,n}\boldsymbol{v}_{2,n}^{\top},\\
 \boldsymbol{\beta}_*&=0.8\boldsymbol{v}_{1,n}+0.6\boldsymbol{v}_{2,n}.
 \end{aligned}
\end{equation}
The two loading vectors are orthonormal, so $\mat C_n$ has rank two and nonzero eigenvalues both equal to one, while $\operatorname{Var}(X_{ij})=(\mat C_n)_{jj}=2/p>0$ for every $j$. The signal variance is $\boldsymbol{\beta}_*^{\top}\mat C_n\boldsymbol{\beta}_*=1$. We take $\sigma^2=0.7$, $T=2\log2$, and $K=16$. Supplementary Section~\ref{supp:simulation-protocol} describes computation in the two factor coordinates.

\begin{figure}[!htbp]
\centering
\includegraphics[width=\linewidth]{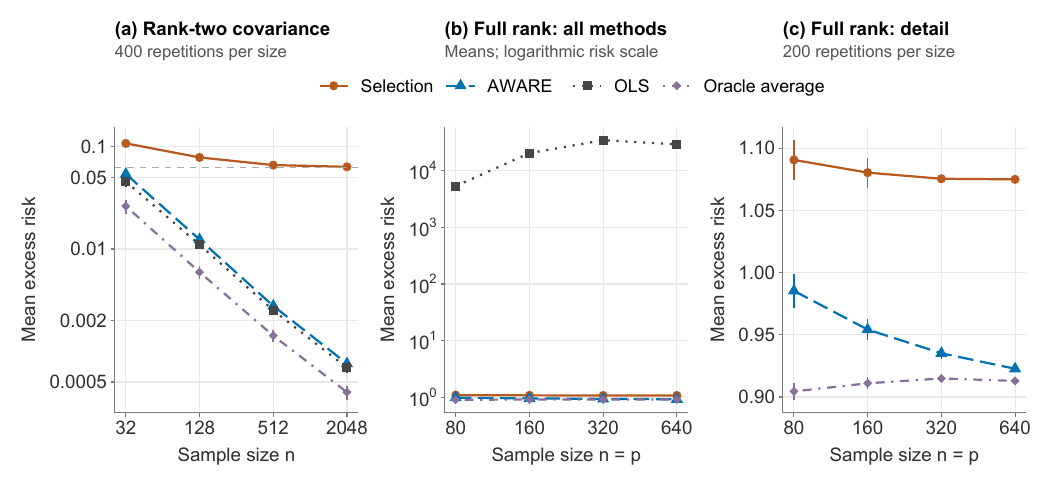}
\caption{Prediction as sample size increases. (a) Rank-two covariance, on logarithmic axes, with the reference level $1/16$. (b) Full-rank covariance with a weak-direction signal at $n=p\in\{80,160,320,640\}$, on logarithmic axes to include OLS. (c) Checkpoint selection, AWARE, and the oracle average in the setting of (b), on a linear vertical scale. The full-rank covariance has equally many eigenvalues 0.1 and 1.9, and the signal and noise variances equal one. Points are mean excess risks over 400 repetitions in (a) and 200 in (b,c); intervals in (a,c) are mean $\pm1.96$ SE. Panel (b) shows means only because OLS risks are highly variable. Exact values are in Supplementary Tables~\ref{tab:lowrank-numerics} and~\ref{tab:figure-fullrank}.}\label{fig:simulation-comparisons}
\end{figure}

Figure~\ref{fig:simulation-comparisons}(a) compares prediction risks in this setting. The mean risk of AWARE decreases from 0.0541 at $n=32$ to 0.00076 at $n=2048$, whereas that of checkpoint selection levels off near $e^{-2T}=1/16$, the best-checkpoint risk limit from the population-flow calculation in Supplementary Section~\ref{supp:proof-thm:checkpoint-dominance}, case (a). In the population flow the risk is $e^{-2t}$, which decreases throughout $[0,T]$, so the best checkpoint is the last one and selection is limited by the horizon. AWARE's signed weights can extrapolate the path beyond $T$, as the proof of Theorem~\ref{thm:checkpoint-dominance} does under Condition~\ref{cond:checkpoint-improvement}(a). The risk of AWARE is about twice the oracle risk at every sample size, so the two decrease at similar rates over the simulated sample sizes. OLS, which corresponds to $t=\infty$ and lies outside the interval $[0,T]$, also has vanishing risk in this fixed-rank setting, slightly below that of AWARE at every sample size (0.00069 against 0.00076 at $n=2048$). The advantage of AWARE in this experiment is thus over checkpoints in $[0,T]$, not over fits that may stop later. Supplementary Table~\ref{tab:lowrank-numerics} gives the exact values.

\subsection{Full-Rank Covariance with Separated Eigenvalues}\label{sec:simulation-fullrank}
We next consider a full-rank covariance with two groups of eigenvalues,
\[
 \mat C_n=\diag(\underbrace{0.1,\ldots,0.1}_{p/2},
                    \underbrace{1.9,\ldots,1.9}_{p/2}),
\]
so that the average predictor variance is one and the eigenvalue ratio is 19. We use $n=640$, $T=6$, $K=24$, $M=3$, and 200 repetitions per setting.

In the baseline setting the signal lies in the weak directions: the entries of $\boldsymbol{\beta}_*$ are equal in the block with eigenvalue 0.1 and zero in the other block. The predictors and noise are Gaussian with $\sigma^2=1$, and $p/n\in\{1/2,1,2\}$. At $p=n$ we vary this setting in five ways: noise variance $\sigma^2\in\{1/4,4\}$; Rademacher instead of Gaussian entries of $\mat Z$ and $\boldsymbol\varepsilon$; a \emph{balanced} signal with equal entries in all coordinates; a \emph{strong} signal confined to the block with eigenvalue 1.9; and an isotropic covariance $\mat C_n=\mat I_p$ with a balanced signal. Every signal is scaled so that $\boldsymbol{\beta}_*^\top\mat C_n\boldsymbol{\beta}_*=1$. These settings were chosen after an initial study at $n=160$, reported in Supplementary Table~\ref{tab:original-fullrank}, and before the samples analyzed here were generated. The initial study used mostly isotropic covariance and a two-block covariance with eigenvalues 0.2 and 1.8. In six of its nine settings AWARE had a larger mean risk than checkpoint selection, by up to $9.3\%$ (isotropic covariance with $\sigma^2=4$: 0.949 against 0.868), and it had a much smaller risk only with the weak-direction signal (0.884 against 1.034). Relative to that study, the present design separates the eigenvalues further, increases the sample size, and takes the weak-direction signal as its baseline.

\begin{table}[htbp]
\centering\small\setlength{\tabcolsep}{3.4pt}
\caption{Full-rank covariance at $n=640$: mean excess risk (SE) over 200 repetitions. Unless indicated, $p=n$, $\sigma^2=1$, sampling is Gaussian, and the covariance has equally many eigenvalues 0.1 and 1.9. ``Weak'', ``balanced'', and ``strong'' refer to the signal directions described in the text. Supplementary Table~\ref{tab:simulation-paired} gives the paired differences between AWARE and checkpoint selection.}\label{tab:fullrank-numerics}
\begin{tabular}{lcccc}
\toprule
Setting & OLS & Selection & AWARE & Oracle average \\
\midrule
Weak, $p/n=1/2$ & $1.01$ ($0.00835$) & 0.9868 (0.0046) & 0.6844 (0.0027) & 0.6780 (0.0026) \\
Weak, $p/n=1$ & $2.92\times10^{4}$ ($1.07\times10^{4}$) & 1.0749 (0.0006) & 0.9227 (0.0013) & 0.9129 (0.0011) \\
Weak, $p/n=2$ & $4.49$ ($0.0196$) & 1.1619 (0.0008) & 1.0424 (0.0011) & 1.0308 (0.0003) \\
Balanced signal & $1.29\times10^{5}$ ($7.70\times10^{4}$) & 0.4749 (0.0024) & 0.4710 (0.0024) & 0.4558 (0.0023) \\
Strong signal & $3.48\times10^{5}$ ($1.76\times10^{5}$) & 0.4269 (0.0022) & 0.4215 (0.0023) & 0.4078 (0.0021) \\
Weak, $\sigma^2=1/4$ & $1.31\times10^{4}$ ($6.37\times10^{3}$) & 1.0296 (0.0004) & 0.8564 (0.0015) & 0.8502 (0.0014) \\
Weak, $\sigma^2=4$ & $2.37\times10^{7}$ ($2.36\times10^{7}$) & 1.2581 (0.0019) & 1.0209 (0.0022) & 0.9946 (0.0008) \\
Weak, Rademacher & $8.90\times10^{5}$ ($8.25\times10^{5}$) & 1.0759 (0.0006) & 0.9262 (0.0013) & 0.9181 (0.0010) \\
Isotropic control & $9.30\times10^{4}$ ($5.95\times10^{4}$) & 0.6327 (0.0020) & 0.6318 (0.0021) & 0.6158 (0.0021) \\
\bottomrule
\end{tabular}

\end{table}

Table~\ref{tab:fullrank-numerics} reports the results. With weak-direction signals, AWARE reduces the mean risk of checkpoint selection by $30.65\%$, $14.15\%$, and $10.29\%$ at $p/n=1/2,1,2$. At $p=n$ its mean risk is 0.9227, against 1.0749 for selection and 0.9129 for the oracle average, so AWARE realizes most of the gain available to the oracle. The reductions are $16.82\%$ and $18.85\%$ at $\sigma^2=1/4$ and $4$, and $13.91\%$ under Rademacher sampling.

These reductions are relative to stopping at a grid time, and in the weak-direction settings the grid restricts checkpoint selection. Except at $p/n=1/2$, selection has mean risk above one and matches the mean risk of the oracle checkpoint (Supplementary Table~\ref{tab:simulation-paired}). Even the best checkpoint on the grid thus predicts worse, on average, than the zero predictor at $t=0$, just outside the grid, and part of each reduction reflects the position of the first grid point (see also Section~\ref{sec:simulation-sensitivity}). Relative to the zero predictor, AWARE reduces the risk by $7.73\%$ at $p=n$, by $14.36\%$ at $\sigma^2=1/4$, and by $7.38\%$ under Rademacher sampling. In the separate settings $p/n=2$ and $\sigma^2=4$, however, its risk exceeds one (1.0424 and 1.0209, respectively), so there it predicts worse than the zero predictor; at $p/n=2$ even the oracle average has risk above one (1.0308). At $p/n=1/2$ the horizon also limits selection. In the population flow, a checkpoint at time $t$ leaves the fraction $e^{-0.1t}$ of the signal in the weak directions unfitted, about $55\%$ at $T=6$, so every checkpoint in $[0,T]$ retains a large bias, whereas signed weights can extrapolate past $T$. The risk of AWARE, 0.6844, is far below that of the best grid checkpoint, 0.9618.

The gain depends on where the signal lies. In these full-rank settings, the gain is large  when the signal lies in directions with small eigenvalues, which gradient flow fits slowly, and there it depends on the time grid as described above.

OLS has a larger mean risk than AWARE in all nine settings. At $p=n$ its risk is extremely variable, because the smallest sample singular values are close to zero; Supplementary Table~\ref{tab:ols-tail} reports medians and upper quantiles.

\subsection{Sample Size and Tuning Parameters}\label{sec:simulation-sensitivity}
We examine the effects of the sample size and of the tuning parameters $M$ and $K$ under the covariance of Section~\ref{sec:simulation-fullrank}, with $p=n$, Gaussian sampling, and $\sigma^2=1$.

\begin{figure}[!htbp]
\centering
\includegraphics[width=\linewidth]{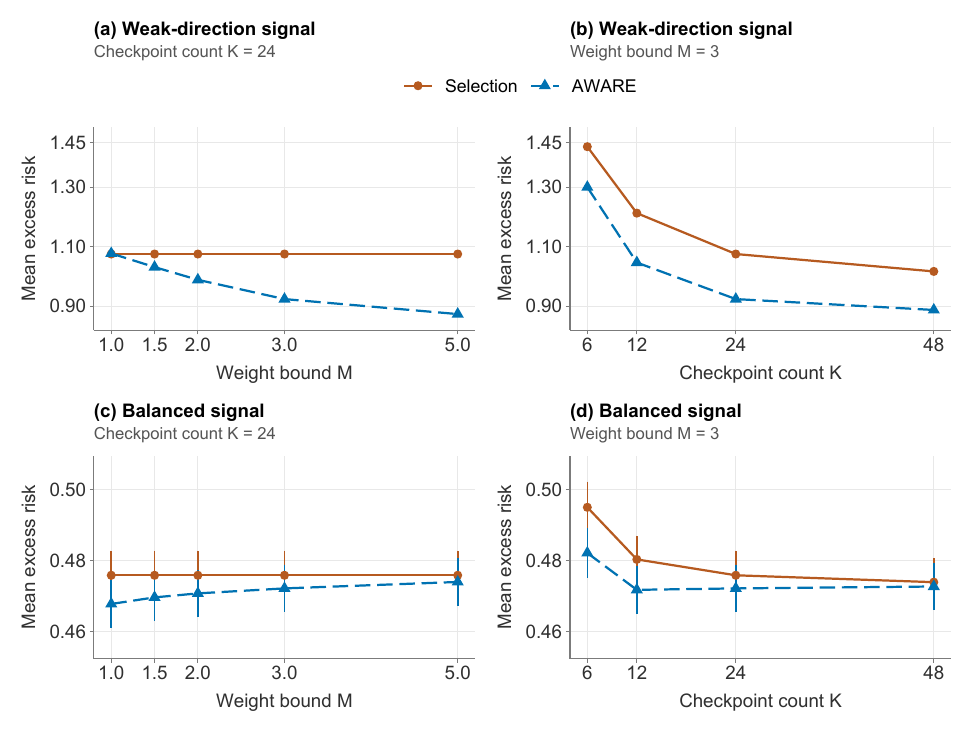}
\caption{Sensitivity to $M$ and $K$ for weak-direction (top) and balanced (bottom) signals under the covariance of Section~\ref{sec:simulation-fullrank}, at $n=p=640$ and $T=6$. Left: $M$ varies at $K=24$. Right: $K$ varies at $M=3$. Points and intervals are mean excess risk $\pm1.96$ SE over 100 repetitions. Vertical scales differ between rows. Supplementary Table~\ref{tab:simulation-sensitivity} gives exact values, including OLS.}\label{fig:tuning-sensitivity}
\end{figure}

\paragraph{Sample size.}
Figure~\ref{fig:simulation-comparisons}(b,c) varies $n\in\{80,160,320,640\}$ for the weak-direction signal, with $T=6$, $K=24$, $M=3$, and 200 repetitions per size. The mean risk of AWARE decreases from 0.9853 at $n=80$ to 0.9227 at $n=640$, and its reduction relative to checkpoint selection grows from $9.65\%$ to $14.15\%$. Checkpoint selection has risk above one at every sample size (1.0749--1.0905), whereas AWARE reduces the risk of the zero predictor by $1.47\%$ at $n=80$ and by $7.73\%$ at $n=640$. The gap between AWARE and the oracle average shrinks from 0.0807 to 0.0098: the cost of estimating the weights decreases as the sample size grows. Supplementary Table~\ref{tab:sample-size-numerics} gives the exact values.

\paragraph{Tuning parameters.}
Figure~\ref{fig:tuning-sensitivity} varies $M\in\{1,1.5,2,3,5\}$ at $K=24$ and $K\in\{6,12,24,48\}$ at $M=3$, for the weak-direction and balanced signals at $n=p=640$ and $T=6$, with 100 repetitions. For weak-direction signals a larger ensemble class helps: the mean risk of AWARE decreases from 1.0771 to 0.8734 as $M$ increases from 1 to 5, and from 1.2996 to 0.8872 as $K$ increases from 6 to 48. With convex weights ($M=1$) AWARE and checkpoint selection have nearly equal risk (1.0771 and 1.0751), so the gain in this setting comes from negative weights. Checkpoint selection also improves as $K$ increases, from 1.4356 to 1.0167, as its first grid point $T/K$ moves toward $t=0$ and its risk approaches that of the zero predictor. For balanced signals the risk of AWARE changes little: it rises from 0.4678 to 0.4740 as $M$ increases, and lies between 0.4718 and 0.4821 across the values of $K$. A larger class therefore helps when signed combinations are needed and has a small cost otherwise. For both signals and every $M>1$, the mean of $\|\widetilde{\boldsymbol{w}}\|_1$ equals $M$ to three decimals (Supplementary Table~\ref{tab:simulation-sensitivity}), so the bound is effectively binding and $M$ acts as a regularization parameter for the weights. We fix $M=3$ in advance; for weak-direction signals the risk is still decreasing at $M=5$, and for balanced signals $M=1$ gives a slightly smaller risk.

\FloatBarrier
\section{Real Data}\label{sec:real-data}
We apply AWARE to the prediction of immune cell proportions from DNA methylation measurements in data from the Alzheimer's Disease Neuroimaging Initiative (ADNI), and compare it with checkpoint selection and OLS.

\subsection{Data Processing and Validation Protocol}\label{sec:real-data-validation}
The data contain 611 participants with complete measurements. We consider two outcomes, the proportions of B cells and of CD4 T cells, each with its own panel of methylation predictors. We model the log-odds $Y=\log\{P/(1-P)\}$ of each proportion $P$. Every fit includes an unpenalized intercept, obtained by centering the predictors and the response within the training data; the centering is repeated after each leave-one-out deletion (Supplementary Section~\ref{supp:real-data-intercept}).

We evaluate the methods by five-fold cross-validation, repeated over 20 random partitions of the participants. The same partitions are used for both outcomes and for all methods; Supplementary Section~\ref{supp:real-data-protocol} describes their construction. Within each training set of 488 or 489 participants, checkpoint selection and AWARE are fitted as in Section~\ref{sec:simulation-design}, on the same grid $t_k=kT/K$. We set $T=c_T/\sqrt p$ with $c_T\in\{10,20,50\}$, fix $M=3$, and take $K\in\{5,10,20,50\}$; results are reported for every combination. OLS is the minimum-norm least-squares fit with an intercept.

We measure prediction error by the normalized mean squared error (NMSE), the mean squared error on held-out participants divided by the sample variance of the response over all $n=611$ participants:
\[
 s_Y^2=\frac{1}{n-1}\sum_{i=1}^n(Y_i-\overline Y)^2,
 \qquad \operatorname{NMSE}=\operatorname{MSE}/s_Y^2.
\]
We report the mean NMSE over the 20 repetitions and its SE, which reflects variation across partitions. All repetitions partition the same 611 participants, so the SE does not include sampling variation in the participants and understates the uncertainty about prediction error for new participants. For the same reason, a result that holds in all 20 repetitions shows consistency across partitions of these data, not independent replication.

\subsection{B-cell Proportion Prediction}\label{sec:real-data-results}
\begin{figure}[!htbp]
\centering
\includegraphics[width=\linewidth]{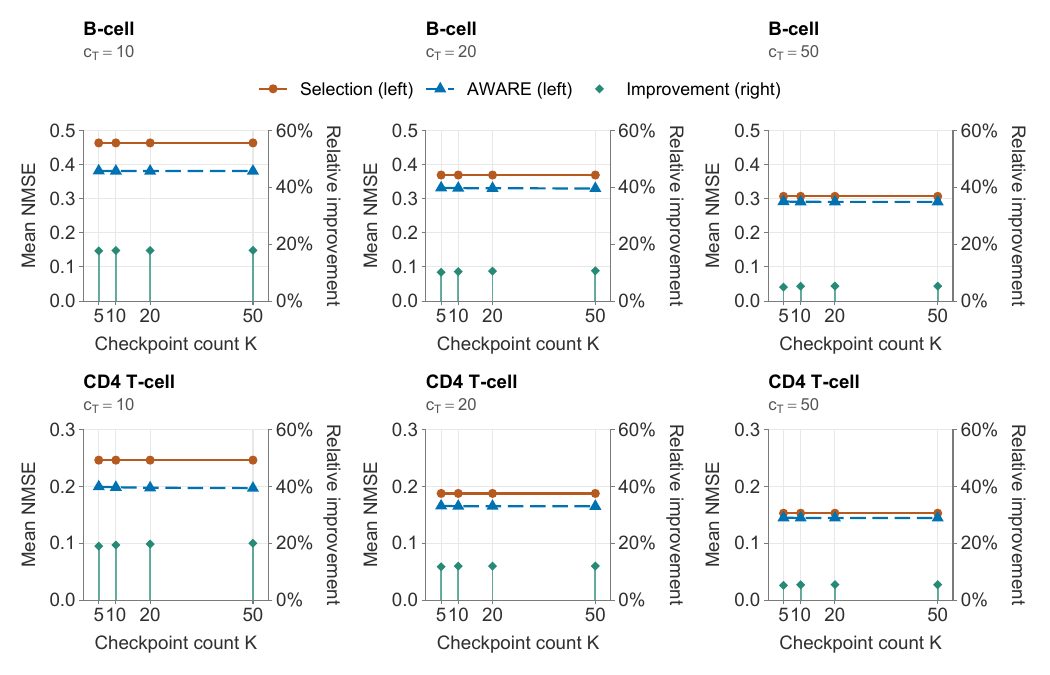}
\caption{ADNI prediction: B-cell log-odds in the top row ($p=401$) and CD4 T-cell log-odds in the bottom row ($p=348$). Columns correspond to $c_T=10,20,50$ in $T=c_T/\sqrt p$, with $M=3$. Orange circles and blue triangles show the mean held-out NMSE of checkpoint selection and AWARE (left axis). Green diamonds show the percentage reduction of AWARE relative to selection, $100(1-\overline{\operatorname{NMSE}}_{\rm syn}/\overline{\operatorname{NMSE}}_{\rm sel})$ (right axis). Intervals are $\pm1$ SE over 20 five-fold partitions of the 611 participants; Supplementary Section~\ref{supp:real-data-checks} describes the SE of the percentage reduction. Exact values are in Supplementary Tables~\ref{tab:adni} and~\ref{tab:adni-cd4t}.}\label{fig:adni-prediction}
\end{figure}

The predictors are 401 methylation measurements in fifteen genes: CD19, MS4A1, CD79A, CD79B, PAX5, CD22, BLK, BANK1, VPREB3, CD37, TNFRSF13C, CR2, FCRL1, EBF1, and CD72. The top row of Figure~\ref{fig:adni-prediction} shows the results; Supplementary Table~\ref{tab:adni} gives the exact values.

AWARE has a smaller error than checkpoint selection at every setting, and in all 20 repetitions of every setting. At $c_T=10$, its mean NMSE is 0.3806--0.3813 across the four values of $K$, against 0.4631 for checkpoint selection, a reduction of $17.66\%$--$17.81\%$. At $c_T=20$, the errors are 0.3298--0.3317 and 0.3691, a reduction of $10.12\%$--$10.64\%$. At $c_T=50$, they are 0.2905--0.2916 and 0.3067, a reduction of $4.92\%$--$5.27\%$. A longer horizon thus lowers the error of both methods and narrows the gap between them, and the results change little with $K$. Checkpoint selection has the same error for every $K$ at each horizon, and its error falls as $c_T$ increases. Both features are consistent with selection returning the final checkpoint $t_K=T$, which belongs to every grid; selection would then be limited by the horizon, not by its choice of stopping time.

OLS has mean NMSE 1.2263 (SE 0.0259), which exceeds 1.0018 (SE 0.0006), the NMSE of predicting by the training mean. Relative to OLS, checkpoint selection reduces the mean error by $62.24\%$, $69.90\%$, and $74.99\%$ at $c_T=10,20,50$, and AWARE by $68.90\%$--$68.96\%$, $72.95\%$--$73.11\%$, and $76.22\%$--$76.31\%$. AWARE has a smaller error than OLS in all 20 repetitions of every setting.

\subsection{CD4 T-cell Proportion Prediction}\label{sec:real-data-cd4t}
The predictors are 348 methylation measurements. The bottom row of Figure~\ref{fig:adni-prediction} shows the results; Supplementary Table~\ref{tab:adni-cd4t} gives the exact values.

The pattern is the same as for B cells. At $c_T=10$, AWARE has mean NMSE 0.1968--0.1993, against 0.2460 for checkpoint selection, a reduction of $18.97\%$--$20.01\%$. At $c_T=20$, the errors are 0.1651--0.1655 and 0.1875, a reduction of $11.73\%$--$11.99\%$. At $c_T=50$, they are 0.1444--0.1448 and 0.1528, a reduction of $5.22\%$--$5.46\%$. AWARE again has a smaller error than selection in all 20 repetitions of every setting. As for B cells, the error of checkpoint selection is the same for every $K$ and decreases as $c_T$ increases.

OLS has mean NMSE 0.3363 (SE 0.0045), and the training mean 1.0016 (SE 0.0005). Relative to OLS, checkpoint selection reduces the mean error by $26.84\%$--$54.57\%$ across the settings and AWARE by $40.72\%$--$57.05\%$. AWARE has a smaller error than OLS in all 20 repetitions of every setting.

\FloatBarrier
\section{Discussion}\label{sec:discussion}
Recursive learning on synthetic outcomes adds no measurements, yet it can improve prediction. For least-squares gradient flow we have shown why: every recursive predictor is exactly a signed ensemble of checkpoints along the original training path. Combining checkpoints from different training times can offset their errors and produce shrinkage patterns that no single stopping time can produce.
We focus on the linear model in this paper for the ease of presentation. The equivalence in Theorem~\ref{thm:forward} extends directly to regression in a reproducing kernel Hilbert space (RKHS) \citep{zhang2024spectral}, including the neural tangent kernel (NTK) regression related to deep learning \citep{jacot2018ntk,lee2019wide}. However, establishing oracle guarantees for checkpoint weight selection in these settings requires further study.

AWARE turns this representation into a procedure. It selects the checkpoint weights jointly by a convex leave-one-out criterion, computes that criterion from a single spectral decomposition of the data, and returns the stage weights of a recursive procedure that reproduces the perturbed ensemble exactly. Its risk is asymptotically that of the best bounded signed ensemble on a fixed grid (Theorem~\ref{thm:fixed-grid}) and, under grid refinement, over the training interval (Theorem~\ref{thm:relative}). Under grid refinement and additional conditions, AWARE outperforms every checkpoint with probability tending to one (Theorem~\ref{thm:checkpoint-dominance}).
The numerical results agree with the theory and show where the gains arise. 

Several questions remain open. The horizon $T$ and the bound $M$ are fixed in advance in this paper, and choosing them from the data is a natural next step. Our analysis focuses on the linear model. Extending the insights to the case of modern AI training is of great future research interest. Recursive schemes that generate synthetic covariates as well as synthetic outcomes are another direction. More broadly, it is an important and promising research direction to investigate how far the correspondence between recursive learning and checkpoint ensembling extends to more general models and recursive learning schemes.

\bibliographystyle{apalike}
\bibliography{synthetic_GF}

\clearpage
\section*{Supplementary Material}
\addcontentsline{toc}{section}{Supplementary Material}
\setcounter{section}{0}
\setcounter{subsection}{0}
\setcounter{equation}{0}
\setcounter{theorem}{0}
\setcounter{corollary}{0}
\setcounter{proposition}{0}
\setcounter{lemma}{0}
\setcounter{condition}{0}
\setcounter{table}{0}
\renewcommand{\thesection}{S\arabic{section}}
\renewcommand{\theequation}{S\arabic{equation}}
\renewcommand{\thetheorem}{S\arabic{theorem}}
\renewcommand{\thecorollary}{S\arabic{corollary}}
\renewcommand{\theproposition}{S\arabic{proposition}}
\renewcommand{\thelemma}{S\arabic{lemma}}
\renewcommand{\thecondition}{S\arabic{condition}}
\renewcommand{\thetable}{S\arabic{table}}
\renewcommand{\theHsection}{supp.\arabic{section}}
\renewcommand{\theHequation}{supp.\arabic{equation}}
\renewcommand{\theHtheorem}{supp.\arabic{theorem}}
\renewcommand{\theHcorollary}{supp.\arabic{corollary}}
\renewcommand{\theHproposition}{supp.\arabic{proposition}}
\renewcommand{\theHlemma}{supp.\arabic{lemma}}
\renewcommand{\theHcondition}{supp.\arabic{condition}}
\renewcommand{\theHtable}{supp.\arabic{table}}

This supplement contains the proofs of the results in the main text, the auxiliary results that these proofs use, and the computational and numerical details of Adaptively Weighted synthetic outcome-Augmented Recursive Ensembling (AWARE). Notation follows the main text; additional notation is collected at the end of this introduction. The risk $\calE_n$ is conditional on the observed training sample, as in \eqref{eq:risk}. A bar denotes the noise-averaged risk introduced in Section~\ref{sec:weight-optimality}.

\paragraph{Organization.}
The supplement has three parts.
\begin{itemize}
 \item \emph{Algebra and computation} (Sections~\ref{supp:algebra}--\ref{supp:residuals}). Section~\ref{supp:algebra} represents a recursive learning procedure as a checkpoint ensemble and gives conditions for recovering a recursive learning procedure from ensemble weights on a regular grid. Section~\ref{supp:residuals} justifies the leave-one-out criterion, derives the rank-one residual formula, and verifies the stopping certificate of the weight optimizer.
 \item \emph{Statistical guarantees} (Sections~\ref{sec:statistical-properties}--\ref{app:residual-accuracy}). Section~\ref{sec:statistical-properties} states the accuracy of the leave-one-out criterion and compares estimated with oracle weights on a fixed dictionary. Section~\ref{supp:oracle-proofs} proves the two oracle theorems, and Section~\ref{supp:example-proofs} proves the checkpoint comparisons. Sections~\ref{app:kernel} and~\ref{app:residual-accuracy} contain the technical proofs of the statistical and numerical error bounds.
 \item \emph{Simulation and real-data results} (Sections~\ref{supp:simulation-extension}--\ref{supp:real-data}). The tables give simulation risks and held-out prediction errors for the two ADNI outcomes.
\end{itemize}
The following table locates the main proofs and summarizes their arguments.
\begin{center}
{\linespread{1.15}\selectfont\small
\begin{tabular}{@{}p{0.33\linewidth}p{0.08\linewidth}p{0.53\linewidth}@{}}
\toprule
\raggedright Result & \raggedright Proof & \raggedright Main ingredients\tabularnewline
\midrule
\raggedright Theorem~\ref{thm:forward} (equivalence and recovery) & \raggedright \ref{supp:proof-thm:forward} & \raggedright Laplace transforms of the stage filters; coefficient tails of polynomials in $h_t(\mu)$\tabularnewline
\raggedright Proposition~\ref{prop:perturb} (recovery after perturbation) & \raggedright \ref{supp:proof-prop:perturb} & \raggedright recovery moments are affine in the perturbation size\tabularnewline
\raggedright Rank-one formulas in Section~\ref{sec:rank-one} & \raggedright \ref{supp:rank-one} & \raggedright secular equation of a rank-one update; deflation\tabularnewline
\raggedright Certificate \eqref{eq:gap} & \raggedright \ref{supp:optimization} & \raggedright linear minimization over $\mathcal W_{K,M}$; convexity\tabularnewline
\raggedright Theorem~\ref{thm:fixed-grid} (fixed grid) & \raggedright \ref{supp:proof-thm:fixed-grid} & \raggedright Lemma~\ref{thm:kernel} on a fixed grid; Proposition~\ref{thm:oracle}; recovery bound of Section~\ref{supp:recovery-error}\tabularnewline
\raggedright Proposition~\ref{prop:measure-grid} (discretization) & \raggedright \ref{supp:proof-prop:measure-grid} & \raggedright cellwise discretization of signed measures; weak-* compactness\tabularnewline
\raggedright Theorem~\ref{thm:relative} (training path) & \raggedright \ref{supp:proof-thm:relative} & \raggedright Lemma~\ref{thm:kernel} uniformly in time; Propositions~\ref{thm:oracle} and~\ref{prop:measure-grid}; recovery bound\tabularnewline
\raggedright Proposition~\ref{prop:twomodel} (two checkpoints) & \raggedright \ref{supp:proof-prop:twomodel} & \raggedright risk expansion along the line through two checkpoints\tabularnewline
\raggedright Proposition~\ref{prop:lowrank-oracle} (low rank) & \raggedright \ref{supp:proof-prop:lowrank-oracle} & \raggedright uniform risk convergence, polynomial root count and signed extrapolation\tabularnewline
\raggedright Proposition~\ref{prop:strict} (full rank) & \raggedright \ref{app:strict} & \raggedright Marchenko--Pastur limit; comparison with the ridge filter $1/(1+\mu)$\tabularnewline
\raggedright Proposition~\ref{prop:ridge-comparison} (ridge) & \raggedright \ref{supp:ridge-comparison} & \raggedright spectral interpolation and risk bounds for the two covariance blocks\tabularnewline
\raggedright Theorem~\ref{thm:checkpoint-dominance} (strict improvement) & \raggedright \ref{supp:proof-thm:checkpoint-dominance} & \raggedright positive oracle gap under Condition~\ref{cond:checkpoint-improvement}; additive bound \eqref{eq:path-error-decomposition}\tabularnewline
\raggedright Lemma~\ref{thm:kernel} (criterion accuracy) & \raggedright \ref{app:kernel} & \raggedright leave-two-out decoupling; deletion stability; time mesh\tabularnewline
\raggedright Proposition~\ref{prop:residual-accuracy} (numerical accuracy) & \raggedright \ref{app:residual-accuracy} & \raggedright Cauchy--Schwarz over observations; matrix-function perturbation\tabularnewline
\bottomrule
\end{tabular}}
\end{center}

\paragraph{How the prediction guarantees fit together.}
The three prediction theorems in Section~\ref{sec:continuous-weights} use the same risk decomposition. Let $\widehat{\boldsymbol{w}}$ be the computed weights in \eqref{eq:estimator} on the regular grid $t_k=kT/K$, and let $\widetilde{\boldsymbol{w}}$ be their perturbation used in \eqref{eq:synthetic-estimator}, so that $\calE_n(\widehat{\boldsymbol{\beta}}_{\rm syn})=\calE_n(\widetilde{\boldsymbol{w}})$. Then
\[
 \calE_n(\widehat{\boldsymbol{\beta}}_{\rm syn})-\mathcal L_n^{\rm path}
 =\underbrace{\calE_n(\widetilde{\boldsymbol{w}})-\calE_n(\widehat{\boldsymbol{w}})}_{\text{recovery}}
 +\underbrace{\calE_n(\widehat{\boldsymbol{w}})-\mathcal L_n^{\rm or}}_{\text{weight estimation}}
 +\underbrace{\mathcal L_n^{\rm or}-\mathcal L_n^{\rm path}}_{\text{grid restriction}}.
\]
Section~\ref{supp:recovery-error} bounds the recovery term by $\rho_nH_n^{\rm rec}$, Proposition~\ref{thm:oracle} bounds the weight-estimation term by $2M^2(\Gamma_n+\mathsf E_n)+\delta_n$, and Proposition~\ref{prop:measure-grid} bounds the grid term by $(T/K)G_n^{\rm grid}$. The random factors $H_n^{\rm rec}$ and $G_n^{\rm grid}$ are $O_p(1)$, $\mathsf E_n$ and $\delta_n$ are the numerical errors in Condition~\ref{cond:computation}, and Lemma~\ref{thm:kernel} bounds the statistical error $\Gamma_n$. Theorem~\ref{thm:fixed-grid} compares AWARE with $\mathcal L_n^{\rm or}$ and therefore uses only the first two terms, with the fixed-grid error $\Gamma_{n,K}$ in place of $\Gamma_n$. Theorem~\ref{thm:relative} uses all three terms. Theorem~\ref{thm:checkpoint-dominance} combines the decomposition with a positive gap between the best checkpoint and $\mathcal L_n^{\rm path}$.

\paragraph{Additional notation and conventions.}
For matrices, $\|\cdot\|_{\op}$ and $\|\cdot\|_F$ denote the operator and Frobenius norms, and $x_+=\max\{x,0\}$. For $\boldsymbol{a},\boldsymbol{b}\in\R^p$, write $\langle\boldsymbol{a},\boldsymbol{b}\rangle_{\mat R_n}=\boldsymbol{a}^\top\mat R_n\boldsymbol{b}$, so that $\|\boldsymbol{a}\|_{\mat R_n}^2=\langle\boldsymbol{a},\boldsymbol{a}\rangle_{\mat R_n}$. For a scalar random variable $U$, write $\|U\|_{L^q}=(\E|U|^q)^{1/q}$; $O_{L^q}(a_n)$ and $o_{L^q}(a_n)$ mean that this norm is respectively $O(a_n)$ and $o(a_n)$.
The notation $\E_\varepsilon[\,\cdot\mid\mat X]$ averages over training noise with the predictors fixed, and $\E_{\mat X}$ averages over the predictors. A bar on $\calE_n$ denotes averaging over training noise for a rule fixed conditional on $\mat X$; an outer $\E$ includes all randomness of the fitted procedure.
For a finite signed measure $\nu$, let $|\nu|$ be its total-variation measure, so $\|\nu\|_{\TV}=|\nu|(\mathbb R)$. All data-dependent choices are measurable; when a minimizer is not unique, use a measurable tie-breaking rule. The following symbols recur in the proofs.
\begin{center}
{\linespread{1.15}\selectfont\small
\begin{tabular}{@{}p{0.27\linewidth}p{0.69\linewidth}@{}}
\toprule
\raggedright Symbol & \raggedright Meaning\tabularnewline
\midrule
\raggedright $\widehat{\boldsymbol{\beta}}_t^{(-\mathcal I)}$ & \raggedright zero-start gradient-flow fit omitting the observations in $\mathcal I$, with denominator $n$; $\widehat{\boldsymbol{\beta}}_t^{(-i)}$ omits observation $i$\tabularnewline
\raggedright $\boldsymbol{B}_t$, $K_n(s,t)$ & \raggedright checkpoint error $\boldsymbol{\beta}_*-\widehat{\boldsymbol{\beta}}_t$ and cross-risk $\langle\boldsymbol{B}_s,\boldsymbol{B}_t\rangle_{\mat R_n}$ (Section~\ref{sec:loo-intuition})\tabularnewline
\raggedright $e_i(t)$, $\widehat K_n(s,t)$ & \raggedright leave-one-out residual and average residual cross-product (Section~\ref{sec:loo-intuition})\tabularnewline
\raggedright $\mat A_n,\widehat{\mat A}_n,\check{\mat A}_n,\mat A_n^\circ$ & \raggedright realized, estimated, computed, and noise-averaged cross-risk matrices on the dictionary (table in Section~\ref{sec:weight-optimality})\tabularnewline
\raggedright $\mathcal L_n^{\rm or}$, $\mathcal L_n^{\rm path}$, $\overline{\mathcal L}_n^{\rm or}$ & \raggedright oracle risks on the dictionary, along the training path, and after averaging over training noise\tabularnewline
\raggedright $\Gamma_n$, $\Gamma_{n,K}$ & \raggedright statistical error of the centered criterion over $[0,T]^2$ and over the dictionary, \eqref{eq:gamma} and \eqref{eq:finite-errors}\tabularnewline
\raggedright $\Lambda_{n,K}$ & \raggedright deviation of the realized from the noise-averaged cross-risk on the dictionary, \eqref{eq:finite-errors}\tabularnewline
\raggedright $\mathsf E_n$, $\delta_n$ & \raggedright numerical error in the criterion matrix and optimization gap (Condition~\ref{cond:computation})\tabularnewline
\raggedright $L_n$, $V_n$, $B_{n,T}$ & \raggedright $\|\mat S\|_{\op}$, $\|\boldsymbol{Y}\|^2/n$, and $\sup_{t\le T}\|\widehat{\boldsymbol{\beta}}_t\|$\tabularnewline
\raggedright $H_n^{\rm rec}$, $G_n^{\rm grid}$ & \raggedright $O_p(1)$ factors in the recovery and grid-restriction bounds, \eqref{eq:perturb-risk-bound} and \eqref{eq:grid-gap-factor}\tabularnewline
\raggedright $\Psi_n$, $\Phi_n$ & \raggedright residual envelope $n^{-1}\sum_i\sup_{t\le T}e_i(t)^2$ and residual-derivative energy $n^{-1}\sum_i\int_0^T\dot e_i(t)^2\,dt$\tabularnewline
\bottomrule
\end{tabular}}
\end{center}

\section{Checkpoint Representation and Recursive Recovery}\label{supp:algebra}
We prove Theorem~\ref{thm:forward} and Proposition~\ref{prop:perturb}: a recursive learning procedure produces a checkpoint ensemble, and a small perturbation allows an ensemble on a regular grid to be implemented as a recursive learning procedure. We first collect the path and risk bounds used here and in the later proofs.

\subsection{Moment, Path, and Risk Bounds}\label{supp:basic-bounds}
We collect the moment and path bounds used throughout the proofs, then derive the risk envelope and a matrix perturbation inequality.

Write $\boldsymbol{m}_{Z,n}=\E\boldsymbol{Z}_i$, so $\boldsymbol{m}_n=\mat C_n^{1/2}\boldsymbol{m}_{Z,n}$ and
\[
 \mat R_n=\mat C_n^{1/2}(\mat I_p+\boldsymbol{m}_{Z,n}\boldsymbol{m}_{Z,n}^\top)\mat C_n^{1/2}.
\]
Jensen's inequality and \eqref{eq:subgaussian-design} give $\|\boldsymbol{m}_{Z,n}\|\le K_Z\sqrt{\log2}$, hence
\[
 \mat C_n\preceq\mat R_n\preceq(1+K_Z^2\log2)\mat C_n.
\]
Thus both matrices have uniformly bounded operator norms. In subsequent bounds, enlarge the fixed constant $C$ if necessary, for example to $(1+K_Z^2\log2)C$, so that it also bounds $\|\mat R_n\|_{\op}$. In purely pathwise inequalities, $C$ and $B$ may be any finite bounds on $\|\mat R_n\|_{\op}$ and $\|\boldsymbol{\beta}_*\|$ for the sample under consideration.

Let $L_n=\|\mat H\|_{\op}=\|\mat S\|_{\op}$ and $V_n=\|\boldsymbol{Y}\|^2/n$. For every finite horizon $T$, the spectral representation in \eqref{eq:flow} gives
\begin{equation}\label{eq:full-path-bounds}
 \sup_{0\le t\le T}\|\widehat{\boldsymbol{\beta}}_t\|^2\le TV_n,
 \qquad
 \sup_{0\le t\le T}\|\dot{\widehat{\boldsymbol{\beta}}}_t\|^2\le L_nV_n.
\end{equation}
On the sample spectrum, $\mu g_t(\mu)^2\le t$ and $\mu e^{-2t\mu}\le L_n$; applying these inequalities to the singular-value representation proves \eqref{eq:full-path-bounds}.
For $\boldsymbol{w}\in\mathcal W_{K,M}$, the mass-one constraint gives
\[
 \boldsymbol{\beta}_*-\widehat{\boldsymbol{\beta}}_{\boldsymbol{w}}=\sum_k w_k\boldsymbol{B}_{t_k},
 \qquad \calE_n(\boldsymbol{w})=\boldsymbol{w}^\top\mat A_n\boldsymbol{w}.
\]
The matrix $\mat A_n$ is a Gram matrix in the seminorm induced by $\mat R_n$, hence positive semidefinite. Also, $\|\widehat{\boldsymbol{\beta}}_{\boldsymbol{w}}\|\le M\sqrt{TV_n}$. Combining this with $\|\mat R_n\|_{\op}\le C$, $\|\boldsymbol{\beta}_*\|\le B$, and $(a+b)^2\le2a^2+2b^2$ gives the uniform risk envelope
\begin{equation}\label{eq:envelope}
 \calE_n(\boldsymbol{w})\le2CB^2+2CM^2TV_n.
\end{equation}
Integrating against $|\nu|$ gives the same bound for every $\nu\in\mathcal V_{T,M}$. The finite-dictionary minimum in \eqref{eq:finite-oracle} exists because $\mathcal W_{K,M}$ is compact and $\calE_n$ is continuous in $\boldsymbol{w}$.

For later matrix comparisons, positive semidefinite matrices $\mat A,\mat D$ satisfy
\[
 e^{-t\mat A}-e^{-t\mat D}
 =\int_0^t e^{-(t-u)\mat A}(\mat D-\mat A)e^{-u\mat D}\,du.
\]
Both exponentials are contractions. Integrating once more for $g_t$ gives
\begin{equation}\label{eq:matrix-function-stability}
 \begin{aligned}
 \|e^{-t\mat A}-e^{-t\mat D}\|_{\op}
 &\le t\|\mat A-\mat D\|_{\op},\\
 \|g_t(\mat A)-g_t(\mat D)\|_{\op}
 &\le(t^2/2)\|\mat A-\mat D\|_{\op}.
 \end{aligned}
\end{equation}
The bounds hold uniformly over the spectra of both matrices.

\subsection{Proof of Theorem~\ref{thm:forward}}\label{supp:proof-thm:forward}
We first express each stage as an ensemble on the original training path, then construct the stage weights that recover a regular-grid ensemble under the stated recovery condition.

\begin{proof}
\emph{Part (i): from the recursive learning procedure to an ensemble.}
The gradient of \eqref{eq:weighted-synthetic-loss} is $\mat X^\top(\mat X\boldsymbol{\beta}-\widetilde{\boldsymbol{Y}}_k)/n$. Thus this objective differs from the mixed-response least-squares loss only by a term independent of $\boldsymbol{\beta}$, and its finite-time solution is \eqref{eq:cascade}.
Let $q_k(\mu)$ be the multiplier applied by stage $k$ to the minimum-norm least-squares coefficient in a sample eigendirection with eigenvalue $\mu>0$. The recursion in \eqref{eq:cascade} gives
\[
 q_1(\mu)=h_{\tau_1}(\mu),\qquad
 q_k(\mu)=h_{\tau_k}(\mu)\{1-\xi_k+\xi_kq_{k-1}(\mu)\},\quad 2\le k\le K.
\]
It is simpler to track the residual filter $\phi_k=1-q_k$, which satisfies
\[
 \phi_1(\mu)=e^{-\tau_1\mu},\qquad
 \phi_k(\mu)=e^{-\tau_k\mu}+\xi_k(1-e^{-\tau_k\mu})\phi_{k-1}(\mu),\quad 2\le k\le K.
\]
Translation of a measure by $\tau_k$ multiplies its Laplace transform by $e^{-\tau_k\mu}$. Hence this is exactly the Laplace-transform recursion of \eqref{eq:measure}.

The initial measure $\nu_1$ has mass one and total variation one. For $k\ge2$, translation preserves mass and total variation, so the recursion gives mass $1+\xi_k(1-1)=1$ and
\[
 \|\nu_k\|_{\TV}\le1+2|\xi_k|\|\nu_{k-1}\|_{\TV}.
\]
Its support is contained in the union of $\{\tau_k\}$, the support of $\nu_{k-1}$, and that support translated by $\tau_k$. Induction therefore gives the stated nonempty subset sums and the upper time bound.

Because $\nu_k$ has mass one,
\[
 q_k(\mu)=\int(1-e^{-u\mu})\,d\nu_k(u).
\]
Dividing by $\mu$ on the positive sample spectrum gives the coefficient identity \eqref{eq:forward}. The null space causes no additional term: $\mat X^\top\boldsymbol{Y}$ has zero projection onto it. All these identities hold for each fixed sample, including after the parameters have been chosen from that sample.

\emph{Part (ii): from a regular-grid ensemble to a recursive learning procedure.}
Put $u=h_t(\mu)=1-e^{-t\mu}$, so that $e^{-kt\mu}=(1-u)^k$. On each sample eigendirection, both the ensemble and a recursive learning procedure with common duration $t$ act through polynomials in $u$, so it suffices to match polynomial coefficients. Since $w_K\ne0$, the ensemble multiplier is the degree-$K$ polynomial
\[
 P(u)=\sum_{k=1}^Kw_k\{1-(1-u)^k\}=\sum_{j=1}^Ka_ju^j,
 \qquad a_j=(-1)^{j+1}\sum_{k=j}^K\binom kj w_k.
\]
A polynomial without constant term is determined by its coefficient tails $\bar a_j:=\sum_{\ell=j}^Ka_\ell$, $1\le j\le K$, because $a_j=\bar a_j-\bar a_{j+1}$ with $\bar a_{K+1}=0$. Pascal's rule gives the telescoping identity $\sum_{\ell=j}^k(-1)^{\ell+1}\binom k\ell=(-1)^{j+1}\binom{k-1}{j-1}$ for $1\le j\le k$, and therefore
\[
 \bar a_j=(-1)^{j+1}M_j(\boldsymbol{w}),
 \qquad \bar a_1=P(1)=1.
\]
For a recursive learning procedure with $\tau_1=\cdots=\tau_K=t$, the stage multipliers of part (i) are $q_k(\mu)=Q_k(u)$, where
\[
 Q_1(u)=u,\qquad Q_k(u)=u\{1-\xi_k+\xi_kQ_{k-1}(u)\},\quad k\ge2.
\]
Every $Q_k$ satisfies $Q_k(1)=1$, and multiplication by $u$ shifts every coefficient by one position. Hence the first tail of $Q_k$ equals one, and for $j\ge2$ its $j$th tail equals $\xi_k$ times the $(j-1)$st tail of $Q_{k-1}$. After the initial fit and $K-1$ synthetic-outcome stages, the tails of $Q_K$ are
\[
 1\quad(j=1),\qquad \xi_K\xi_{K-1}\cdots\xi_{K-j+2}\quad(2\le j\le K).
\]
They equal the tails $\bar a_j$ of $P$ if and only if $\bar a_{j+1}=\xi_{K-j+1}\bar a_j$ for $1\le j<K$. Under the recovery condition every $\bar a_j$ is nonzero, so these equations have the unique solution
\[
 \xi_{K-j+1}=\bar a_{j+1}/\bar a_j=-M_{j+1}(\boldsymbol{w})/M_j(\boldsymbol{w}),
 \qquad 1\le j<K.
\]
With these stage weights, $Q_K$ and $P$ have the same tails and hence the same coefficients. The resulting $K$-stage recursive learning procedure with common duration $t$ therefore has the same spectral multiplier as the ensemble, and, as in part (i), it produces the same fitted coefficient for every sample.

Finally, for convex weights with $w_K>0$,
\[
 M_j(\boldsymbol{w})\ge\binom{K-1}{j-1}w_K>0,
 \qquad 1\le j\le K.
\]
They therefore satisfy the recovery condition. When $K=1$, $w_1=1$ and the starting checkpoint already gives the required predictor.
\end{proof}

\subsection{Proof of Proposition~\ref{prop:perturb}}\label{supp:proof-prop:perturb}
We show that an arbitrarily small feasible perturbation makes every recovery moment nonzero.

\begin{proof}
\emph{Step 1: avoid the finitely many forbidden values.}
Linearity and the mass-one constraint give
\[
 M_1(\widetilde{\boldsymbol{w}})=1,\qquad
 M_j(\widetilde{\boldsymbol{w}})=(1-\alpha)M_j(\boldsymbol{w})
             +\alpha\binom{K-1}{j-1},\quad 2\le j\le K.
\]
For each $j\ge2$, the last affine function is positive at $\alpha=1$, so it is not identically zero and has at most one root. Thus at most $K-1$ distinct values of $\alpha$ are forbidden. The $K$ candidates in \eqref{eq:perturb} are distinct, so at least one avoids every root.

\emph{Step 2: preserve feasibility and control the weight change.}
Every candidate satisfies $0<\alpha\le\rho<1$. Consequently,
\begin{align*}
 \boldsymbol{1}^\top\widetilde{\boldsymbol{w}}&=(1-\alpha)\boldsymbol{1}^\top\boldsymbol{w}+\alpha=1,\\
 \|\widetilde{\boldsymbol{w}}\|_1&\le(1-\alpha)\|\boldsymbol{w}\|_1+\alpha
                      \le(1-\alpha)M+\alpha\le M,\\
 \|\widetilde{\boldsymbol{w}}-\boldsymbol{w}\|_1
 &=\alpha\|\boldsymbol{e}_K-\boldsymbol{w}\|_1
 \le\alpha(1+\|\boldsymbol{w}\|_1)\le\rho(M+1).
\end{align*}
This proves feasibility and the dimension-independent perturbation bound.

\emph{Step 3: transfer the weight bound to prediction risk.}
For any coefficient vectors $\boldsymbol{b}_1,\boldsymbol{b}_2\in\R^p$:
\begin{equation}\label{eq:excess-risk-difference}
 \calE_n(\boldsymbol{b}_1)-\calE_n(\boldsymbol{b}_2)
 =(\boldsymbol{b}_1-\boldsymbol{b}_2)^\top\mat R_n(\boldsymbol{b}_1+\boldsymbol{b}_2-2\boldsymbol{\beta}_*).
\end{equation}
It follows by expanding the two quadratic forms in \eqref{eq:risk}. All checkpoints of this dictionary lie in $[0,Kt]$; for any $T\ge Kt$, put $B_{n,T}=\sup_{0\le u\le T}\|\widehat{\boldsymbol{\beta}}_u\|$. Then
\[
 \|\widehat{\boldsymbol{\beta}}_{\widetilde{\boldsymbol{w}}}-
          \widehat{\boldsymbol{\beta}}_{\boldsymbol{w}}\|
 \le\sum_k|\widetilde w_k-w_k|\|\widehat{\boldsymbol{\beta}}_{t_k}\|
 \le\rho(M+1)B_{n,T}.
\]
Both $\|\widehat{\boldsymbol{\beta}}_{\widetilde{\boldsymbol{w}}}\|$ and $\|\widehat{\boldsymbol{\beta}}_{\boldsymbol{w}}\|$ are at most $MB_{n,T}$. Using \eqref{eq:excess-risk-difference} and $\|\mat R_n\|_{\op}\le C$ therefore gives
\[
 |\calE_n(\widetilde{\boldsymbol{w}})-\calE_n(\boldsymbol{w})|
 \le2C(B+MB_{n,T})\rho(M+1)B_{n,T}.
\]
For a fixed sample and dictionary, $B_{n,T}<\infty$, so the risk change tends to zero with $\rho$.

Compactness of $\mathcal W_{K,M}$ and continuity of the risk give a minimizer. Applying the perturbation to it along $\rho\downarrow0$ produces feasible vectors with nonzero recovery moments whose risks converge to this minimum. Thus the infimum over weights in $\mathcal W_{K,M}$ recoverable by a common-duration-$t$ recursive learning procedure equals the finite-dictionary oracle risk. For $K=1$, the only weight is $1$ and remains unchanged.
\end{proof}

\section{Residual Identities and Computation}\label{supp:residuals}
We justify the leave-one-out criterion in Section~\ref{sec:weight-estimator}, derive its computation from a shared spectral decomposition, and verify the optimization-gap certificate.

\paragraph{Computational accuracy.}
Our theory accounts for two numerical errors: an optimization error $\delta_n$ in solving \eqref{eq:estimator}, and the error in the computed matrix,
\begin{equation}\label{eq:criterion-error-definition}
 \mathsf E_n=\max_{k,\ell}|\check A_{k\ell}-\widehat A_{k\ell}|.
\end{equation}
\begin{condition}[Computational accuracy]\label{cond:computation}
\emph{(a) Approximate minimization.} The criterion matrix is $\check{\mat A}_n$ in \eqref{eq:computed-gram}, with numerical error $\mathsf E_n$ in \eqref{eq:criterion-error-definition}, and the selected weights satisfy
\begin{equation}\label{eq:approximate-minimizer}
 \widehat{\boldsymbol{w}}\in\mathcal W_{K,M},\qquad
 \widehat{\boldsymbol{w}}^{\top}\check{\mat A}_n\widehat{\boldsymbol{w}}
 \le\inf_{\boldsymbol{w}\in\mathcal W_{K,M}}
           \boldsymbol{w}^\top\check{\mat A}_n\boldsymbol{w}+\delta_n,
 \qquad\delta_n\ge0.
\end{equation}

\emph{(b) Vanishing errors.} The errors satisfy $\mathsf E_n\pto0$ and $\delta_n\pto0$.
\end{condition}
Exact computation and exact minimization correspond to $\mathsf E_n=\delta_n=0$. Proposition~\ref{prop:residual-accuracy} bounds $\mathsf E_n$ in terms of the residual errors. The relative-risk comparisons in Section~\ref{supp:oracle-proofs} specify how small $\mathsf E_n$ and $\delta_n$ must be on the oracle risk scale.

\subsection{Held-Out Cross-Products and the Uniform Criterion Bound}\label{supp:heldout}
We first verify the held-out cross-risk identity, then explain how deletion stability connects it to the full-data risk and gives a uniform bound for the weight criterion.

For proofs involving several deletions, $\widehat{\boldsymbol{\beta}}_t^{(-\mathcal I)}$ denotes the zero-start fit omitting every index in $\mathcal I$, always with denominator $n$.
Define the statistical error over the full time interval by
\begin{equation}\label{eq:gamma}
 \Gamma_n:=\sup_{s,t\in[0,T]}|\widehat K_n(s,t)-\sigma^2-K_n(s,t)|.
\end{equation}

\paragraph{The held-out identity.}
For deterministic $s,t$, conditioning on $\mathcal D_{-i}$ fixes the deleted fits while leaving $(\boldsymbol{X}_i,\varepsilon_i)$ independent of them. Expanding the two residuals gives
\begin{align}
 e_i(s)e_i(t)
 &=\varepsilon_i^2+\varepsilon_i\boldsymbol{X}_i^\top
          (\boldsymbol{B}_s^{(-i)}+\boldsymbol{B}_t^{(-i)})
      +(\boldsymbol{B}_s^{(-i)})^\top\boldsymbol{X}_i\boldsymbol{X}_i^\top\boldsymbol{B}_t^{(-i)},\nonumber\\
 \E[e_i(s)e_i(t)\mid\mathcal D_{-i}]
 &=\sigma^2+(\boldsymbol{B}_s^{(-i)})^\top\mat R_n\boldsymbol{B}_t^{(-i)}.
\end{align}
The cross term vanishes because independence and $\E\varepsilon_i=0$ give $\E[\varepsilon_i\boldsymbol{X}_i]=\boldsymbol{0}$, even when $\E\boldsymbol{X}_i\ne\boldsymbol{0}$, while $\E\boldsymbol{X}_i\boldsymbol{X}_i^\top=\mat R_n$ supplies the population prediction norm. For $s=t$, the second term is the deleted fit's excess risk. Held-out covariates therefore provide the required second-moment weighting without knowing $\mat R_n$. The identity uses the independence and second moments in Condition~\ref{cond:model}(a); sub-Gaussian bounds control its fluctuations.

\paragraph{Why training residuals are not used.}
Omission also removes the tendency of a training residual to fit its own response noise. To see this tendency, note that the full-data residual is $\boldsymbol{r}(t)=(r_1(t),\ldots,r_n(t))^\top=e^{-t\mat H}\boldsymbol{Y}$. With $\operatorname{tr}$ denoting the matrix trace,
\begin{equation}\label{eq:training-residual-intuition}
 \frac1n\E_\varepsilon[\|\boldsymbol{r}(t)\|^2\mid\mat X]
 =\frac1n\|e^{-t\mat H}\mat X\boldsymbol{\beta}_*\|^2
    +\frac{\sigma^2}{n}\operatorname{tr}(e^{-2t\mat H}).
\end{equation}
The term $\sigma^2\operatorname{tr}(e^{-2t\mat H})/n$ decreases with $t$ on every positive eigenvalue of $\mat H$. In \eqref{eq:heldout-cross-risk} with $s=t$, the noise contribution remains $\sigma^2$ and the remaining term is $\|\boldsymbol{B}_t^{(-i)}\|_{\mat R_n}^2$.

\paragraph{The criterion as an ensemble residual.}
For fixed checkpoint times and weights of mass one,
\begin{equation}\label{eq:loo-average-residual}
 \sum_kw_ke_i(t_k)
 =Y_i-\boldsymbol{X}_i^\top\sum_kw_k\widehat{\boldsymbol{\beta}}_{t_k}^{(-i)},\qquad
 \boldsymbol{w}^\top\widehat{\mat A}_n\boldsymbol{w}
 =\frac1n\sum_i\left\{\sum_kw_ke_i(t_k)\right\}^2.
\end{equation}
Consequently, for each fixed $\boldsymbol{w}$,
\[
 \E\!\left[\left\{\sum_kw_ke_i(t_k)\right\}^2\mid\mathcal D_{-i}\right]
 =\sigma^2+\left\|\sum_kw_k\widehat{\boldsymbol{\beta}}_{t_k}^{(-i)}
                         -\boldsymbol{\beta}_*\right\|_{\mat R_n}^2.
\]
The criterion evaluates each candidate ensemble with its checkpoint times and weights held fixed across deletions; it does not re-estimate the ensemble weights within each deleted sample. The uniform comparisons below justify selecting weights from this criterion.
\paragraph{Stability connects deleted fits to the predictor used at test time.}
The average $\widehat{\boldsymbol{\beta}}_{\boldsymbol{w}}$ uses the full-data fits $\widehat{\boldsymbol{\beta}}_{t_k}$. Keeping denominator $n$ in \eqref{eq:loo} makes deletion remove exactly one gradient contribution. Under Condition~\ref{cond:model} and the fixed horizon in Condition~\ref{cond:dictionary}(a), Supplementary Section~\ref{app:kernel} proves
\[
 \left\|\sup_{t\le T}\|\widehat{\boldsymbol{\beta}}_t
                  -\widehat{\boldsymbol{\beta}}_t^{(-i)}\|\right\|_{L^q}
 =O(n^{-1/2}),\qquad q\ge2\text{ fixed},
\]
uniformly in $i$. Deletion contributes a forcing term scaled by $1/n$, propagated through the contraction $e^{-u\mat S}$. Since $\|\boldsymbol{X}_i\|=O_{L^q}(\sqrt p)$ and $p/n$ stays bounded, the coefficient change over a fixed time interval is $O_{L^q}(n^{-1/2})$. Bounded second moments and coefficient-path moments also make the cross-risk change $O_{L^2}(n^{-1/2})$. This stability connects held-out evaluation to the full-data predictor.

The residuals $e_i$ and $e_j$ share most of their training data. In the proof of Lemma~\ref{thm:kernel}, omitting both $i$ and $j$ makes $(\boldsymbol{X}_i,\varepsilon_i)$ and $(\boldsymbol{X}_j,\varepsilon_j)$ independent conditional on the remaining sample. Equation~\eqref{eq:stability} controls the change from $\widehat{\boldsymbol{\beta}}_t^{(-\{i,j\})}$ to $\widehat{\boldsymbol{\beta}}_t^{(-i)}$ or $\widehat{\boldsymbol{\beta}}_t^{(-j)}$. This gives the bound on $\Gamma_n$ in Lemma~\ref{thm:kernel}.

\paragraph{A uniform bound over the weight class.}
The error $\mathsf E_n$ measures numerical error in computing the residuals and their Gram matrix. Since $\calE_n(\boldsymbol{w})=\boldsymbol{w}^\top\mat A_n\boldsymbol{w}$, the absolute-sum constraint gives
\begin{equation}\label{eq:criterion-intuition-bound}
 \begin{split}
 &\sup_{\boldsymbol{w}\in\mathcal W_{K,M}}
  \left|\boldsymbol{w}^\top\check{\mat A}_n\boldsymbol{w}-\sigma^2
              -\calE_n(\widehat{\boldsymbol{\beta}}_{\boldsymbol{w}})\right|\\
 &\qquad\le\sup_{\boldsymbol{w}\in\mathcal W_{K,M}}
       \sum_{k,\ell}|w_kw_\ell|(\Gamma_n+\mathsf E_n)
 \le M^2(\Gamma_n+\mathsf E_n).
 \end{split}
\end{equation}
In particular, every pair of feasible averages has its excess-risk difference estimated with error at most $2M^2(\Gamma_n+\mathsf E_n)$. The bound holds simultaneously at $\widehat{\boldsymbol{w}}$ and $\boldsymbol{w}_n^*$. Proposition~\ref{thm:oracle} therefore gives $0\le\calE_n(\widehat{\boldsymbol{w}})-\calE_n(\boldsymbol{w}_n^*)\le2M^2(\Gamma_n+\mathsf E_n)+\delta_n$. This is the uniform-approximation argument used in model-averaging optimality \citep[Section~3.1 and proof of Theorem~1]{ando2014}.

The bound $M$ controls amplification of $\Gamma_n+\mathsf E_n$, and $T$ controls $\sup_{t\le T}\|\widehat{\boldsymbol{\beta}}_t-\widehat{\boldsymbol{\beta}}_t^{(-i)}\|$. Their fixed values define the comparison class. Proposition~\ref{thm:oracle} gives additive optimality when $\Gamma_n+\mathsf E_n+\delta_n\pto0$; Proposition~\ref{prop:finite-relative} gives ratios under Condition~\ref{cond:oracle-scale}.

\subsection{Derivation of the Rank-One Residual Formula}\label{supp:rank-one}
We first reduce the deleted flow to a diagonal matrix with a rank-one subtraction. We then find its eigenvalues and the scalar coefficients needed for prediction, and finally justify deflation when sample eigenvalues repeat.

\paragraph{Step 1: reduce the deleted flow to the shared coordinates.}
The deleted flow satisfies
$\dot{\widehat{\boldsymbol{\beta}}}_t^{(-i)}=-\mat S_{-i}\widehat{\boldsymbol{\beta}}_t^{(-i)}+\boldsymbol{F}_{-i}$, with zero initial value. Its solution is $g_t(\mat S_{-i})\boldsymbol{F}_{-i}$, proving \eqref{eq:explicit-loo-residual}. Each covariate vector $\boldsymbol{X}_i$ and each linear combination $\boldsymbol{F}_{-i}$ belongs to $\operatorname{range}(\mat S)$. Therefore \eqref{eq:rank-one-coordinates} gives $\mat S_{-i}=\mat U_+\mat J_i\mat U_+^\top$, and its action on these vectors proves \eqref{eq:reduced-loo-residual}.

\paragraph{Step 2: locate the secular roots.}
Suppose initially that the positive sample eigenvalues are distinct and all $V_{ij}$ are nonzero. Away from the poles, the determinant lemma yields
\[
 \det(\mat J_i-\mu\mat I)
 =\prod_j(\widehat{\mu}_j-\mu)\left(1-\sum_j\frac{V_{ij}^2}{\widehat{\mu}_j-\mu}\right).
\]
The factor in parentheses is strictly decreasing between poles, with derivative
$-\sum_jV_{ij}^2/(\widehat{\mu}_j-\mu)^2$. It decreases from positive infinity to negative infinity on each $(\widehat{\mu}_{j+1},\widehat{\mu}_j)$, so each interval contains exactly one root. Since $\mat J_i\succeq0$, its remaining root lies in $[0,\widehat{\mu}_{R_n})$. More explicitly,
$\boldsymbol{V}_i^\top\mat D^{-1}\boldsymbol{V}_i\le1$ follows from $\mat D-\boldsymbol{V}_i\boldsymbol{V}_i^\top\succeq0$, so the secular function is nonnegative at zero and tends to negative infinity at $\widehat{\mu}_{R_n}$ from below. Equality at zero includes a rank loss on deletion.

\paragraph{Step 3: compute only the scalar projections needed for the residual.}
At a secular root, $\boldsymbol{V}_i^\top\boldsymbol{W}_{ik}=1$ and
\[
 (\mat J_i-\widehat{\mu}_{-i,k}\mat I)\boldsymbol{W}_{ik}
 =\boldsymbol{V}_i-\boldsymbol{V}_i
       (\boldsymbol{V}_i^\top\boldsymbol{W}_{ik})=\boldsymbol{0}.
\]
These eigenvectors are mutually orthogonal because the roots are distinct. Normalizing them to $\boldsymbol{Q}_{ik}=\boldsymbol{W}_{ik}/\|\boldsymbol{W}_{ik}\|$ and using the spectral decomposition of $\mat J_i$ gives
\[
 \sqrt n\,\boldsymbol{V}_i^\top g_t(\mat J_i)\boldsymbol{C}_i
 =\sum_k g_t(\widehat{\mu}_{-i,k})\sqrt n
    (\boldsymbol{V}_i^\top\boldsymbol{Q}_{ik})
    (\boldsymbol{Q}_{ik}^\top\boldsymbol{C}_i).
\]
Since $\boldsymbol{V}_i^\top\boldsymbol{W}_{ik}=1$, each product equals $(\boldsymbol{V}_i^\top\boldsymbol{Q}_{ik})(\boldsymbol{Q}_{ik}^\top\boldsymbol{C}_i)=\boldsymbol{W}_{ik}^\top\boldsymbol{C}_i/(\boldsymbol{W}_{ik}^\top\boldsymbol{W}_{ik})$. This proves \eqref{eq:secular-coefficients} and \eqref{eq:rank-one-residual}. The time dependence is now entirely in $g_t(\widehat{\mu}_{-i,k})$: the roots and coefficients are computed once for observation $i$ and reused at every checkpoint. The representation includes zero eigenvalues through $g_t(0)=t$.

\paragraph{Step 4: remove inactive directions and repeated poles.}
For each distinct positive eigenvalue $\widehat{\mu}$ of $\mat S$, let $\mat P_{\widehat{\mu}}$ be the orthogonal projector onto its eigenspace. Let $\mathcal A_i$ be the span of the nonzero vectors $\mat P_{\widehat{\mu}}\boldsymbol{X}_i$. These vectors are mutually orthogonal, and both $\mathcal A_i$ and its orthogonal complement are invariant under $\mat S$ and $\boldsymbol{X}_i\boldsymbol{X}_i^\top$. On the complement, $\boldsymbol{X}_i$ has zero projection, so that subspace contributes zero to $\boldsymbol{X}_i^\top g_t(\mat S_{-i})\boldsymbol{F}_{-i}$. Use the unit vectors $\mat P_{\widehat{\mu}}\boldsymbol{X}_i/\|\mat P_{\widehat{\mu}}\boldsymbol{X}_i\|$ as a basis for $\mathcal A_i$. In this basis the diagonal entries are the retained eigenvalues $\widehat{\mu}$, the update coordinates are $\|\mat P_{\widehat{\mu}}\boldsymbol{X}_i\|/\sqrt n$, and the forcing coordinates are the projections of $\boldsymbol F_{-i}$ onto the same unit vectors. Steps~2 and~3 then give \eqref{eq:rank-one-residual} with $R_i=\dim(\mathcal A_i)$ terms. If $R_i=0$, including the zero design, the residual equals $Y_i$.

\subsection{Weight Optimization and the Gap Certificate}\label{supp:optimization}
We verify the Frank--Wolfe gap used to stop weight optimization and derive the explicit solution for two checkpoints.

For $\boldsymbol{C}=\check{\mat A}_n\boldsymbol{w}$, minimizing $\boldsymbol{C}^\top\boldsymbol{u}$ over $\mathcal W_{K,M}$ gives $a_+\min_k C_k-a_-\max_k C_k$, with $a_+=(M+1)/2$ and $a_-=(M-1)/2$ as in Section~\ref{sec:weight-estimator}. If $q$ is the negative weight mass, then $0\le q\le a_-$ and
\[
 \boldsymbol{C}^\top\boldsymbol{u}
 \ge(1+q)\min_k C_k-q\max_k C_k
 \ge a_+\min_k C_k-a_-\max_k C_k.
\]
Assigning masses $a_+$ and $-a_-$ to minimizing and maximizing coordinates attains the bound. Convexity of $\boldsymbol{w}\mapsto\boldsymbol{w}^\top\check{\mat A}_n\boldsymbol{w}$ therefore gives
\[
 \boldsymbol{w}^\top\check{\mat A}_n\boldsymbol{w}
 -\min_{\boldsymbol{u}\in\mathcal W_{K,M}}\boldsymbol{u}^\top\check{\mat A}_n\boldsymbol{u}
 \le 2\max_{\boldsymbol{u}\in\mathcal W_{K,M}}\boldsymbol{C}^\top(\boldsymbol{w}-\boldsymbol{u})
 =G(\boldsymbol{w}).
\]
This proves the certificate \eqref{eq:gap}.

For two checkpoints, write $\boldsymbol{w}=(x,1-x)^\top$. Feasibility is equivalent to $x\in[(1-M)/2,(1+M)/2]$, and the criterion becomes
\[
 \boldsymbol{w}^\top\check{\mat A}_n\boldsymbol{w}
 =\check A_{22}+2(\check A_{12}-\check A_{22})x+\check Vx^2,
 \qquad \check V=\check A_{11}+\check A_{22}-2\check A_{12}.
\]
When $\check V>0$, minimizing this quadratic gives
\begin{equation}\label{eq:twoweights}
 \widehat w_1=\left[\frac{\check A_{22}-\check A_{12}}{\check V}\right]_{[(1-M)/2,(1+M)/2]},
 \qquad\widehat w_2=1-\widehat w_1,
\end{equation}
where the brackets in \eqref{eq:twoweights} denote clipping to the feasible interval. When $\check V=0$, positive semidefiniteness implies $\check{\mat A}_n(1,-1)^\top=\boldsymbol{0}$, so $\check A_{11}=\check A_{12}=\check A_{22}$ and the criterion is constant on the interval.

\section{Supporting Statistical Results}\label{sec:statistical-properties}
This section supplies the finite-dictionary bounds used in Section~\ref{sec:continuous-weights}. Lemma~\ref{thm:kernel} bounds the statistical error of the leave-one-out criterion; it is proved in Section~\ref{app:kernel}. Proposition~\ref{prop:residual-accuracy} bounds the criterion error $\mathsf E_n$ in Condition~\ref{cond:computation} using residual errors; it is proved in Section~\ref{app:residual-accuracy}. Proposition~\ref{thm:oracle} is the additive oracle bound used by the three prediction theorems in Section~\ref{sec:continuous-weights}. Propositions~\ref{prop:finite-relative} and~\ref{thm:weights} are not needed for those theorems: they give noise-averaged oracle comparisons for the computed weights and conditions for weight consistency. Section~\ref{supp:proof-thm:fixed-grid} gives the additional condition for transferring the ratios to the recovered weights. Prediction optimality does not require weight consistency.

Conditions~\ref{cond:model}, \ref{cond:computation}, and \ref{cond:dictionary} specify the sampling model, numerical accuracy, and checkpoint class, respectively. Condition~\ref{cond:oracle-scale} below makes the finite-dictionary errors small relative to the oracle risk; Condition~\ref{cond:identification} identifies the weights and recovered stage parameters. Section~\ref{supp:oracle-proofs} applies these bounds first to the recovered predictor on a fixed grid, then uses Condition~\ref{cond:continuum} to extend the comparison to the whole training path.

\subsection{Oracle Optimality of Estimated Weights}\label{sec:weight-optimality}
The main text compares predictors conditional on the observed training sample. We establish that comparison first and also consider a supplementary benchmark that averages over training noise while keeping the predictors fixed.

\paragraph{Excess risk and the two oracles.}
Propositions~\ref{thm:oracle} and~\ref{prop:finite-relative} concern $\calE_n(\boldsymbol{w})=\boldsymbol{w}^\top\mat A_n\boldsymbol{w}$. The raw residual Gram matrices $\widehat{\mat A}_n$ and $\check{\mat A}_n$ approximate $\mat A_n+\sigma^2\boldsymbol{1}\boldsymbol{1}^\top$; \eqref{eq:noise-shift} removes this common shift from every optimization comparison.
For a deterministic dictionary and fixed $\boldsymbol{w}$, define the noise-averaged risk and its oracle by
\begin{align}\label{eq:noise-oracle}
 \mat A_n^\circ&=(A_{k\ell}^\circ)_{k,\ell}
               =\E_\varepsilon[\mat A_n\mid\mat X],\nonumber\\
 \overline{\calE}_n(\boldsymbol{w})&=\E_\varepsilon[\calE_n(\boldsymbol{w})\mid\mat X]
                         =\boldsymbol{w}^\top\mat A_n^\circ\boldsymbol{w},\nonumber\\
 \overline{\mathcal L}_n^{\rm or}&=\min_{\boldsymbol{w}\in\mathcal W_{K,M}}\overline{\calE}_n(\boldsymbol{w}).
\end{align}
At random weights, $\overline{\calE}_n$ means evaluation of this same quadratic function. In particular, $\overline{\calE}_n(\widehat{\boldsymbol{w}})=\widehat{\boldsymbol{w}}^\top\mat A_n^\circ\widehat{\boldsymbol{w}}$; it does not average over the noise dependence of the estimated weights. Recall $\mathcal L_n^{\rm or}$ and $\boldsymbol{w}_n^*$ from \eqref{eq:finite-oracle}, and let $\boldsymbol{w}_n^\circ$ minimize $\overline{\calE}_n$ over $\mathcal W_{K,M}$. The realized oracle $\boldsymbol{w}_n^*$ may depend on the training noise; $\boldsymbol{w}_n^\circ$ depends on $\mat X$, $\mat R_n$, $\boldsymbol{\beta}_*$, and $\sigma^2$.

The four matrices play different roles in these comparisons:
\begin{center}
\small
\begin{tabular}{@{}lp{0.78\linewidth}@{}}
\toprule
Matrix & Role \\
\midrule
$\mat A_n$ & Realized population cross-risk; $\calE_n(\boldsymbol{w})=\boldsymbol{w}^\top\mat A_n\boldsymbol{w}$. \\
$\mat A_n^\circ$ & Conditional noise average of $\mat A_n$; defines $\overline{\calE}_n$. \\
$\widehat{\mat A}_n$ & Exact leave-one-out residual Gram matrix; estimates $\mat A_n+\sigma^2\boldsymbol{1}\boldsymbol{1}^\top$. \\
$\check{\mat A}_n$ & Computed residual Gram matrix supplied to the optimizer; approximates $\widehat{\mat A}_n$. \\
\bottomrule
\end{tabular}

\end{center}

\paragraph{Quantitative criterion estimation.}
\begin{lemma}[Cross-risk estimation and noise concentration]\label{thm:kernel}
Under Condition~\ref{cond:model} and the fixed horizon in Condition~\ref{cond:dictionary}(a),
\[
 \|\Gamma_n\|_{L^2}=O(n^{-1/12}),
\]
where $\Gamma_n$ is defined in \eqref{eq:gamma}.
If the dictionary also satisfies Condition~\ref{cond:dictionary}(b), put
\begin{align}\label{eq:finite-errors}
 \Gamma_{n,K}&=\max_{k,\ell}|\widehat A_{k\ell}-\sigma^2-A_{k\ell}|,&
 a_{n,K}&=\min\{K n^{-1/4},n^{-1/12}\},\nonumber\\
 \Lambda_{n,K}&=\max_{k,\ell}|A_{k\ell}-A^\circ_{k\ell}|,&
 b_{n,K}&=\min\{K n^{-1/2},n^{-1/4}\}.
\end{align}
Then $\|\Gamma_{n,K}\|_{L^2}=O(a_{n,K})$ and
$\|\Lambda_{n,K}\|_{L^2}=O(b_{n,K})$. The bounds hold with constants uniform in the checkpoint times and dictionary size.
\end{lemma}
The proof of Lemma~\ref{thm:kernel} is in Supplementary Section~\ref{app:kernel}.

\paragraph{The two statistical errors behind the criterion.}
The reasoning in Section~\ref{sec:loo-intuition} can be summarized by an exact decomposition. For fixed $s,t$, write
\[
 K_n^{(-i)}(s,t)=(\boldsymbol{B}_s^{(-i)})^\top\mat R_n\boldsymbol{B}_t^{(-i)},\qquad
 \Xi_i(s,t)=e_i(s)e_i(t)-\sigma^2-K_n^{(-i)}(s,t).
\]
Then
\begin{equation}\label{eq:risk-estimator-decomposition}
 \begin{split}
 \widehat K_n(s,t)-\sigma^2-K_n(s,t)
 &=\underbrace{\frac1n\sum_i\Xi_i(s,t)}_{\text{held-out sampling fluctuation}}\\
 &\quad+\underbrace{\frac1n\sum_i
       \{K_n^{(-i)}(s,t)-K_n(s,t)\}}_{\text{change from deletion to full-data fitting}}.
 \end{split}
\end{equation}
Equation~\eqref{eq:heldout-cross-risk} gives $\E[\Xi_i(s,t)\mid\mathcal D_{-i}]=0$. The leave-two-out argument bounds pairwise covariances by $O(n^{-1/2})$, giving an $L^2$ bound of $O(n^{-1/4})$ for the average of the centered terms. Stability bounds the second term by $O_{L^2}(n^{-1/2})$, and path continuity extends the pointwise bound to $\Gamma_n$ through a time mesh. Supplementary Section~\ref{app:kernel} proves these bounds and controls fluctuations around the noise-averaged risk. The finite-dictionary rate $\|\Gamma_{n,K}\|_{L^2}=O(a_{n,K})$ is stronger for small $K$; the uniform rate $\|\Gamma_n\|_{L^2}=O(n^{-1/12})$ allows arbitrary growth of $K$ in Proposition~\ref{thm:oracle}.

\begin{proposition}[Accuracy of the rank-one residual criterion]\label{prop:residual-accuracy}
Assume Condition~\ref{cond:model} and the fixed horizon in Condition~\ref{cond:dictionary}(a). For the computed residuals, define
\begin{equation}\label{eq:residual-computation-error}
 D_n^{\rm e}=\left\{\frac1n\sum_i\sup_{t\le T}|\check e_i(t)-e_i(t)|^2\right\}^{1/2},
 \qquad \Psi_n=\frac1n\sum_i\sup_{t\le T}|e_i(t)|^2.
\end{equation}
Pathwise,
\begin{equation}\label{eq:residual-gram-bound}
 \sup_{s,t\le T}\left|\frac1n\check{\boldsymbol{e}}(s)^\top\check{\boldsymbol{e}}(t)-\widehat K_n(s,t)\right|
 \le2\sqrt{\Psi_n}D_n^{\rm e}+(D_n^{\rm e})^2.
\end{equation}
If $\|D_n^{\rm e}\|_{L^4}=O(\eta_n)$ for a deterministic $\eta_n\to0$, the left side has $L^2$ norm $O(\eta_n)$. In particular, $\|\mathsf E_n\|_{L^2}=O(\eta_n)$ uniformly in the checkpoint times and dictionary size; together with $\delta_n\pto0$, this implies Condition~\ref{cond:computation}(b).
\end{proposition}
Supplementary Section~\ref{app:residual-accuracy} proves the bound and gives sufficient controls on the secular roots, residual coefficients, and matrix perturbations.

\paragraph{Additive oracle bound.}
The uniform cross-risk bound controls the entire weight class at once. Applying it at the estimated weights and at the oracle weights gives the following comparison, even when the checkpoint times are selected from the data.
\begin{proposition}[Oracle optimality for bounded signed averages]\label{thm:oracle}
Under Conditions~\ref{cond:dictionary}(a) and \ref{cond:computation}(a), the following comparison holds pathwise, including for data-selected checkpoint times. For an oracle minimizer $\boldsymbol{w}_n^*$,
\begin{equation}\label{eq:oraclebound}
 0\le\calE_n(\widehat{\boldsymbol{w}})-\calE_n(\boldsymbol{w}_n^*)
 \le2M^2(\Gamma_n+\mathsf E_n)+\delta_n.
\end{equation}
If Conditions~\ref{cond:model} and \ref{cond:computation}(b) also hold, $\calE_n(\widehat{\boldsymbol{w}})-\calE_n(\boldsymbol{w}_n^*)\pto0$, for every choice of $\boldsymbol{w}_n^*$.
\end{proposition}
\begin{proof}
We apply a uniform criterion bound at the estimated and oracle weights, following the Mallows and jackknife optimality argument \citep{wan2010,hansenracine2012,ando2014}. The absolute-sum constraint permits signed weights.

\emph{Step 1: obtain one bound valid for every feasible weight.}
Introduce the centered criterion for analysis only,
\[
 \mathcal Q_n(\boldsymbol{w})=\boldsymbol{w}^\top\check{\mat A}_n\boldsymbol{w}-\sigma^2.
\]
By \eqref{eq:noise-shift} and Condition~\ref{cond:computation}(a), the selected weights are also $\delta_n$-minimizers of this centered criterion. For any feasible vector, as in \eqref{eq:criterion-intuition-bound},
\begin{align}\label{eq:signed-uniform-comparison}
 |\mathcal Q_n(\boldsymbol{w})-\calE_n(\boldsymbol{w})|
 &\le\sum_{k,\ell}|w_kw_\ell|\,
       |\check A_{k\ell}-\sigma^2-A_{k\ell}|\nonumber\\
 &\le\|\boldsymbol{w}\|_1^2(\Gamma_n+\mathsf E_n)
 \le M^2(\Gamma_n+\mathsf E_n).
\end{align}
\emph{Step 2: compare the selected and oracle weights.}
Apply the uniform bound at both weight vectors by inserting $\mathcal Q_n(\widehat{\boldsymbol{w}})$ and $\mathcal Q_n(\boldsymbol{w}_n^*)$ between $\calE_n(\widehat{\boldsymbol{w}})$ and $\calE_n(\boldsymbol{w}_n^*)$:
\begin{align*}
 \calE_n(\widehat{\boldsymbol{w}})-\calE_n(\boldsymbol{w}_n^*)
 &=\{\calE_n(\widehat{\boldsymbol{w}})-\mathcal Q_n(\widehat{\boldsymbol{w}})\}
   +\{\mathcal Q_n(\widehat{\boldsymbol{w}})-\mathcal Q_n(\boldsymbol{w}_n^*)\}\\
 &\quad+\{\mathcal Q_n(\boldsymbol{w}_n^*)-\calE_n(\boldsymbol{w}_n^*)\}\\
 &\le2M^2(\Gamma_n+\mathsf E_n)+\delta_n.
\end{align*}
The lower bound in \eqref{eq:oraclebound} follows from feasibility in Condition~\ref{cond:computation}(a); the factor $M^2$ comes from Condition~\ref{cond:dictionary}(a). Uniformity over checkpoint times permits data-selected grids. Under Condition~\ref{cond:model}, Lemma~\ref{thm:kernel} gives $\Gamma_n\pto0$, and Condition~\ref{cond:computation}(b) makes the remaining errors vanish.
\end{proof}
Negative weights amplify estimation error by at most $M^2$. For growing $M_n$, \eqref{eq:oraclebound} still applies, and consistency follows if $M_n^2(\Gamma_n+\mathsf E_n)+\delta_n\pto0$.

\begin{condition}[Separation at the finite-dictionary oracle scale]\label{cond:oracle-scale}
Use the deterministic dictionary of Condition~\ref{cond:dictionary}(b), the errors of Condition~\ref{cond:computation}(a), and the oracle $\overline{\mathcal L}_n^{\rm or}$ in \eqref{eq:noise-oracle}. Write $a_n=a_{n,K(n)}$ and $b_n=b_{n,K(n)}$ as defined in \eqref{eq:finite-errors}. There are a deterministic sequence $r_n>0$ and a fixed $c>0$ such that
\begin{equation}\label{eq:relative-separation}
 \Pr\{\overline{\mathcal L}_n^{\rm or}\ge c r_n\}\to1,\qquad
 M^2a_n=o(r_n),\qquad M^2\mathsf E_n+\delta_n=o_p(r_n).
\end{equation}
This condition supplies a positive oracle scale with high probability and makes the criterion errors negligible relative to it. Proposition~\ref{thm:oracle} requires only vanishing computational errors for its additive probability conclusion.
\end{condition}

\paragraph{A sufficient computational accuracy choice.}
Choose numerical precision and solver tolerances so that $\|D_n^{\rm e}\|_{L^4}=o(n^{-1/4})$, and stop the optimizer at a deterministic gap $\delta_n=o(n^{-1/4})$. Proposition~\ref{prop:residual-accuracy} gives
\[
 \|\mathsf E_n\|_{L^2}=o(n^{-1/4}),\qquad \delta_n=o(n^{-1/4}).
\]
For example, certified residual errors $\sup_{t\le T}|\check e_i(t)-e_i(t)|\le\eta_n$ for every $i$, with deterministic $\eta_n=o(n^{-1/4})$, suffice. Because $a_{n,K}\ge n^{-1/4}$ for every $K\ge1$, these choices give $M^2\mathsf E_n+\delta_n=o_p(a_{n,K})$. Hence the computational requirement in Condition~\ref{cond:oracle-scale} follows from its statistical requirement $M^2a_n=o(r_n)$, and the requirement $\mathsf E_n+\delta_n=o_p(r_n)$ in Theorem~\ref{thm:fixed-grid} follows from $n^{-1/4}=o(r_n)$.

\paragraph{Intermediate finite-dictionary comparisons.}
Proposition~\ref{prop:finite-relative} parallels the loss-ratio comparisons in \citet{wan2010,ando2014,zhang2020}. The comparison class is $\mathcal W_{K,M}$, and $\calE_n$ uses $\mat R_n$. Lemma~\ref{thm:kernel} and Propositions~\ref{prop:residual-accuracy} and~\ref{thm:oracle} establish the required approximation bounds.
\begin{proposition}[Finite-dictionary oracle optimality in probability]\label{prop:finite-relative}
Assume Conditions~\ref{cond:model}, \ref{cond:dictionary}(a)--(b), \ref{cond:computation}(a), and \ref{cond:oracle-scale}. Then
\begin{equation}\label{eq:relative-optimality}
 \frac{\calE_n(\widehat{\boldsymbol{w}})}{\mathcal L_n^{\rm or}}\pto1,\qquad
 \frac{\calE_n(\widehat{\boldsymbol{w}})}{\overline{\mathcal L}_n^{\rm or}}\pto1,\qquad
 \frac{\overline{\calE}_n(\widehat{\boldsymbol{w}})}{\overline{\mathcal L}_n^{\rm or}}\pto1.
\end{equation}
Set each ratio to $1$ when its denominator is zero; the probability of a positive denominator tends to one.
\end{proposition}
\begin{proof}
We compare the realized and noise-averaged oracles, then divide the additive bounds by the oracle scale. Following \citet[proof of Theorem~$1'$]{wan2010} and \citet[proof of Theorem~1]{ando2014}, we use Lemma~\ref{thm:kernel} and the absolute-sum constraint to handle signed weights.

\emph{Step 1: the realized oracle comparison.}
Recall the centered criterion $\mathcal Q_n(\boldsymbol{w})=\boldsymbol{w}^\top\check{\mat A}_n\boldsymbol{w}-\sigma^2$ from the proof of Proposition~\ref{thm:oracle}. Set
\[
 \Delta_n=M^2(\Gamma_{n,K}+\mathsf E_n),\qquad
 \Delta_n^\circ=M^2\Lambda_{n,K},\qquad \bar\Delta_n=2\Delta_n+\delta_n.
\]
Here $\Delta_n$ bounds the criterion error, $\Delta_n^\circ$ bounds the change from realized to noise-averaged risk, and $\bar\Delta_n$ adds the optimization gap.
Condition~\ref{cond:dictionary}(b) makes the dictionary deterministic. Using the signed bound in Condition~\ref{cond:dictionary}(a) and the approximate minimization in Condition~\ref{cond:computation}(a), \eqref{eq:signed-uniform-comparison} holds with $\Gamma_{n,K}$ in place of $\Gamma_n$. Hence
\begin{equation}\label{eq:main-uniform-errors}
 \sup_{\mathcal W_{K,M}}|\mathcal Q_n(\boldsymbol{w})-\calE_n(\boldsymbol{w})|\le\Delta_n,
 \qquad
 0\le\calE_n(\widehat{\boldsymbol{w}})-\mathcal L_n^{\rm or}\le \bar\Delta_n.
\end{equation}
Subtracting the constant $\sigma^2$ leaves the optimizer and its objective gap unchanged.

\emph{Step 2: comparison of the two oracle targets.}
The Gram representation gives, for every feasible vector, including a data-selected one,
\begin{equation}\label{eq:main-noise-comparison}
 |\calE_n(\boldsymbol{w})-\overline{\calE}_n(\boldsymbol{w})|
 =|\boldsymbol{w}^\top(\mat A_n-\mat A_n^\circ)\boldsymbol{w}|
 \le\|\boldsymbol{w}\|_1^2\Lambda_{n,K}\le \Delta_n^\circ.
\end{equation}
In particular,
\[
 \mathcal L_n^{\rm or}\le\calE_n(\boldsymbol{w}_n^\circ)\le\overline{\mathcal L}_n^{\rm or}+\Delta_n^\circ,
 \qquad
 \overline{\mathcal L}_n^{\rm or}\le\overline{\calE}_n(\boldsymbol{w}_n^*)\le\mathcal L_n^{\rm or}+\Delta_n^\circ.
\]
Combining these inequalities with \eqref{eq:main-uniform-errors} yields
\begin{align}\label{eq:relative-comparisons}
 |\mathcal L_n^{\rm or}-\overline{\mathcal L}_n^{\rm or}|&\le \Delta_n^\circ,\nonumber\\
 |\calE_n(\widehat{\boldsymbol{w}})-\overline{\mathcal L}_n^{\rm or}|
 &\le \bar\Delta_n+\Delta_n^\circ,\nonumber\\
 0\le\overline{\calE}_n(\widehat{\boldsymbol{w}})-\overline{\mathcal L}_n^{\rm or}
 &\le \bar\Delta_n+2\Delta_n^\circ.
\end{align}
The last line evaluates $\overline{\calE}_n$ at $\widehat{\boldsymbol{w}}$ using the uniform inequality \eqref{eq:main-noise-comparison}; see \citet[Theorem~3]{zhang2020}.

\emph{Step 3: division by the oracle scale.}
Lemma~\ref{thm:kernel} gives, for a finite constant $C_0$ independent of $n,K$,
\[
 \E\Gamma_{n,K}\le C_0a_n,\qquad
 \E\Lambda_{n,K}\le C_0b_n,\qquad b_n\le a_n.
\]
Under Conditions~\ref{cond:model} and \ref{cond:dictionary}, these bounds apply uniformly in the deterministic dictionary. Condition~\ref{cond:oracle-scale} then implies $\bar\Delta_n=o_p(r_n)$ and $\Delta_n^\circ=o_p(r_n)$. On
\[
 \Omega_n=\{\overline{\mathcal L}_n^{\rm or}\ge cr_n,\ \Delta_n^\circ\le cr_n/2\},
 \qquad \Pr(\Omega_n)\longrightarrow1,
\]
we have $\mathcal L_n^{\rm or}\ge\overline{\mathcal L}_n^{\rm or}-\Delta_n^\circ\ge cr_n/2>0$. Consequently,
\begin{align*}
 0\le\frac{\calE_n(\widehat{\boldsymbol{w}})}{\mathcal L_n^{\rm or}}-1
 &\le\frac{2\bar\Delta_n}{cr_n},\\
 \left|\frac{\calE_n(\widehat{\boldsymbol{w}})}{\overline{\mathcal L}_n^{\rm or}}-1\right|
 &\le\frac{\bar\Delta_n+\Delta_n^\circ}{cr_n},\\
 0\le\frac{\overline{\calE}_n(\widehat{\boldsymbol{w}})}{\overline{\mathcal L}_n^{\rm or}}-1
 &\le\frac{\bar\Delta_n+2\Delta_n^\circ}{cr_n}.
\end{align*}
Every right-hand side converges to zero in probability, proving the three stated ratios.
\end{proof}

For fixed $K$, a sufficient separation is $n^{-1/4}=o(r_n)$; for an arbitrarily growing deterministic dictionary, $n^{-1/12}=o(r_n)$ suffices. For example, with $r_n=n^{-\alpha}$ these hold for $\alpha<1/4$ and $\alpha<1/12$, respectively. They also hold with $r_n=1$ when $\Pr\{\overline{\mathcal L}_n^{\rm or}\ge c\}\to1$ for some $c>0$. These conditions compare $a_n$ with $r_n$. They play the same role as the complexity-to-oracle-risk restrictions in the cited model-averaging literature.

The rates in Lemma~\ref{thm:kernel} do not establish risk-ratio optimality at an oracle scale of $n^{-1}$. For example, if $\Pr\{\overline{\mathcal L}_n^{\rm or}\ge c/n\}\to1$ for some fixed $c>0$, then the stronger bound $\Gamma_{n,K}+\Lambda_{n,K}+\mathsf E_n+\delta_n=o_p(n^{-1})$ would suffice for the three ratios in Proposition~\ref{prop:finite-relative}. Lemma~\ref{thm:kernel} does not provide this rate. The additive bounds remain valid without a lower bound on the oracle risk.

\subsection{Consistency of Model-Averaging Weights}\label{sec:weight-consistency}
Similar prediction risks need not imply similar weights: different combinations of checkpoints can produce the same prediction. The curvature condition below rules out this ambiguity, and a separate condition keeps the ratios defining the recovered stage parameters away from zero denominators.

Proposition~\ref{thm:weights} treats both oracle targets, the noise-averaged minimizer $\boldsymbol{w}_n^\circ$, paralleling \citet[Theorem~1]{zhang2023}, and the realized minimizer $\boldsymbol{w}_n^*$, under the curvature and accuracy requirements of Condition~\ref{cond:identification}.
For this subsection choose one of the two oracle targets
\[
 (\mat G_n,\boldsymbol{w}_n^G)=(\mat A_n^\circ,\boldsymbol{w}_n^\circ)
 \quad\text{or}\quad(\mat A_n,\boldsymbol{w}_n^*).
\]
Write $\mat G_n=(G_{k\ell})_{k,\ell}$. If a minimizer is not unique, take any measurable choice.

\begin{condition}[Identification of weights and stage parameters]\label{cond:identification}
\emph{(a) Curvature with high probability.} For a deterministic $\kappa_n>0$, let $\mathcal H_n$ be the event
\begin{equation}\label{eq:curvature}
 \boldsymbol{v}^\top\mat G_n\boldsymbol{v}\ge\kappa_n\|\boldsymbol{v}\|^2
 \quad\text{for every }\boldsymbol{v}\in\R^K
       \text{ with }\boldsymbol{1}^\top\boldsymbol{v}=0.
\end{equation}
Assume $\Pr(\mathcal H_n)\to1$. Proposition~\ref{thm:weights} states \eqref{eq:weightbound} on $\mathcal H_n$.

\emph{(b) Error relative to curvature.} With $a_{n,K}$ from \eqref{eq:finite-errors} and the errors of Condition~\ref{cond:computation}(a),
\begin{equation}\label{eq:weight-identification-accuracy}
 \frac{K M^2a_{n,K}^2}{\kappa_n^2}\longrightarrow0,\qquad
 \frac{K M^2\mathsf E_n^2}{\kappa_n^2}
 +\frac{\delta_n}{\kappa_n}\pto0.
\end{equation}

\emph{(c) Nondegenerate stage recovery.} The regular grid is fixed, so $K$ and its spacing are fixed, and for some fixed $c>0$,
\begin{equation}\label{eq:stageid}
 \Pr\{\min_{1\le j\le K}|M_j(\boldsymbol{w}_n^G)|\ge c\}\longrightarrow1.
\end{equation}
Recovery uses a nonzero-moment candidate from \eqref{eq:perturb}, with deterministic $0<\rho_n<1$ and $\rho_n\to0$.
\end{condition}
Parts (a)--(b) identify averaging weights; part (c) transfers their consistency to stage parameters.

\begin{proposition}[Consistency of estimated weights in probability]\label{thm:weights}
Assume Conditions~\ref{cond:model}, \ref{cond:dictionary}(a)--(b), and \ref{cond:computation}(a). For either target $\mat G_n$ specified above and any deterministic $\kappa_n>0$, define $\mathcal H_n$ as in Condition~\ref{cond:identification}(a). On $\mathcal H_n$, $\boldsymbol{w}_n^G$ is unique, and the following bounds hold for each $n$. With
$\Delta_{n,G}=\max_{k,\ell}|\check A_{k\ell}-\sigma^2-G_{k\ell}|$, the estimator satisfies on $\mathcal H_n$
\begin{equation}\label{eq:weightbound}
 \|\widehat{\boldsymbol{w}}-\boldsymbol{w}_n^G\|^2
 \le\frac{4K M^2\Delta_{n,G}^2}{\kappa_n^2}+\frac{2\delta_n}{\kappa_n}.
\end{equation}
Under Condition~\ref{cond:identification}(a)--(b), $\widehat{\boldsymbol{w}}-\boldsymbol{w}_n^G\pto\boldsymbol{0}$. For fixed $K,M$, $\mathsf E_n=\delta_n=0$, and fixed positive curvature with probability tending to one, $\|\widehat{\boldsymbol{w}}-\boldsymbol{w}_n^G\|^2=O_p(n^{-1/2})$. Here $\mathsf E_n=0$ means $\check{\mat A}_n=\widehat{\mat A}_n$. The bounds cover boundary and interior minimizers. Alternatively, for fixed $K$ and $\kappa_n=\kappa>0$, Conditions~\ref{cond:computation}(b) and \ref{cond:identification}(a) give consistency in probability.

Let $\boldsymbol{\xi}_n^G=(\xi^G_{n,2},\ldots,\xi^G_{n,K})^\top$ be obtained from $\boldsymbol{w}_n^G$ by \eqref{eq:recover} when defined, and assigned arbitrarily otherwise. If $\widehat{\boldsymbol{w}}-\boldsymbol{w}_n^G\pto\boldsymbol{0}$ and Condition~\ref{cond:identification}(c) holds, then $\widetilde{\boldsymbol{w}}-\boldsymbol{w}_n^G\pto\boldsymbol{0}$ and $\widehat{\boldsymbol{\xi}}-\boldsymbol{\xi}_n^G\pto\boldsymbol{0}$, with $\widetilde{\boldsymbol{w}}$ and $\widehat{\boldsymbol{\xi}}$ constructed as in \eqref{eq:synthetic-estimator} using $\rho=\rho_n$.
\end{proposition}
\begin{proof}
We use curvature on the mass-one constraint to bound the weight error, then separated recovery moments to control the stage-parameter ratios.

\emph{Step 1: curvature converts an objective gap into weight error.}
Write $\boldsymbol{D}=\widehat{\boldsymbol{w}}-\boldsymbol{w}_n^G$ and
$\mat F_n=\check{\mat A}_n-\sigma^2\boldsymbol{1}\boldsymbol{1}^\top-\mat G_n$.
The segment $\boldsymbol{w}_n^G+u\boldsymbol{D}$, $0\le u\le1$, is feasible by convexity. Differentiating its true quadratic at the minimizing endpoint $u=0$ gives
\[
 2\boldsymbol{D}^\top\mat G_n\boldsymbol{w}_n^G\ge0.
\]
This remains valid when the oracle is on the boundary. The mass constraint in Condition~\ref{cond:dictionary}(a) gives $\boldsymbol{1}^\top\boldsymbol{D}=0$. Applying the curvature inequality \eqref{eq:curvature} from Condition~\ref{cond:identification}(a) on $\mathcal H_n$, we obtain
\begin{align*}
 \widehat{\boldsymbol{w}}^\top\mat G_n\widehat{\boldsymbol{w}}
       -(\boldsymbol{w}_n^G)^\top\mat G_n\boldsymbol{w}_n^G
 &=2\boldsymbol{D}^\top\mat G_n\boldsymbol{w}_n^G+\boldsymbol{D}^\top\mat G_n\boldsymbol{D}\\
 &\ge\kappa_n\|\boldsymbol{D}\|^2.
\end{align*}
The same strict inequality for any distinct feasible minimizers proves uniqueness on this event. By \eqref{eq:noise-shift}, centering the computed criterion preserves the $\delta_n$-optimality specified in Condition~\ref{cond:computation}(a). Subtracting its two values consequently gives
\begin{align*}
 \kappa_n\|\boldsymbol{D}\|^2
 &\le\delta_n-\boldsymbol{D}^\top\mat F_n(\widehat{\boldsymbol{w}}+\boldsymbol{w}_n^G)\\
 &\le\delta_n+\Delta_{n,G}\|\boldsymbol{D}\|_1
                         \|\widehat{\boldsymbol{w}}+\boldsymbol{w}_n^G\|_1\\
 &\le\delta_n+2M\sqrt K\,\Delta_{n,G}\|\boldsymbol{D}\|.
\end{align*}
Here the entrywise bound defining $\Delta_{n,G}$ controls the bilinear form, and $\|\boldsymbol{D}\|_1\le\sqrt K\|\boldsymbol{D}\|$ is Cauchy--Schwarz. Young's inequality gives
\[
 2M\sqrt K\,\Delta_{n,G}\|\boldsymbol{D}\|
 \le\frac{\kappa_n}{2}\|\boldsymbol{D}\|^2
       +\frac{2K M^2\Delta_{n,G}^2}{\kappa_n}.
\]
Rearranging proves \eqref{eq:weightbound}. This is the curvature-to-weight-error step underlying consistency in probability; compare \citet[Theorem~1]{zhang2023}.

\emph{Step 2: control the error in probability.}
For $\mat G_n=\mat A_n^\circ$, $\Delta_{n,G}\le\Gamma_{n,K}+\Lambda_{n,K}+\mathsf E_n$; for $\mat G_n=\mat A_n$, omit $\Lambda_{n,K}$. Lemma~\ref{thm:kernel} and $b_{n,K}\le a_{n,K}$ therefore give $\Delta_{n,G}=O_p(a_{n,K})+\mathsf E_n$. Condition~\ref{cond:identification}(b) makes the right side of \eqref{eq:weightbound} converge to zero in probability. Part (a) gives $\Pr(\mathcal H_n)\to1$, proving weight consistency. For fixed $K$ and fixed positive curvature, $a_{n,K}=O(n^{-1/4})$ gives the stated squared-error rate when computational errors are zero. If instead they only vanish in probability, \eqref{eq:weightbound} still yields consistency.

\emph{Step 3: transfer to the recovered stage parameters.}
Assume $\widehat{\boldsymbol{w}}-\boldsymbol{w}_n^G\pto\boldsymbol{0}$ and Condition~\ref{cond:identification}(c), and let $\widetilde{\boldsymbol{w}}$ be the perturbation of $\widehat{\boldsymbol{w}}$ in \eqref{eq:perturb}. Proposition~\ref{prop:perturb} gives
\[
 \|\widetilde{\boldsymbol{w}}-\boldsymbol{w}_n^G\|
 \le\|\widehat{\boldsymbol{w}}-\boldsymbol{w}_n^G\|
       +\|\widetilde{\boldsymbol{w}}-\widehat{\boldsymbol{w}}\|_1
 \le\|\boldsymbol{D}\|+\rho_n(M+1)\pto0.
\]
For fixed $K$, write $M_j(\boldsymbol{w})=\boldsymbol{c}_j^\top\boldsymbol{w}$, where
$c_{j,k}=\binom{k-1}{j-1}$ for $k\ge j$ and is zero otherwise. Put
$C_K=\max_j\|\boldsymbol{c}_j\|<\infty$ and
$\boldsymbol{H}_n=\widetilde{\boldsymbol{w}}-\boldsymbol{w}_n^G$. We have
\[
 \max_j|M_j(\widetilde{\boldsymbol{w}})-M_j(\boldsymbol{w}_n^G)|\le C_K\|\boldsymbol{H}_n\|.
\]
By Condition~\ref{cond:identification}(c), intersect the event in \eqref{eq:stageid} with
$\{C_K\|\boldsymbol{H}_n\|\le c/2\}$; its probability tends to one. On this event all perturbed denominators have absolute value at least $c/2$, and $|M_{j+1}(\boldsymbol{w}_n^G)|\le C_K M$. Expanding the difference of two ratios in \eqref{eq:recover} yields
\begin{align*}
 |\widehat\xi_{K-j+1}-\xi^G_{n,K-j+1}|
 &\le\frac{|M_{j+1}(\widetilde{\boldsymbol{w}})-M_{j+1}(\boldsymbol{w}_n^G)|}
               {|M_j(\widetilde{\boldsymbol{w}})|}\\
 &\quad+\frac{|M_{j+1}(\boldsymbol{w}_n^G)|\,
                 |M_j(\widetilde{\boldsymbol{w}})-M_j(\boldsymbol{w}_n^G)|}
                {|M_j(\widetilde{\boldsymbol{w}})M_j(\boldsymbol{w}_n^G)|}\\
 &\le\left(\frac{2C_K}{c}+\frac{2C_K^2M}{c^2}\right)\|\boldsymbol{H}_n\|,
 \qquad1\le j<K.
\end{align*}
Fixed $K$ and the denominator separation give consistency of all stage parameters.
\end{proof}
When $\boldsymbol{1}^\top\boldsymbol{v}=0$, $\boldsymbol{v}^\top\mat A_n\boldsymbol{v}=\|\sum_kv_k\widehat{\boldsymbol{\beta}}_{t_k}\|_{\mat R_n}^2$; for $\mat A_n^\circ$, take the conditional expectation over $\boldsymbol{\varepsilon}$ given $\mat X$. Condition~\ref{cond:identification}(a) requires this quadratic form to be at least $\kappa_n\|\boldsymbol{v}\|^2$. Fine grids can make $\kappa_n$ small, and singular $\mat R_n$ can permit distinct $\boldsymbol{w}$ with equal $\calE_n(\boldsymbol{w})$. If, for fixed $K$, $\boldsymbol{w}_n^\circ\pto\boldsymbol{w}^\circ$ for a deterministic vector, Proposition~\ref{thm:weights} additionally gives $\widehat{\boldsymbol{w}}\pto\boldsymbol{w}^\circ$.

\section{Oracle Guarantees on Fixed Grids and the Training Path}\label{supp:oracle-proofs}
This section proves the two oracle-optimality theorems in Section~\ref{sec:continuous-weights}. We first bound the recovery perturbation uniformly in the grid size and prove the fixed-grid risk ratio. We then express continuous ensembles through signed measures, bound the cost of discretization, and prove the path-oracle risk ratio. In the decomposition displayed at the beginning of this supplement, the recovery, weight-estimation, and grid-restriction terms are bounded in Sections~\ref{supp:recovery-error}, \ref{sec:weight-optimality}, and~\ref{supp:proof-prop:measure-grid}, respectively.

\subsection{Recovery Error on a Regular Grid}\label{supp:recovery-error}
Consider any regular grid $t_{k,n}=kT/K(n)$, with fixed or growing $K(n)$, under Conditions~\ref{cond:model} and~\ref{cond:dictionary}(a). Let $\widehat{\boldsymbol{w}}\in\mathcal W_{K(n),M}$ and let $\widetilde{\boldsymbol{w}}$ be the selected perturbation in \eqref{eq:perturb}, with deterministic $0<\rho_n<1$. Proposition~\ref{prop:perturb} makes both weight vectors feasible and gives
$\|\widetilde{\boldsymbol{w}}-\widehat{\boldsymbol{w}}\|_1\le\rho_n(M+1)$.

Define the coefficient change
$\boldsymbol{D}_n^{\rm rec}=\widehat{\boldsymbol{\beta}}_{\widetilde{\boldsymbol{w}}}-
                \widehat{\boldsymbol{\beta}}_{\widehat{\boldsymbol{w}}}$.
The triangle inequality and the uniform path bound yield
\begin{align}\label{eq:perturb-coefficient-bound}
 \|\boldsymbol{D}_n^{\rm rec}\|
 &=\left\|\sum_{k=1}^{K(n)}(\widetilde w_k-\widehat w_k)
                        \widehat{\boldsymbol{\beta}}_{t_{k,n}}\right\|\nonumber\\
 &\le\sum_{k=1}^{K(n)}|\widetilde w_k-\widehat w_k|
                        \|\widehat{\boldsymbol{\beta}}_{t_{k,n}}\|
 \le\rho_n(M+1)\sqrt{TV_n}.
\end{align}
Also, each of the two predictors has norm at most $M\sqrt{TV_n}$. Set
\[
 H_n^{\rm rec}:=2C(M+1)(B+M\sqrt{TV_n})\sqrt{TV_n}.
\]
Then \eqref{eq:excess-risk-difference} gives the deterministic inequality
\begin{align}\label{eq:perturb-risk-bound}
 |\calE_n(\widetilde{\boldsymbol{w}})-\calE_n(\widehat{\boldsymbol{w}})|
 &=|(\boldsymbol{D}_n^{\rm rec})^\top\mat R_n
       (\widehat{\boldsymbol{\beta}}_{\widetilde{\boldsymbol{w}}}
        +\widehat{\boldsymbol{\beta}}_{\widehat{\boldsymbol{w}}}-2\boldsymbol{\beta}_*)|\nonumber\\
 &\le2C(B+M\sqrt{TV_n})\rho_n(M+1)\sqrt{TV_n}
 =\rho_n H_n^{\rm rec}.
\end{align}
The factor $H_n^{\rm rec}$ has no dependence on $K(n)$, and its mean satisfies
\begin{equation}\label{eq:perturb-mean-bound}
 \begin{aligned}
 \E H_n^{\rm rec}
 &=2C(M+1)\{B\sqrt T\,\E\sqrt{V_n}+MT\E V_n\}\\
 &\le2C(M+1)\{B\sqrt{T(CB^2+\sigma^2)}+MT(CB^2+\sigma^2)\}.
 \end{aligned}
\end{equation}
Here $\E V_n=\boldsymbol{\beta}_*^\top\mat R_n\boldsymbol{\beta}_*+\sigma^2$, and Jensen's inequality bounds $\E\sqrt{V_n}$. Hence $H_n^{\rm rec}=O_p(1)$ and recovery costs $O_p(\rho_n)$, uniformly in the weights and dictionary size.

\subsection{Proof of Theorem~\ref{thm:fixed-grid}}\label{supp:proof-thm:fixed-grid}
The proof compares the computed criterion with the realized risk on the fixed dictionary, adds the recovery error, and divides by the finite-oracle scale. No comparison with noise-averaged risk is needed.

\begin{proof}
\emph{Step 1: compare the estimated and oracle weights.}
Use $\Gamma_{n,K}$ from \eqref{eq:finite-errors}. Repeating the proof of Proposition~\ref{thm:oracle} with this finite-dictionary maximum in place of $\Gamma_n$ gives
\[
 0\le\calE_n(\widehat{\boldsymbol{w}})-\mathcal L_n^{\rm or}
 \le2M^2(\Gamma_{n,K}+\mathsf E_n)+\delta_n.
\]
Indeed, the centered criterion differs from the risk by at most $M^2(\Gamma_{n,K}+\mathsf E_n)$ simultaneously over $\mathcal W_{K,M}$; approximate minimization then compares the estimated and oracle weights. This argument is valid for every deterministic dictionary size. For fixed $K$, Lemma~\ref{thm:kernel} gives $\Gamma_{n,K}=O_p(n^{-1/4})$.

\emph{Step 2: account for recursive recovery.}
By \eqref{eq:perturb-risk-bound}, the risk change from $\widehat{\boldsymbol{w}}$ to $\widetilde{\boldsymbol{w}}$ is at most $\rho_nH_n^{\rm rec}$, where $H_n^{\rm rec}=O_p(1)$. The recovered weights remain in $\mathcal W_{K,M}$, so their risk is no smaller than $\mathcal L_n^{\rm or}$. Consequently,
\begin{equation}\label{eq:recovered-grid-bound}
 \begin{split}
 0\le\calE_n(\widehat{\boldsymbol{\beta}}_{\rm syn})-\mathcal L_n^{\rm or}
 &\le2M^2(\Gamma_{n,K}+\mathsf E_n)+\delta_n+\rho_nH_n^{\rm rec}\\
 &=O_p(n^{-1/4}+\rho_n)+2M^2\mathsf E_n+\delta_n.
 \end{split}
\end{equation}
This additive bound only needs vanishing computational and recovery errors for convergence to zero; the oracle-scale assumption is used in the next step.

\emph{Step 3: divide by the oracle scale.}
On $\{\mathcal L_n^{\rm or}\ge cr_n\}$, \eqref{eq:recovered-grid-bound} gives
\[
 0\le\frac{\calE_n(\widehat{\boldsymbol{\beta}}_{\rm syn})}{\mathcal L_n^{\rm or}}-1
 \le\frac{2M^2(\Gamma_{n,K}+\mathsf E_n)+\delta_n+\rho_nH_n^{\rm rec}}{cr_n}.
\]
By \eqref{eq:fixed-grid-relative-condition}, the right side converges to zero in probability and the displayed event has probability tending to one. Define the ratio to be $1$ on $\{\mathcal L_n^{\rm or}=0\}$; this event has probability tending to zero. This proves \eqref{eq:fixed-grid-relative-optimality}. Theorem~\ref{thm:forward}(ii) identifies the recovered ensemble exactly with its $K$-stage recursive learning procedure.
\end{proof}

\paragraph{Transfer of the intermediate comparisons.}
Proposition~\ref{prop:finite-relative} concerns the computed weights $\widehat{\boldsymbol{w}}$. On a deterministic regular grid, its three ratios also hold for the recovered weights $\widetilde{\boldsymbol{w}}$ when $\rho_n=o(r_n)$. For the realized risk, this follows from \eqref{eq:perturb-risk-bound}. For the noise-averaged risk, the argument leading to \eqref{eq:perturb-risk-bound} gives $|\calE_n(\boldsymbol{w})-\calE_n(\boldsymbol{w}')|\le\rho_nH_n^{\rm rec}$ simultaneously for all feasible pairs with $\|\boldsymbol{w}-\boldsymbol{w}'\|_1\le\rho_n(M+1)$. Averaging over the training noise for each fixed pair and then substituting the selected pair gives
\[
 |\overline{\calE}_n(\widetilde{\boldsymbol{w}})-\overline{\calE}_n(\widehat{\boldsymbol{w}})|
 \le\rho_n\E_\varepsilon[H_n^{\rm rec}\mid\mat X]=O_p(\rho_n),
\]
where \eqref{eq:perturb-mean-bound} and Markov's inequality give the stochastic order; the substitution is valid because the bound does not depend on the pair. Dividing by $\mathcal L_n^{\rm or}$ or $\overline{\mathcal L}_n^{\rm or}$ proves the transfer of the ratios. Condition~\ref{cond:identification}(c) separately controls recovery of the stage parameters.

\subsection{Signed Measures and the Continuous Criterion}
The class $\mathcal V_{T,M}$ in Section~\ref{sec:path-optimality} allows weights at any training time in $[0,T]$. The identities below connect this class to the finite-dictionary criterion used by AWARE.

For distinct checkpoint times, the finite vector $\boldsymbol{w}$ is identified with the atomic signed measure
\begin{equation}\label{eq:atomic-weights}
 \nu_{\boldsymbol{w}}=\sum_{k=1}^K w_k\delta_{t_k},\qquad
 \nu_{\boldsymbol{w}}([0,T])=\boldsymbol{1}^\top\boldsymbol{w},\qquad
 \|\nu_{\boldsymbol{w}}\|_{\TV}=\sum_{k=1}^K|w_k|.
\end{equation}
Repeated checkpoint times are first combined; otherwise total variation can be smaller than the displayed absolute sum. The class $\mathcal V_{T,M}$ and $\widehat{\boldsymbol{\beta}}_\nu$ are defined in \eqref{eq:measureclass}.
The total-variation bound is the measure analogue of the $\ell^1$ bound on the whole weight vector. By the Jordan decomposition, every such measure can be written
\[
 \nu=(1+a)\pi_+-a\pi_-,\qquad
 0\le a\le(M-1)/2,
\]
where $\pi_+,\pi_-$ are probability measures (choose $\pi_-$ arbitrarily when $a=0$). Conversely every displayed combination is feasible. Hence $M=1$ gives ordinary probability distributions over checkpoint times, whereas $M>1$ allows bounded subtraction of one average from another.

For a density $d\nu(t)=w(t)\,dt$, the constraints are $\int_0^T w(t)dt=1$ and $\int_0^T|w(t)|dt\le M$. The measure formulation also includes atoms, which represent individual checkpoints. Grid weights are obtained by integrating the density over the corresponding cells, as constructed in the proof below.

\paragraph{The continuous leave-one-out criterion.}
Integrating each leave-one-out residual against the ensemble measure gives the criterion
\begin{equation}\label{eq:continuous-criterion}
 \widehat{\mathcal C}_n(\nu)=\frac1n\sum_i\left\{\int_0^T e_i(t)\,d\nu(t)\right\}^2
 =\iint\widehat K_n(s,t)\,d\nu(s)d\nu(t).
\end{equation}
For an atomic measure, this equals $\boldsymbol{w}^\top\widehat{\mat A}_n\boldsymbol{w}$, so finite-grid estimation discretizes the continuous problem with the same normalization and total-variation constraint. The mass-one constraint makes subtracting $\sigma^2$ irrelevant to minimization, as in \eqref{eq:noise-shift}.
The mass-one constraint also gives $\calE_n(\nu)=\iint K_n(s,t)d\nu(s)d\nu(t)$. Since $\|\nu\|_{\TV}\le M$, the uniform cross-risk error controls this entire continuous class:
\[
 \sup_{\nu\in\mathcal V_{T,M}}
 |\widehat{\mathcal C}_n(\nu)-\sigma^2-\calE_n(\nu)|\le M^2\Gamma_n.
\]
Replacing $\widehat K_n(s,t)$ by $n^{-1}\check{\boldsymbol{e}}(s)^\top\check{\boldsymbol{e}}(t)$ adds at most
\[
 M^2\sup_{s,t}\left|\frac1n\check{\boldsymbol{e}}(s)^\top\check{\boldsymbol{e}}(t)-\widehat K_n(s,t)\right|.
\]
Proposition~\ref{prop:residual-accuracy} therefore applies to the continuous comparison as well as to any finite dictionary.
By Proposition~\ref{prop:measure-grid}, the infimum defining $\mathcal L_n^{\rm path}$ in \eqref{eq:path-oracle-definition} is a minimum.

\subsection{Proof of Proposition~\ref{prop:measure-grid}}\label{supp:proof-prop:measure-grid}
Assigning the mass in each grid cell to its right endpoint preserves total mass and cannot increase total variation. Continuity of the fitted path then controls the change in coefficients and risk. We use this construction to prove all three claims of Proposition~\ref{prop:measure-grid}.

\begin{proof}
Fix the observed sample for Steps 1--2; randomness enters only in the rate in Step 3.

\emph{Step 1: preservation of the class and of predictions.}
Put $t_k=kT/K$ and $\Delta=T/K$, and use the disjoint Borel cells $I_1=[0,\Delta]$ and $I_k=((k-1)\Delta,k\Delta]$ for $2\le k\le K$. Each cell has diameter $\Delta$ and contains $t_k$. Define
\[
 \Omega_n^{\rm flow}(h)=\sup_{\substack{s,t\in[0,T]\\|s-t|\le h}}\|\widehat{\boldsymbol{\beta}}_s-\widehat{\boldsymbol{\beta}}_t\|.
\]
Given $\nu\in\mathcal V_{T,M}$, set $w_k=\nu(I_k)$. The cells form a disjoint partition, so
\[
 \sum_kw_k=\sum_k\nu(I_k)=1,\qquad
 \sum_k|w_k|\le\sum_k|\nu|(I_k)=\|\nu\|_{\TV}\le M.
\]
Moreover,
\[
 \widehat{\boldsymbol{\beta}}_{\nu_{\boldsymbol{w}}}-\widehat{\boldsymbol{\beta}}_\nu
 =\sum_k\int_{I_k}(\widehat{\boldsymbol{\beta}}_{t_k}-\widehat{\boldsymbol{\beta}}_t)\,d\nu(t).
\]
Taking norms and using $|t_k-t|\le\Delta$ within each cell gives
\begin{equation}\label{eq:measure-approximation}
 \begin{aligned}
 \|\widehat{\boldsymbol{\beta}}_{\nu_{\boldsymbol{w}}}-\widehat{\boldsymbol{\beta}}_\nu\|
 &\le\sum_k\int_{I_k}\|\widehat{\boldsymbol{\beta}}_{t_k}-\widehat{\boldsymbol{\beta}}_t\|\,d|\nu|(t)\\
 &\le M\Omega_n^{\rm flow}(\Delta).
 \end{aligned}
\end{equation}
Thus $\boldsymbol{w}\in\mathcal W_{K,M}$, and continuity of the fitted path on $[0,T]$ gives $\Omega_n^{\rm flow}(\Delta)\to0$ as $K\to\infty$, proving uniform approximation over $\mathcal V_{T,M}$.

\emph{Step 2: attainment and comparison of the two oracles.}
Let $C([0,T])$ be the space of continuous real functions on $[0,T]$, with the supremum norm. By the Riesz representation theorem, its dual is the space of finite signed Borel measures on $[0,T]$ with the total-variation norm, and by the Banach--Alaoglu theorem the ball $\{\nu:\|\nu\|_{\TV}\le M\}$ is weak-* compact. The mass-one constraint defines a weak-* closed subset, because $\nu\mapsto\int1\,d\nu$ is weak-* continuous; hence $\mathcal V_{T,M}$ is weak-* compact. For each fixed sample, every coordinate of the finite-dimensional path $t\mapsto\widehat{\boldsymbol{\beta}}_t$ is continuous, so $\nu\mapsto\widehat{\boldsymbol{\beta}}_\nu$ and the quadratic excess risk $\calE_n(\nu)$ are weak-* continuous. A continuous function on a compact set attains its minimum, which proves the existence of a minimizing measure $\nu_n^*$.

Recall $B_{n,T}=\sup_{t\le T}\|\widehat{\boldsymbol{\beta}}_t\|$. Any feasible measure or finite weight vector gives a predictor with norm at most $MB_{n,T}$. For two such coefficient vectors $\boldsymbol{b}_1,\boldsymbol{b}_2\in\R^p$, identity~\eqref{eq:excess-risk-difference} then implies
\begin{equation}\label{eq:bounded-predictor-risk-difference}
 |\calE_n(\boldsymbol{b}_1)-\calE_n(\boldsymbol{b}_2)|
 \le C\|\boldsymbol{b}_1-\boldsymbol{b}_2\|
       (\|\boldsymbol{b}_1\|+\|\boldsymbol{b}_2\|+2B)
 \le2C(B+MB_{n,T})\|\boldsymbol{b}_1-\boldsymbol{b}_2\|.
\end{equation}
Discretize $\nu_n^*$ by Step 1 and apply this inequality. The grid oracle cannot be worse than this discretized predictor, while it cannot improve on the continuous oracle because every feasible grid measure belongs to $\mathcal V_{T,M}$. These two comparisons give
\begin{equation}\label{eq:grid-oracle-error}
 0\le\mathcal L_n^{\rm or}-\mathcal L_n^{\rm path}
 \le2CM(B+MB_{n,T})\Omega_n^{\rm flow}(\Delta).
\end{equation}
The right-hand side tends to zero as the grid is refined, proving convergence of the finite-grid oracle.

\emph{Step 3: a rate independent of the dictionary size.}
By the full-data bounds \eqref{eq:full-path-bounds},
\[
 B_{n,T}\le\sqrt{TV_n},\qquad
 \|\widehat{\boldsymbol{\beta}}_s-\widehat{\boldsymbol{\beta}}_t\|
 =\left\|\int_t^s\dot{\widehat{\boldsymbol{\beta}}}_u\,du\right\|
 \le|s-t|\sqrt{L_nV_n}.
\]
Define
\begin{equation}\label{eq:grid-gap-factor}
 G_n^{\rm grid}:=2CM(B+M\sqrt{TV_n})\sqrt{L_nV_n}.
\end{equation}
Then $0\le\mathcal L_n^{\rm or}-\mathcal L_n^{\rm path}\le\Delta G_n^{\rm grid}$ for this grid.
Under Condition~\ref{cond:model}, the fixed moments of $L_n,V_n$ are bounded by Supplementary Section~\ref{app:kernel}; Condition~\ref{cond:dictionary}(a) fixes $T,M$. H\"older's inequality therefore gives $\sup_n\E G_n^{\rm grid}<\infty$ and $G_n^{\rm grid}=O_p(1)$. Since $G_n^{\rm grid}$ has no dependence on $K$, the $O_p(T/K)$ bound holds along any growing sequence of regular grids.
\end{proof}

\subsection{Proof of Theorem~\ref{thm:relative}}\label{supp:proof-thm:relative}
The proof extends the fixed-grid comparison to the whole path by adding the discretization error and using uniform cross-risk control. It reuses the recovery bound from Section~\ref{supp:recovery-error} and follows the error decomposition in Section~\ref{sec:path-optimality}. The additive bound does not require a positive oracle scale, so it also supports the checkpoint comparisons in Theorem~\ref{thm:checkpoint-dominance}.

\begin{proof}
With the weights from \eqref{eq:synthetic-estimator}, decompose the excess over the path oracle as
\begin{align*}
 \calE_n(\widehat{\boldsymbol{\beta}}_{\rm syn})-\mathcal L_n^{\rm path}
 &=\underbrace{\calE_n(\widetilde{\boldsymbol{w}})-\calE_n(\widehat{\boldsymbol{w}})}_{\text{recovery perturbation}}\\
 &\quad+\underbrace{\calE_n(\widehat{\boldsymbol{w}})-\mathcal L_n^{\rm or}}_{\text{criterion estimation and optimization}}\\
 &\quad+\underbrace{\mathcal L_n^{\rm or}-\mathcal L_n^{\rm path}}_{\text{grid approximation}}.
\end{align*}
The last two terms are nonnegative; we bound the absolute value of the first.

\emph{Step 1: control grid approximation and weight estimation.}
Proposition~\ref{prop:measure-grid} and \eqref{eq:grid-gap-factor} give
$0\le\mathcal L_n^{\rm or}-\mathcal L_n^{\rm path}\le(T/K(n))G_n^{\rm grid}$.
Proposition~\ref{thm:oracle} gives
\[
 0\le\calE_n(\widehat{\boldsymbol{w}})-\mathcal L_n^{\rm or}
 \le2M^2(\Gamma_n+\mathsf E_n)+\delta_n.
\]
Let $\widetilde{\boldsymbol{w}}$ be the selected perturbation in \eqref{eq:perturb}. Proposition~\ref{prop:perturb} shows that both weight vectors are feasible and that
$\|\widetilde{\boldsymbol{w}}-\widehat{\boldsymbol{w}}\|_1\le\rho_n(M+1)$.

\emph{Step 2: apply the common recovery bound.}
Section~\ref{supp:recovery-error} gives
$|\calE_n(\widetilde{\boldsymbol{w}})-\calE_n(\widehat{\boldsymbol{w}})|\le\rho_nH_n^{\rm rec}$,
where $H_n^{\rm rec}=O_p(1)$ uniformly in the dictionary size. Thus recovery contributes $O_p(\rho_n)$ for the growing grids considered here.

\emph{Step 3: assemble the oracle bound and recover the recursive learning procedure.}
The perturbed weights are feasible and have nonzero binomial moments. Theorem~\ref{thm:forward}(ii) therefore recovers their predictor exactly as a finite recursive learning procedure. Combining the three bounds gives
\begin{equation}\label{eq:path-error-decomposition}
 \begin{split}
 0\le\calE_n(\widehat{\boldsymbol{\beta}}_{\rm syn})-\mathcal L_n^{\rm path}
 &\le\rho_nH_n^{\rm rec}+(T/K(n))G_n^{\rm grid}
       +2M^2(\Gamma_n+\mathsf E_n)+\delta_n\\
 &=O_p(\rho_n+T/K(n)+n^{-1/12})
       +2M^2\mathsf E_n+\delta_n.
 \end{split}
\end{equation}
This additive bound uses Conditions~\ref{cond:model}, \ref{cond:dictionary}(a), \ref{cond:computation}(a), and \ref{cond:continuum}(a), without the positive oracle-scale assumption. We also use it in the checkpoint comparisons.

\emph{Step 4: divide by the oracle scale.}
For \eqref{eq:path-relative-optimality}, define the ratio to be $1$ on $\{\mathcal L_n^{\rm path}=0\}$. Condition~\ref{cond:continuum}(b) makes the probability of this event tend to zero, so this convention does not affect convergence in probability.
On $\{\mathcal L_n^{\rm path}\ge cr_n\}$, \eqref{eq:path-error-decomposition} implies
\[
 0\le\frac{\calE_n(\widehat{\boldsymbol{\beta}}_{\rm syn})}{\mathcal L_n^{\rm path}}-1
 \le\frac{\rho_nH_n^{\rm rec}+(T/K(n))G_n^{\rm grid}+2M^2(\Gamma_n+\mathsf E_n)+\delta_n}{cr_n}.
\]
By Steps 1--2, $G_n^{\rm grid}$ and $H_n^{\rm rec}$ are $O_p(1)$, and Lemma~\ref{thm:kernel} gives $\Gamma_n=O_p(n^{-1/12})$. Condition~\ref{cond:continuum}(b) makes each numerator term $o_p(r_n)$ and makes the displayed event have probability tending to one. The ratio therefore converges to one in probability, proving \eqref{eq:path-relative-optimality}.
\end{proof}

\section{Proofs of the Checkpoint Comparisons}\label{supp:example-proofs}
We first prove the two-checkpoint, low-rank and isotropic comparisons in Section~\ref{sec:time-advantage}. We then show how AWARE retains an advantage over checkpoint selection and quantify the margin in the isotropic example. Section~\ref{supp:ridge-comparison} proves the comparison with ridge regression.

\subsection{Proof of Proposition~\ref{prop:twomodel}}\label{supp:proof-prop:twomodel}
We construct a feasible signed perturbation of the best checkpoint that strictly decreases risk.

\begin{proof}
Write
\[
 \boldsymbol{e}=\widehat{\boldsymbol{\beta}}_{t_{\rm opt}}-\boldsymbol{\beta}_*,
 \qquad
 \boldsymbol{d}=\widehat{\boldsymbol{\beta}}_{t^{\prime}}-\widehat{\boldsymbol{\beta}}_{t_{\rm opt}}.
\]
The assumption is $\langle\boldsymbol{e},\boldsymbol{d}\rangle_{\mat R_n}\ne0$. Since $\mat R_n\succeq0$, the Cauchy--Schwarz inequality $\langle\boldsymbol{e},\boldsymbol{d}\rangle_{\mat R_n}^2\le\|\boldsymbol{e}\|_{\mat R_n}^2\|\boldsymbol{d}\|_{\mat R_n}^2$ gives $\|\boldsymbol{d}\|_{\mat R_n}>0$.
For $\boldsymbol{w}(\alpha)=(1-\alpha,\alpha)^\top$, the ensemble coefficient is $\widehat{\boldsymbol{\beta}}_{t_{\rm opt}}+\alpha\boldsymbol{d}$, and direct expansion gives
\begin{equation}\label{eq:gain}
 \calE_n(\boldsymbol{w}(\alpha))-\calE_n(t_{\rm opt})
 =2\alpha\langle\boldsymbol{e},\boldsymbol{d}\rangle_{\mat R_n}+\alpha^2\|\boldsymbol{d}\|_{\mat R_n}^2.
\end{equation}
The constraint $|1-\alpha|+|\alpha|\le M$ is equivalent to
\[
 \alpha\in[(1-M)/2,(1+M)/2].
\]
Because $M>1$, this interval contains a neighborhood of zero. Choose
\[
 \eta=\min\!\left\{\frac{M-1}{4},
       \frac{|\langle\boldsymbol{e},\boldsymbol{d}\rangle_{\mat R_n}|}{\|\boldsymbol{d}\|_{\mat R_n}^2}\right\}>0,
 \qquad \alpha=-\eta\operatorname{sign}\langle\boldsymbol{e},\boldsymbol{d}\rangle_{\mat R_n}.
\]
This choice is feasible, and \eqref{eq:gain} yields
\[
 \calE_n(\boldsymbol{w}(\alpha))-\calE_n(t_{\rm opt})
 =-2\eta|\langle\boldsymbol{e},\boldsymbol{d}\rangle_{\mat R_n}|+\eta^2\|\boldsymbol{d}\|_{\mat R_n}^2
 \le-\eta|\langle\boldsymbol{e},\boldsymbol{d}\rangle_{\mat R_n}|<0.
\]
The minimum over $\mathcal W_{2,M}$ is no larger than the risk at these feasible weights. Since $\calE_n(t_{\rm opt})=\min_{t\in[0,T]}\calE_n(t)$, the claimed strict inequality follows.
\end{proof}

The non-orthogonality assumption is essential. If $\langle\boldsymbol{e},\boldsymbol{d}\rangle_{\mat R_n}=0$, \eqref{eq:gain} is nonnegative for every $\alpha$. Positive risk and distinct checkpoints do not exclude this case, even for a gradient-flow path. For example, take $\mat R_n=\mat S=\mat I_2$, $\mat X^\top\boldsymbol{Y}/n=(2,0)^\top$, $\boldsymbol{\beta}_*=(1,1)^\top$, and $T>\log2$. Then
\[
 \widehat{\boldsymbol{\beta}}_t=(2(1-e^{-t}),0)^\top,
 \qquad \calE_n(t)=(1-2e^{-t})^2+1.
\]
The optimum is $t_{\rm opt}=\log2$, with excess risk one and a nonzero coefficient error. Every other checkpoint differs from it in the first coordinate, whereas its error lies in the second coordinate. Every ensemble also has second coordinate zero, so no ensemble can attain risk below one.

\subsection{Proof of Proposition~\ref{prop:lowrank-oracle}}\label{supp:proof-prop:lowrank-oracle}
We obtain the limiting risk uniformly over the feasible weights. A polynomial root count gives a positive lower bound, and a signed combination of the last two checkpoints gives a strict improvement.

\begin{proof}
\emph{Part (i): existence of the bounded oracle.} The centered Gaussian specialization \eqref{eq:gaussian-examples} gives $\mat R_n=\mat C_n$. Under \eqref{eq:lowrank-covariance}, the active Gaussian design has rank $r$ and distinct positive sample eigenvalues almost surely. The fitted vector lies in the active subspace, and $\mat C_n$ annihilates its orthogonal complement. Consequently,
\begin{equation}\label{eq:lowrank-gap}
 \calE_n(\boldsymbol{w})=\boldsymbol{D}_n(\boldsymbol{w})^\top\mat C_{n,r}\boldsymbol{D}_n(\boldsymbol{w}),
 \qquad \mat C_{n,r}\succ0.
\end{equation}
This quadratic form is continuous in $\boldsymbol{w}$, and $\mathcal W_{K,M}$ is compact. Its minimum is therefore attained, proving \eqref{eq:lowrank-oracle}.

\emph{Part (ii).} In the fixed-dimensional range of $\mat C_n$, Gaussian moments give
\[
 \E\|\mat S-\mat C_n\|_F^2
 =\frac{(\operatorname{tr}\mat C_n)^2+\operatorname{tr}(\mat C_n^2)}{n},
 \qquad
 \E\|\mat X^\top\boldsymbol{\varepsilon}/n\|^2
 =\frac{\sigma^2\operatorname{tr}\mat C_n}{n}.
\]
Both norms are therefore $O_p(n^{-1/2})$. Equation~\eqref{eq:matrix-function-stability} and $\|g_u(\mat S)\|_{\op}\le u$ imply
\begin{align*}
 \Upsilon_{n,T}
 &:=\sup_{0\le u\le T}
       \|\widehat{\boldsymbol{\beta}}_u-(\mat I_p-e^{-u\mat C_n})\boldsymbol{\beta}_*\|\\
 &\le BT\|\mat S-\mat C_n\|_{\op}
       +T\|\mat X^\top\boldsymbol{\varepsilon}/n\|
 =O_p(n^{-1/2}).
\end{align*}
Write $z_j=e^{-T\mu_j/K}$ and $P_{\boldsymbol{w}}(z)=\sum_{k=1}^K w_kz^k$. The ensemble differs from its population counterpart in norm by at most $M\Upsilon_{n,T}$, uniformly over $\mathcal W_{K,M}$. The population residual in direction $j$ is $P_{\boldsymbol{w}}(z_j)\boldsymbol{v}_{j,n}^\top\boldsymbol{\beta}_*$, with $|P_{\boldsymbol{w}}(z_j)|\le M$. By \eqref{eq:excess-risk-difference} and convergence of the signal coordinates,
\begin{equation}\label{eq:lowrank-limit-polynomial}
 \sup_{\boldsymbol{w}\in\mathcal W_{K,M}}
 \left|\calE_n(\boldsymbol{w})-R(\boldsymbol{w})\right|\pto0,\qquad
 R(\boldsymbol{w})=\sum_{j=1}^r\mu_j b_j^2P_{\boldsymbol{w}}(z_j)^2.
\end{equation}
The same argument gives uniform convergence of $\calE_n(u)$ on $[0,T]$ to $\sum_j\mu_j b_j^2e^{-2u\mu_j}$, a strictly decreasing function. Taking minima gives the two limits in \eqref{eq:lowrank-consistency}.

If $R(\boldsymbol{w})=0$, all $r$ distinct $z_j$ are roots of $P_{\boldsymbol{w}}$, as is zero. This is impossible since the degree is at most $K\le r$ and $P_{\boldsymbol{w}}(1)=1$. Compactness therefore gives $\ell_{K,M}>0$. To prove the strict upper bound, set $\boldsymbol{w}(a)=(1+a)\boldsymbol{e}_K-a\boldsymbol{e}_{K-1}$ for $0\le a\le(M-1)/2$. These weights are feasible, $R(\boldsymbol{w}(0))=d_T$, and
\[
 \left.\frac{d}{da}R(\boldsymbol{w}(a))\right|_{a=0}
 =-2\sum_{j=1}^r\mu_j b_j^2 z_j^{2K-1}(1-z_j)<0.
\]
Hence $\ell_{K,M}<d_T$, which proves \eqref{eq:lowrank-separation}.
\end{proof}

\paragraph{Rank-two illustration.}\label{supp:simulation-algebra}
With $(\mu_1,\mu_2)=(1,2)$, $b_1=b_2=1$, $K=2$ and $T=2\log2$, we have $(z_1,z_2)=(1/2,1/4)$. For $\boldsymbol{w}=(-a,1+a)^\top$, \eqref{eq:lowrank-limit-polynomial} gives
\[
 R(\boldsymbol{w})=\left(\frac{1-a}{4}\right)^2
   +2\left(\frac{1-3a}{16}\right)^2
   =\frac{9-22a+17a^2}{128}.
\]
The minimizer $a=11/17$ gives $\|\boldsymbol{w}\|_1=39/17<3$ and risk $1/68$. At $a=0$ the last checkpoint has risk $9/128$ in the limit.

\subsection{Proof of Proposition~\ref{prop:strict}}\label{app:strict}
We derive the limiting spectral risk and use a continuous ensemble to construct the finite-grid weights in the proposition. The continuous ensemble class and its risk notation are defined in Section~\ref{sec:path-optimality}. For $\nu\in\mathcal V_{T,M}$, define the filters
\[
 q_\nu(\mu)=\int_0^T h_t(\mu)\,d\nu(t),\qquad
 \phi_\nu(\mu)=1-q_\nu(\mu)=\int_0^T e^{-t\mu}\,d\nu(t).
\]
The finite-grid weights come from the capped exponential probability measure
\begin{equation}\label{eq:cap}
 \nu_6(dt)=e^{-t}\mathbf1_{[0,6)}(t)\,dt+e^{-6}\delta_6(dt).
\end{equation}
Its residual filter is $\phi_{\nu_6}(\mu)=(1+\mu e^{-6(1+\mu)})/(1+\mu)$. Below we establish $\calE_n(\nu_6)\pto\calE(\nu_6)$, where
\[
 \calE(\nu_6)=\int[\phi_{\nu_6}(\mu)^2+(1-\phi_{\nu_6}(\mu))^2/\mu]dF(\mu),
\]
and prove the strict margin
\begin{equation}\label{eq:strict}
 \inf_{0\le t\le6}\calE(t)-\calE(\nu_6)>3/800000>0.
\end{equation}
The measure belongs to $\mathcal V_{6,M}$ for every $M\ge1$.

\begin{proof}[Proof of Proposition~\ref{prop:strict}]
\emph{Step 1: derive the limiting risk from bias, variance, and their cross term.}
Work under the model of Proposition~\ref{prop:strict}, with $T=6$.
For a fixed $\nu\in\mathcal V_{T,M}$, use the filters $\phi_\nu$ and $q_\nu$ defined above. Also write $g_\nu(\mu)=\int_0^T g_t(\mu)\,d\nu(t)$, so $q_\nu(\mu)=\mu g_\nu(\mu)$ and $\widehat{\boldsymbol{\beta}}_\nu=g_\nu(\mat S)\mat X^\top\boldsymbol{Y}/n$. Define
\[
 \mat J_\nu=g_\nu(\mat S)\mat X^\top/n,\qquad
 \boldsymbol{A}_\nu=\phi_\nu(\mat S)\boldsymbol{\beta}_*.
\]
Expanding the squared coefficient error gives
\begin{equation}\label{eq:mp-risk-expansion}
 \calE_n(\nu)=\|\boldsymbol{A}_\nu\|^2
      +\boldsymbol{\varepsilon}^\top\mat J_\nu^\top\mat J_\nu\boldsymbol{\varepsilon}
      -2\boldsymbol{A}_\nu^\top\mat J_\nu\boldsymbol{\varepsilon}.
\end{equation}
We control the three terms separately. Let $\widehat{\boldsymbol{\mu}}=(\widehat{\mu}_1,\ldots,\widehat{\mu}_p)^\top$ denote the vector of sample eigenvalues and $\mat B_\nu=\phi_\nu(\mat S)^2$. Right orthogonal invariance permits a Haar eigenbasis independent of the sample eigenvalues, using auxiliary uniform rotations within any repeated eigenspaces. This choice does not change the quadratic form. Conditional on the eigenvalues, the coordinates of the deterministic unit signal in that basis are uniform on the unit sphere. As in Section~\ref{sec:lowrank-oracle}, write $\Theta_j=\boldsymbol{U}_j^\top\boldsymbol{\beta}_*$ for the signal coordinates, and set $\boldsymbol{\Theta}=(\Theta_1,\ldots,\Theta_p)^\top$. The sphere identities
$\E\Theta_j^2=1/p$, $\E\Theta_j^4=3/\{p(p+2)\}$, and
$\E\Theta_j^2\Theta_\ell^2=1/\{p(p+2)\}$ for $j\ne\ell$ give
\begin{align*}
 \E[\|\boldsymbol{A}_\nu\|^2\mid\widehat{\boldsymbol{\mu}}]
 &=\frac1p\operatorname{tr}\mat B_\nu,\\
 \operatorname{Var}(\|\boldsymbol{A}_\nu\|^2\mid\widehat{\boldsymbol{\mu}})
 &=\frac{2}{p(p+2)}\left\{\operatorname{tr}(\mat B_\nu^2)
                    -\frac{(\operatorname{tr}\mat B_\nu)^2}{p}\right\}
 \le\frac{2M^4}{p+2}.
\end{align*}
Here $|\phi_\nu|\le M$. Also
$\mu g_\nu(\mu)^2\le M^2T$, by integrating $\sqrt{\mu}|g_t(\mu)|\le\sqrt T$ against $|\nu|$. Therefore
$\|\mat J_\nu\|_{\op}^2\le M^2T/n$ and
$\operatorname{rank}(\mat J_\nu)\le n$.
Conditional Gaussian moments yield
\begin{align*}
 \E_\varepsilon[\boldsymbol{\varepsilon}^\top\mat J_\nu^\top\mat J_\nu\boldsymbol{\varepsilon}\mid\mat X]
 &=\frac1n\operatorname{tr}\{\mat Sg_\nu(\mat S)^2\},\\
 \operatorname{Var}_\varepsilon(\boldsymbol{\varepsilon}^\top\mat J_\nu^\top\mat J_\nu\boldsymbol{\varepsilon}\mid\mat X)
 &=2\operatorname{tr}\{(\mat J_\nu^\top\mat J_\nu)^2\}
 \le\frac{2M^4T^2}{n},\\
 \E_\varepsilon[(2\boldsymbol{A}_\nu^\top\mat J_\nu\boldsymbol{\varepsilon})^2\mid\mat X]
 &=4\|\mat J_\nu^\top\boldsymbol{A}_\nu\|^2
 \le\frac{4M^4T}{n}.
\end{align*}
These are also special cases of the quadratic-form calculation in \eqref{eq:nongaussian-kernel-variance}. With $F_n=p^{-1}\sum_{j=1}^p\delta_{\widehat{\mu}_j}$, \eqref{eq:mp-risk-expansion} consequently becomes
\[
 \calE_n(\nu)=\int\phi_\nu(\mu)^2\,dF_n(\mu)
       +\frac pn\int \mu g_\nu(\mu)^2\,dF_n(\mu)+o_p(1).
\]
Both integrands are bounded and continuous on $[0,\infty)$. The Marchenko--Pastur limit and $p/n\to1$ yield
\begin{equation}\label{eq:mprisk}
 \calE_n(\nu)\pto \calE(\nu)=\int[\phi_\nu(\mu)^2+(1-\phi_\nu(\mu))^2/\mu]dF(\mu).
\end{equation}
Functions at zero are interpreted continuously.

\emph{Step 2: make the convergence uniform over the checkpoint path.}
To obtain uniform convergence, apply the difference-of-squares identity and \eqref{eq:full-path-bounds}, with $C=B=1$ and $T=6$:
\[
 |\calE_n(s)-\calE_n(t)|
 \le2(1+\sqrt{6V_n})\sqrt{L_nV_n}\,|s-t|.
\]
The random Lipschitz coefficient is $O_p(1)$ by the moment bounds in Supplementary Section~\ref{app:kernel}. Let $\mathcal T_h$ be a fixed finite mesh such that every $t\in[0,6]$ is within $h$ of a mesh point, and put $\omega_{\calE}(h)=\sup_{|s-t|\le h}|\calE(s)-\calE(t)|$, with $s,t\in[0,6]$. Then
\begin{align*}
 \sup_{0\le t\le6}|\calE_n(t)-\calE(t)|
 &\le\max_{u\in\mathcal T_h}|\calE_n(u)-\calE(u)|\\
 &\quad+2(1+\sqrt{6V_n})\sqrt{L_nV_n}\,h+\omega_{\calE}(h).
\end{align*}
For any $\epsilon,\eta>0$, first choose $C_{\rm lip}$ so that the Lipschitz coefficient exceeds $C_{\rm lip}$ with limiting upper probability less than $\eta$. Next choose $h$ so that $C_{\rm lip}h+\omega_{\calE}(h)<\epsilon/2$, using continuity of $\calE$ on $[0,6]$. For this fixed mesh, the maximum in the display converges to zero in probability by Step 1. Hence the limiting upper probability that the supremum exceeds $\epsilon$ is at most $\eta$. Since $\eta$ is arbitrary, the convergence is uniform in probability. See \citet{ali} for the spectral-limit framework for gradient flow.

\emph{Step 3: show that every checkpoint stays above a common lower benchmark.}
For each $\mu>0$, minimizing $\phi^2+(1-\phi)^2/\mu$ over the residual value $\phi$ gives $\phi=1/(1+\mu)$. We show that every checkpoint filter $e^{-t\mu}$ stays separated from this benchmark on at least one of the two spectral intervals below.
Define $\calE_*=\int(1+\mu)^{-1}dF(\mu)$, the limiting risk of the pointwise optimal filter $1/(1+\mu)$; this is the residual filter of ridge regression with penalty one. Evaluating the Stieltjes transform of $F$ at $-1$ gives $\calE_*=(\sqrt5-1)/2\approx0.618034$, which gives the lower bound in \eqref{eq:fullrank-finite-separation}. Completing the square gives
\begin{equation}\label{eq:ridgegap}
 \calE(\nu)=\calE_*+\int(1+1/\mu)\left(\phi_\nu(\mu)-\frac1{1+\mu}\right)^2dF(\mu).
\end{equation}
Recall from the proposition that $dF(\mu)/d\mu=\sqrt{(4-\mu)/\mu}/(2\pi)$ on $(0,4)$. Split the possible stopping times at $1/2$.

For $t\le1/2$, use the interval $\mu\in[1,6/5]$. On this interval, $e^{-t\mu}\ge e^{-3/5}>27/50$, $1/(1+\mu)\le1/2$, and $dF/d\mu\ge1/(2\pi)$. The filter gap exceeds $1/25$ on an interval of length $1/5$. Using $1+1/\mu\ge1$ in \eqref{eq:ridgegap} gives $\calE(t)-\calE_*>1/(6250\pi)>10^{-5}$.

For $t\ge1/2$, use the interval $\mu\in[7/2,15/4]$. Here
\[
 e^{-t\mu}\le e^{-7/4}<7/40,\quad 1/(1+\mu)\ge4/19,\quad
 4/19-7/40>7/200,\quad dF/d\mu>1/(8\pi).
\]
Integration gives $\calE(t)-\calE_*>49/(1280000\pi)>10^{-5}$. The exponential inequalities follow from $1-3/5+(3/5)^2/2-(3/5)^3/6>27/50$ and $\sum_{k=0}^6(7/4)^k/k!>40/7$; use $\pi<22/7$ for the rational comparisons. Thus $\calE(t)-\calE_*\ge10^{-5}$ for every $t\ge0$.

\emph{Step 4: bound the capped ensemble's distance to the benchmark.}
Direct integration for \eqref{eq:cap} gives $\phi_{\nu_6}(\mu)-1/(1+\mu)=\mu e^{-6(1+\mu)}/(1+\mu)$, hence
\[
 \calE(\nu_6)-\calE_* =\int\frac{\mu}{1+\mu}e^{-12(1+\mu)}dF(\mu)<e^{-12}<1/160000.
\]
The last inequality follows from $e^3>\sum_{k=0}^8 3^k/k!>20$, raised to the fourth power. Subtracting the ensemble bound from the checkpoint bound gives
\[
 \inf_{0\le t\le6}\calE(t)-\calE(\nu_6)
 >\frac1{100000}-\frac1{160000}=\frac3{800000},
\]
which proves \eqref{eq:strict}.

\emph{Step 5: retain the margin on a finite recoverable grid.}
Set $\Delta=6/K$ and $t_k=k\Delta$. As in the proof of Proposition~\ref{prop:measure-grid}, use the cells $I_1=[0,t_1]$ and $I_k=(t_{k-1},t_k]$ for $2\le k\le K$, and move the mass in each cell to its right endpoint. The resulting measure is $\nu_{6,K}=\sum_{k=1}^K\nu_6(I_k)\delta_{t_k}$. Direct integration gives $\nu_6(I_k)=w_k^{(K)}$ for the weights in the proposition. Since $|e^{-t\mu}-e^{-u\mu}|\le \mu|t-u|$ for $\mu,t,u\ge0$,
\[
 |\phi_{\nu_{6,K}}(\mu)-\phi_{\nu_6}(\mu)|\le \mu\Delta.
\]
Both filters lie in $[0,1]$, so their limiting risk integrands differ by at most $2(\mu+1)\Delta$ for $\mu>0$, with continuous extension at zero. The support of $F$ is $[0,4]$, hence $|\calE(\nu_{6,K})-\calE(\nu_6)|\le10\Delta$. The strict margin therefore persists for all sufficiently large $K$. All grid weights are positive, with $w_K^{(K)}=e^{-(K-1)\Delta}>0$, so Theorem~\ref{thm:forward}(ii) recovers this ensemble with common stage duration $\Delta$. For every sufficiently large fixed $K$, Step 1 gives convergence of its realized risk to $\calE(\nu_{6,K})$, while Step 2 gives convergence of the minimum checkpoint risk to $\inf_{t\le6}\calE(t)$. The positive limiting gap and $\mathcal L_n^{\rm or}\le\calE_n(\boldsymbol{w}^{(K)})$ prove the upper inequality in \eqref{eq:fullrank-finite-separation}.

For the lower bound in \eqref{eq:fullrank-finite-separation}, apply \eqref{eq:mprisk} to each checkpoint and to each equally weighted pair. By polarization, all entries of the $K\times K$ matrix of inner products of checkpoint errors converge in probability. Since $K$ and $M$ are fixed, the quadratic risks converge uniformly on $\mathcal W_{K,M}$, with the uniform error bounded by $M^2$ times the largest entrywise error. By \eqref{eq:ridgegap} every limiting risk is at least $\calE_*=(\sqrt5-1)/2>1/2$. This lower bound applies to the limiting minimum as well.
\end{proof}

For the grid used in Section~\ref{sec:simulation-fullrank} ($T=6$, $K=24$), numerical integration of \eqref{eq:mprisk} gives limiting risk $0.623612$ for the explicit weights $\boldsymbol{w}^{(24)}$. The minimum limiting checkpoint risk on $[0,6]$ is approximately $0.624589$, so the ensemble reduces risk by about $0.16\%$.

\subsection{Proof of Theorem~\ref{thm:checkpoint-dominance}}\label{supp:proof-thm:checkpoint-dominance}
We establish a positive oracle gap under each sufficient condition and transfer it to AWARE with probability tending to one.

\begin{proof}
\emph{Case (a): remove part of the fixed-rank shrinkage bias.}
Here $\boldsymbol{m}_n=\mat P_n\boldsymbol{m}_{Z,n}$ and $\mat R_n=\mat P_n+\boldsymbol{m}_n\boldsymbol{m}_n^\top$. Set $\bar{\mu}=1+K_Z^2\log2$. On the range of $\mat P_n$, the eigenvalues of $\mat R_n$ lie in $[1,\bar{\mu}]$, and $\mat R_n$ vanishes on the orthogonal complement. In an orthonormal basis of this fixed-dimensional range, the covariate has uniformly bounded fourth moments by Condition~\ref{cond:model}(a). Independence across rows therefore gives
\[
 \E\|\mat S-\mat R_n\|_F^2
 =\frac1n\E\|\boldsymbol{X}_1\boldsymbol{X}_1^\top-\mat R_n\|_F^2=O(n^{-1}),
 \qquad
 \E\|\mat X^\top\boldsymbol{\varepsilon}/n\|^2
 =\frac{\sigma^2\operatorname{tr}\mat R_n}{n}=O(n^{-1}).
\]
The rows of $\mat X$ lie in the range of $\mat P_n$, so $\mat S(\mat I_p-\mat P_n)=\boldsymbol{0}$ and $\widehat{\boldsymbol{\beta}}_t=(\mat I_p-e^{-t\mat S})\mat P_n\boldsymbol{\beta}_*+g_t(\mat S)\mat X^\top\boldsymbol{\varepsilon}/n$. Equation~\eqref{eq:matrix-function-stability} and $\|g_t(\mat S)\|_{\op}\le T$ therefore give
\[
 \Upsilon_n:=\sup_{t\le T}\|\widehat{\boldsymbol{\beta}}_t-(\mat I_p-e^{-t\mat R_n})\mat P_n\boldsymbol{\beta}_*\|
 \le BT\|\mat S-\mat R_n\|_{\op}
       +T\|\mat X^\top\boldsymbol{\varepsilon}/n\|
 =O_p(n^{-1/2}).
\]
Let $\mu_{j,n}\in[1,\bar{\mu}]$ and $\theta_{j,n}$ be the eigenvalues of $\mat R_n$ and the coordinates of $\mat P_n\boldsymbol{\beta}_*$ in an orthonormal eigenbasis of its range. Define the deterministic population-flow risk
\[
 q_n(t)=\sum_{j=1}^r\mu_{j,n}\theta_{j,n}^2e^{-2t\mu_{j,n}}.
\]
The population-flow coefficient error $(\mat I_p-e^{-t\mat R_n})\mat P_n\boldsymbol{\beta}_*-\boldsymbol{\beta}_*$ has Euclidean norm at most $B$ and excess risk $q_n(t)$. Hence \eqref{eq:excess-risk-difference} and $\|\mat R_n\|_{\op}\le\bar{\mu}$ give $\sup_{t\le T}|\calE_n(t)-q_n(t)|\le\bar{\mu}\Upsilon_n(2B+\Upsilon_n)=O_p(n^{-1/2})$. Since $q_n$ is decreasing, $\inf_{t\le T}\calE_n(t)=q_n(T)+o_p(1)$. Choose the fixed weight
\[
 \alpha=\min\left\{\frac{M-1}{2},\frac{e^{-\bar{\mu} T}}{1-e^{-\bar{\mu} T}}\right\}>0,
 \qquad \nu=(1+\alpha)\delta_T-\alpha\delta_0.
\]
The measure has mass one and $\|\nu\|_{\TV}=1+2\alpha\le M$, so $\nu\in\mathcal V_{T,M}$. The checkpoint at zero is $\widehat{\boldsymbol{\beta}}_0=\boldsymbol{0}$. The same population-flow approximation therefore yields
\[
 \calE_n(\nu)=\calE_n((1+\alpha)\widehat{\boldsymbol{\beta}}_T)
 =\sum_{j=1}^r\mu_{j,n}\theta_{j,n}^2
    \{a_{j,n}-\alpha(1-a_{j,n})\}^2+o_p(1),
 \qquad a_{j,n}=e^{-T\mu_{j,n}}.
\]
For every $j$, $e^{-\bar{\mu} T}\le a_{j,n}\le e^{-T}$. Since $x\mapsto x/(1-x)$ is increasing on $(0,1)$, the choice of $\alpha$ gives $0<\alpha(1-a_{j,n})\le a_{j,n}$. Thus
\begin{align*}
 a_{j,n}^2-\{a_{j,n}-\alpha(1-a_{j,n})\}^2
 &=\alpha(1-a_{j,n})\{2a_{j,n}-\alpha(1-a_{j,n})\}\\
 &\ge\alpha(1-e^{-T})e^{-\bar{\mu} T}.
\end{align*}
Using $\mu_{j,n}\ge1$ and $\sum_j\theta_{j,n}^2=\|\mat P_n\boldsymbol{\beta}_*\|^2\to b^2$, we obtain
\[
 \inf_{t\le T}\calE_n(t)-\calE_n(\nu)
 \ge\alpha(1-e^{-T})e^{-\bar{\mu} T}\|\mat P_n\boldsymbol{\beta}_*\|^2+o_p(1).
\]
Since $\mathcal L_n^{\rm path}\le\calE_n(\nu)$, \eqref{eq:checkpoint-separation} follows for every fixed
\[
 0<c<\alpha(1-e^{-T})e^{-\bar{\mu} T}b^2.
\]
This bound is uniform over the allowed nonzero means and does not require them to converge.
Proposition~\ref{prop:measure-grid} approximates the atom at zero on the estimator's positive checkpoint grids.

\emph{Case (b): use the full-rank spectral comparison.}
Proposition~\ref{prop:strict} and its proof give, for the fixed $\nu_6$ in \eqref{eq:cap},
\[
 \inf_{t\le6}\calE_n(t)-\calE_n(\nu_6)
 \pto\inf_{t\le6}\calE(t)-\calE(\nu_6)>3/800000.
\]
Since $\nu_6\in\mathcal V_{6,M}$, the inequality $\mathcal L_n^{\rm path}\le\calE_n(\nu_6)$ proves \eqref{eq:checkpoint-separation} for every fixed $0<c<3/800000$.

\emph{Case (c): improve the limiting risk by moving toward a second checkpoint.}
The uniform convergence of $K_n$ implies
\[
 \inf_{t\le T}\calE_n(t)\pto\min_{t\le T}K(t,t)=K(a,a).
\]
For a fixed $\alpha\in[(1-M)/2,(1+M)/2]$, the measure $\nu=(1-\alpha)\delta_a+\alpha\delta_b$ belongs to $\mathcal V_{T,M}$ and
\begin{align*}
 \calE_n(\nu)\pto{}&K(a,a)+2\alpha\{K(a,b)-K(a,a)\}\\
 &+\alpha^2\{K(a,a)+K(b,b)-2K(a,b)\}.
\end{align*}
This is the same quadratic expansion used in the proof of Proposition~\ref{prop:twomodel}; see \eqref{eq:gain}. If $M>1$, zero is an interior feasible weight, and $K(a,b)\ne K(a,a)$ permits a fixed sufficiently small $\alpha$ of the opposite sign to $K(a,b)-K(a,a)$. If $M=1$, the feasible interval is $[0,1]$, and $K(a,b)<K(a,a)$ permits a fixed sufficiently small positive $\alpha$. In either case the displayed limit is strictly below $K(a,a)$. The inequality $\mathcal L_n^{\rm path}\le\calE_n(\nu)$ proves \eqref{eq:checkpoint-separation} for any positive $c$ smaller than the resulting fixed difference.

\emph{Final step: transfer the oracle gap to AWARE.}
Under the stated assumptions, \eqref{eq:path-error-decomposition} gives $\calE_n(\widehat{\boldsymbol{\beta}}_{\rm syn})-\mathcal L_n^{\rm path}=o_p(1)$ without Condition~\ref{cond:continuum}(b). On the intersection of
\[
 \left\{\inf_{t\le T}\calE_n(t)-\mathcal L_n^{\rm path}\ge c\right\}
 \quad\text{and}\quad
 \left\{\calE_n(\widehat{\boldsymbol{\beta}}_{\rm syn})-\mathcal L_n^{\rm path}<c/2\right\},
\]
the difference $\inf_{t\le T}\calE_n(t)-\calE_n(\widehat{\boldsymbol{\beta}}_{\rm syn})$ is greater than $c/2$. Both events have probability tending to one, proving \eqref{eq:checkpoint-dominance}. This event compares AWARE with all checkpoints simultaneously, so it includes every measurable selection rule.
\end{proof}

\subsection{A Quantitative Margin in the Full-Rank Case}\label{supp:strict-transfer}
In case (b) of Theorem~\ref{thm:checkpoint-dominance}, the proof also gives an explicit margin for AWARE itself. Assume Conditions~\ref{cond:model}, \ref{cond:dictionary}(a), \ref{cond:computation}(a)--(b), and \ref{cond:continuum}(a) in the model of Proposition~\ref{prop:strict}, with $T=6$. Since $\mathcal L_n^{\rm path}\le\calE_n(\nu_6)$,
\[
 \inf_{t\le6}\calE_n(t)-\calE_n(\widehat{\boldsymbol{\beta}}_{\rm syn})
 \ge\inf_{t\le6}\calE_n(t)-\calE_n(\nu_6)
      -\{\calE_n(\widehat{\boldsymbol{\beta}}_{\rm syn})-\mathcal L_n^{\rm path}\}.
\]
By Proposition~\ref{prop:strict} and its proof, the first difference on the right converges in probability to $\inf_{t\le6}\calE(t)-\calE(\nu_6)>3/800000$. By \eqref{eq:path-error-decomposition}, the term in braces is $o_p(1)$. Hence, for every fixed $0<c<3/800000$, the probability that the risk of AWARE is smaller than that of every checkpoint in $[0,6]$ by at least $c$ tends to one.

\subsection{Proof of Proposition~\ref{prop:ridge-comparison}}\label{supp:ridge-comparison}

\begin{proof}
\emph{Part (i).} Denote the distinct positive sample eigenvalues by $\widehat{\mu}_{(1)},\ldots,\widehat{\mu}_{(q)}$. Append $\widehat{\mu}_{(0)}=0$ and put $\widehat z_j=e^{-\Delta\widehat{\mu}_{(j)}}$. For each $\lambda>0$, solve
\[
 \sum_{k=1}^{q+1}w_k(\lambda)\widehat z_j^k
 =\frac{\lambda}{\widehat{\mu}_{(j)}+\lambda},
 \qquad 0\le j\le q.
\]
The row $j=0$ ensures that the weights sum to one. Dividing each row by $\widehat z_j$ gives a Vandermonde matrix at distinct nodes, so the solution is unique. The original matrix depends only on the sample eigenvalues and $\Delta$, and the right-hand side is bounded uniformly in $\lambda$. Hence $M_{\rm ridge}=\sup_{\lambda>0}\|\boldsymbol w(\lambda)\|_1<\infty$.

At each positive sample eigenvalue $\widehat{\mu}_{(j)}$, the ensemble multiplies the minimum-norm least-squares coefficient by
\[
 \sum_{k=1}^{q+1}w_k(\lambda)h_{k\Delta}(\widehat{\mu}_{(j)})
 =1-\frac{\lambda}{\widehat{\mu}_{(j)}+\lambda}
 =\frac{\widehat{\mu}_{(j)}}{\widehat{\mu}_{(j)}+\lambda}.
\]
This is the ridge multiplier. Both fits have zero projection onto the null space of $\mat S$, so the estimators agree for every $\boldsymbol Y$. Taking the infimum over $\lambda>0$ gives the oracle inequality.

\emph{Part (ii).} We construct a feasible ensemble and compare its risk with the infima over all ridge penalties and all stopping times. Write $\boldsymbol{\Lambda}=\boldsymbol{\Lambda}_n$ and $\boldsymbol{\Psi}=\boldsymbol{\Psi}_n$. In the population eigenbasis, $\mat X=(\mat A,\sqrt\eta\,\mat B)$, where the independent Gaussian blocks $\mat A$ and $\mat B$ have row covariances $\boldsymbol{\Lambda}$ and $\boldsymbol{\Psi}$, respectively. Write the risk of a fit $(\boldsymbol a^\top,\boldsymbol h^\top)^\top$ as
\[
 R(\boldsymbol a,\boldsymbol h)
 =\|\boldsymbol a-\boldsymbol{\beta}_{1n}\|_{\boldsymbol{\Lambda}}^2
  +\eta\|\boldsymbol h-\boldsymbol{\beta}_{2n}\|_{\boldsymbol{\Psi}}^2,
 \qquad V=\eta\|\boldsymbol{\beta}_{2n}\|_{\boldsymbol{\Psi}}^2.
\]
Below, $c,C>0$ may change from line to line and are independent of $n$ and $\eta$.

\emph{Design bounds.} Put
\[
 \mat F=\mat A^\top\mat A/n,\quad
 \mat N=\mat B^\top\mat B/n,\quad
 \boldsymbol u=\mat A^\top\boldsymbol\varepsilon/n,\quad
 \mat W=(\mat G,\boldsymbol v)=\mat B^\top(\mat A,\boldsymbol\varepsilon)/n.
\]
For each fixed $0<\eta<1$, consider the event on which
\[
 \begin{gathered}
 \|\mat N\|_{\op}\le C,\qquad c\mat I_{r+1}\preceq\mat W^\top\mat W\preceq C\mat I_{r+1},
 \qquad \|\boldsymbol Y\|\le C\sqrt n,\\
 \|\mat F-\boldsymbol{\Lambda}\|_{\op}+\|\boldsymbol u\|
 +\|\mat G^\top\boldsymbol{\beta}_{2n}\|+\|\mat W^\top\boldsymbol{\Psi}\boldsymbol{\beta}_{2n}\|\le\eta .
 \end{gathered}
\]
To verify that this event has probability tending to one, put $\mat X_0=(\mat A,\boldsymbol\varepsilon)$. Since $r=o(n)$, the Gaussian singular value bounds \citep[Theorem~4.6.1]{vershynin2018} applied after whitening give $\|\mat X_0^\top\mat X_0/n-\diag(\boldsymbol{\Lambda},\sigma^2)\|_{\op}\pto0$ and $\|\mat B\|_{\op}\le C\sqrt n$ with probability tending to one. These imply the bounds on $\mat F$, $\boldsymbol u$, $\mat N$ and $\boldsymbol Y$. Conditional on $\mat X_0$, $\mat W$ has the law of $\boldsymbol{\Psi}^{1/2}\mat Z_0(\mat X_0^\top\mat X_0)^{1/2}/n$ for a $(p-r)\times(r+1)$ standard Gaussian matrix $\mat Z_0$. The same singular value bounds give the claim for $\mat W^\top\mat W$ since $(p-r)/n\to\gamma>0$ and $(r+1)/(p-r)\to0$. Finally, for $\boldsymbol f=\boldsymbol{\beta}_{2n}$ or $\boldsymbol{\Psi}\boldsymbol{\beta}_{2n}$,
\[
 \E\|\mat W^\top\boldsymbol f\|^2
 =(\boldsymbol f^\top\boldsymbol{\Psi}\boldsymbol f)
   (\operatorname{tr}\boldsymbol{\Lambda}+\sigma^2)/n=o(1).
\]
We work on this event for the rest of the proof.

\emph{Single checkpoints.} The two blocks of the gradient flow satisfy
\[
 \begin{aligned}
 \dot{\boldsymbol a}_t&=\mat F(\boldsymbol{\beta}_{1n}-\boldsymbol a_t)
  +\sqrt\eta\,\mat G^\top(\boldsymbol{\beta}_{2n}-\boldsymbol h_t)+\boldsymbol u,\\
 \dot{\boldsymbol h}_t&=\sqrt\eta\{\mat G(\boldsymbol{\beta}_{1n}-\boldsymbol a_t)+\boldsymbol v\}
  +\eta\mat N(\boldsymbol{\beta}_{2n}-\boldsymbol h_t).
 \end{aligned}
\]
Both blocks are uniformly bounded by \eqref{eq:full-path-bounds}. Integrating the second equation gives $\boldsymbol h_t=O(\sqrt\eta)$, so the first reduces to $\dot{\boldsymbol a}_t=\boldsymbol{\Lambda}(\boldsymbol{\beta}_{1n}-\boldsymbol a_t)+O(\eta)$. Solving from zero and substituting back gives, uniformly on $[0,T]$,
\[
 \boldsymbol a_t=(\mat I_r-e^{-t\boldsymbol{\Lambda}})\boldsymbol{\beta}_{1n}+O(\eta),
 \qquad
 \boldsymbol h_t=\sqrt\eta\,\mat W\boldsymbol q_t+O(\eta),
 \qquad
 \boldsymbol q_t=\begin{pmatrix}g_t(\boldsymbol{\Lambda})\boldsymbol{\beta}_{1n}\\ t\end{pmatrix}.
\]
Since $\|e^{-t\boldsymbol{\Lambda}}\boldsymbol{\beta}_{1n}\|\ge e^{-T\max_j\mu_j}\|\boldsymbol{\beta}_{1n}\|$ and $\liminf_n\|\boldsymbol{\beta}_{1n}\|>0$, we have $\inf_{0\le t\le T}\calE_n(t)\ge c$ for all sufficiently small $\eta$.

\emph{A feasible ensemble.} With the population nodes $z_j=e^{-\mu_j T/K}$ in the proposition, take the coefficients of
\[
 P(z)=\sum_{k=1}^K w_k z^k
     =z^{K-d}\prod_{j=1}^d\frac{z-z_j}{1-z_j}.
\]
The condition $K\ge d+1$ ensures $P(0)=0$. Also, $P(1)=1$ and the nonzero coefficients alternate in sign, so
$\|\boldsymbol w\|_1=|P(-1)|=\prod_{j=1}^d\frac{1+z_j}{1-z_j}\le M$.
Since $P(e^{-T\mu_j/K})=0$ for every leading eigenvalue $\mu_j$, the first block satisfies
\[
 \boldsymbol a-\boldsymbol{\beta}_{1n}
 =-P(e^{-(T/K)\boldsymbol{\Lambda}})\boldsymbol{\beta}_{1n}+O(\eta)=O(\eta).
\]
For the second block, $\boldsymbol h=\sqrt\eta\,\mat W\boldsymbol q+O(\eta)$ with $\boldsymbol q=\sum_k w_k\boldsymbol q_{t_k}$ bounded. Thus $\|\boldsymbol h\|=O(\sqrt\eta)$ and $\boldsymbol{\beta}_{2n}^\top\boldsymbol{\Psi}\boldsymbol h=O(\eta)$ by the design bounds. Expanding the risk gives $\mathcal L_n^{\rm or}\le\calE_n(\boldsymbol w)\le V+C\eta^2$.

To verify exact recovery, expand $P(1+x)$ using the definition of the recovery moments. This gives
\[
 \sum_{j=1}^K M_j(\boldsymbol w)x^{j-1}
 =\frac{P(1+x)}{1+x}
 =(1+x)^{K-d-1}\prod_{j=1}^d\left(1+\frac{x}{1-z_j}\right).
\]
All coefficients are positive, so Theorem~\ref{thm:forward}(ii) applies.

\emph{Positivity of the oracle risk.} The expansion of $\boldsymbol h$ holds uniformly for all feasible weights, with $\boldsymbol q=\sum_k w_k\boldsymbol q_{t_k}$. For the first $r$ coordinates $\boldsymbol q_{\rm lead}$ of $\boldsymbol q$, we have $\boldsymbol a=\boldsymbol{\Lambda}\boldsymbol q_{\rm lead}+O(\eta)$. If $\|\boldsymbol a-\boldsymbol{\beta}_{1n}\|\le\|\boldsymbol{\beta}_{1n}\|/2$, then $\|\boldsymbol q\|\ge c$ and
\[
 (\mat W\boldsymbol q)^\top\boldsymbol{\Psi}(\boldsymbol h-\boldsymbol{\beta}_{2n})
 =\sqrt\eta\,\|\mat W\boldsymbol q\|_{\boldsymbol{\Psi}}^2+O(\eta)\ge c\sqrt\eta .
\]
Cauchy--Schwarz gives $\eta\|\boldsymbol h-\boldsymbol{\beta}_{2n}\|_{\boldsymbol{\Psi}}^2\ge c\eta^2$. Otherwise the first block gives a positive constant lower bound. Thus $\mathcal L_n^{\rm or}\ge c\eta^2$.

\emph{Ridge regression.} For penalty $\lambda>0$ write $\boldsymbol\delta=\boldsymbol a-\boldsymbol{\beta}_{1n}$. The normal equations are
\[
 \begin{aligned}
 \lambda\boldsymbol a&=\boldsymbol u-\mat F\boldsymbol\delta
                    +\sqrt\eta\,\mat G^\top(\boldsymbol{\beta}_{2n}-\boldsymbol h),\\
 \lambda\boldsymbol h&=\sqrt\eta(\boldsymbol v-\mat G\boldsymbol\delta)
                    +\eta\mat N(\boldsymbol{\beta}_{2n}-\boldsymbol h).
 \end{aligned}
\]
At $\lambda=\sqrt\eta$, the formula $\boldsymbol h=\sqrt\eta\,\mat B^\top(\mat H+\lambda\mat I_n)^{-1}\boldsymbol Y/n$ gives $\|\boldsymbol h\|\le C$. Solving the first equation for $\boldsymbol\delta$ gives $\|\boldsymbol\delta\|\le C\sqrt\eta$ since $\mat F+\lambda\mat I_r$ is uniformly invertible. Hence the risk is at most $C_0\eta$ for a fixed $C_0$.

It therefore suffices to bound the risk from below for penalties with $R(\boldsymbol a,\boldsymbol h)\le C_0\eta$. Uniformly over these penalties, $\|\boldsymbol\delta\|\le C\sqrt\eta$, $\|\boldsymbol a\|\ge c$ and $\|\boldsymbol h\|\le C$. The first equation yields $\lambda\le C\sqrt\eta$. The second gives $\lambda\boldsymbol h=\sqrt\eta\,\boldsymbol v+O(\eta)$, hence $\lambda\ge c\sqrt\eta$ since $\|\boldsymbol v\|\ge c$. Thus $\boldsymbol h=(\sqrt\eta/\lambda)\boldsymbol v+O(\sqrt\eta)$, so $\|\boldsymbol h\|_{\boldsymbol{\Psi}}\ge c$ and $|\boldsymbol{\beta}_{2n}^\top\boldsymbol{\Psi}\boldsymbol h|\le C\sqrt\eta$. Expanding the second term of $R$ gives $\mathcal L_n^{\rm ridge}\ge V+c\eta$ for sufficiently small $\eta$.

\emph{Oracle comparison.} Combining these inequalities, for every sufficiently small fixed $\eta>0$ we obtain
\[
 \mathcal L_n^{\rm or}\le V+C\eta^2
 < V+c\eta\le\mathcal L_n^{\rm ridge}
 \le C_0\eta<\inf_{0\le t\le T}\calE_n(t).
\]
The event on which this holds has probability tending to one, as claimed.
\end{proof}

\section{Proof of the Quantitative Cross-Risk Bounds}\label{app:kernel}
Lemma~\ref{thm:kernel} controls two errors: the difference between the leave-one-out criterion and the realized cross-risk, and the fluctuation of that cross-risk around its noise-averaged value. We prove the bounds under Condition~\ref{cond:model} and the fixed horizon of Condition~\ref{cond:dictionary}(a). For the first error, deleting observations controls the dependence between residuals. For the second, conditioning on the design reduces the problem to linear and quadratic forms in the noise. Continuity then extends both bounds from finitely many times to the whole interval. Condition~\ref{cond:dictionary}(b) is needed only for the sharper finite-dictionary bounds.

The proof proceeds through these two bounds:
\[
 \|\widehat K_n(s,t)-\sigma^2-K_n(s,t)\|_{L^2}=O(n^{-1/4}),\qquad
 \|K_n(s,t)-K_n^\circ(s,t)\|_{L^2}=O(n^{-1/2}),
\]
for deterministic $s,t$, where $K_n^\circ(s,t)=\E_\varepsilon[K_n(s,t)\mid\mat X]$. In each case, taking a maximum over a time mesh and controlling variation between its nodes gives the uniform rate stated in the lemma.

The symbols $C_q,C_T,C_{q,T}$ and $C_{K_\varepsilon}$ denote finite constants that may change from line to line. They may depend on $T,C,B,\sigma^2,\gamma,K_Z,K_\varepsilon$ and the indicated moment order, but not on $n$ or deleted indices. Write $\widehat{\boldsymbol{\beta}}_t^{(-\mathcal I)}$ for a fit omitting a set $\mathcal I$ of at most two observations, always with denominator $n$. Set $\mat S_{-\mathcal I}=n^{-1}\sum_{i\notin\mathcal I}\boldsymbol{X}_i\boldsymbol{X}_i^\top$.

\subsection{Moment Bounds and Deletion Stability}
We establish uniform moment bounds and control the change in the flow when one observation is deleted.

\paragraph{Moment bounds for the design and responses.}
Recall $L_n=\|\mat H\|_{\op}$ and $V_n=\|\boldsymbol{Y}\|^2/n$. Put $\mat Z_0=\mat Z-\boldsymbol{1}\boldsymbol{m}_{Z,n}^\top$. Its rows are independent, centered, and isotropic under Condition~\ref{cond:model}(a). Jensen's inequality and the triangle inequality for the $\psi_2$ norm give
\[
 \|\boldsymbol{u}^\top(\boldsymbol{Z}_i-\boldsymbol{m}_{Z,n})\|_{\psi_2}
 \le2K_Z\|\boldsymbol{u}\|.
\]
Apply the sub-Gaussian row bound \citep[Theorem~4.6.1]{vershynin2018} to $\mat Z_0$, and use $\|\boldsymbol{1}\boldsymbol{m}_{Z,n}^\top\|_{\op}=\sqrt n\|\boldsymbol{m}_{Z,n}\|$. For a constant $C_Z$ depending only on $K_Z$,
\begin{equation}\label{eq:subgaussian-matrix-tail}
 \Pr\{\|\mat Z\|_{\op}>\sqrt n(1+\|\boldsymbol{m}_{Z,n}\|)+C_Z(\sqrt p+u)\}\le2e^{-u^2},
 \qquad u\ge0.
\end{equation}
The bound $\|\boldsymbol{m}_{Z,n}\|\le K_Z\sqrt{\log2}$ and Condition~\ref{cond:model}(b) give $L_n\le C\|\mat Z\|_{\op}^2/n$ and bounded $p/n$, so integration of this tail yields $\sup_n\E L_n^q<\infty$ for every fixed $q$. Also,
\[
 \|Y_i\|_{\psi_2}\le K_Z\sqrt{\boldsymbol{\beta}_*^\top\mat C_n\boldsymbol{\beta}_*}
                      +K_\varepsilon\sigma
 \le K_Z\sqrt C B+K_\varepsilon\sigma.
\]
The sub-Gaussian moment bound \citep[Proposition~2.5.2]{vershynin2018} and Jensen's inequality therefore give
\[
 \E V_n^q\le\frac1n\sum_i\E|Y_i|^{2q}\le C_q,\qquad q\ge1.
\]
These moment bounds also control the omitted-observation residuals. If $\boldsymbol{V}$ is independent of observation $i$, then for every fixed $q\ge2$,
\begin{align}\label{eq:conditional-subgaussian-moments}
 \E[|\boldsymbol{X}_i^\top\boldsymbol{V}|^q\mid\boldsymbol{V}]
 &\le C_qK_Z^q(\boldsymbol{V}^\top\mat C_n\boldsymbol{V})^{q/2},\nonumber\\
 \E[|\varepsilon_i+\boldsymbol{X}_i^\top\boldsymbol{V}|^q\mid\boldsymbol{V}]
 &\le C_q\{(K_\varepsilon\sigma)^q
              +K_Z^q(\boldsymbol{V}^\top\mat C_n\boldsymbol{V})^{q/2}\}.
\end{align}
Furthermore, $\E\|\boldsymbol{X}_i\|^q\le C_qp^{q/2}$: use $\|\boldsymbol{X}_i\|\le\sqrt C\|\boldsymbol{Z}_i\|$, the coordinate moment bounds, and
$(\sum_jZ_{ij}^2)^{q/2}\le p^{q/2-1}\sum_j|Z_{ij}|^q$.
The coordinatewise moment inequality applies to dependent coordinates as allowed in Condition~\ref{cond:model}(a).

\paragraph{Path bounds for full and deleted samples.}
The spectral flow representation in \citet{ali}, applied to each deleted design, gives the following bounds because $\mu g_t(\mu)^2\le t$ for $\mu\ge0$ and $\mu e^{-2t\mu}\le\|\mat S\|_{\op}$ for $\mu$ in the deleted-sample spectrum:
\begin{equation}\label{eq:pathbounds}
 \sup_{t\le T}\|\widehat{\boldsymbol{\beta}}_t^{(-\mathcal I)}\|^2\le TV_n,
 \quad\sup_{t\le T}\|\dot{\widehat{\boldsymbol{\beta}}}_t^{(-\mathcal I)}\|^2\le L_nV_n.
\end{equation}
\paragraph{Effect of one additional deletion.}
Keeping denominator $n$ in both fits means that their differential equations differ by exactly one observation's gradient. This is the source of the factor $1/n$ below.
For $i\notin\mathcal I$, $|\mathcal I|\le1$, let
$\boldsymbol{D}_{i,\mathcal I}(t)=\widehat{\boldsymbol{\beta}}_t^{(-\mathcal I)}-\widehat{\boldsymbol{\beta}}_t^{(-(\mathcal I\cup\{i\}))}$.
Subtracting the flow equations yields
\begin{equation}\label{eq:duhamel}
 \boldsymbol{D}_{i,\mathcal I}(t)=\frac1n\int_0^t e^{-(t-u)\mat S_{-\mathcal I}}\boldsymbol{X}_i
 \bigl(Y_i-\boldsymbol{X}_i^\top\widehat{\boldsymbol{\beta}}_u^{(-(\mathcal I\cup\{i\}))}\bigr)du.
\end{equation}
The exponential is a contraction. For fixed $q\ge2$, H\"older's inequality bounds the expected $q$th power of $\sup_{t\le T}\|\boldsymbol{D}_{i,\mathcal I}(t)\|$ by
\[
 \frac{T^{q-1}}{n^q}\int_0^T\E\left[\|\boldsymbol{X}_i\|^q
 \left|Y_i-\boldsymbol{X}_i^\top\widehat{\boldsymbol{\beta}}_u^{(-(\mathcal I\cup\{i\}))}\right|^q\right]du.
\]
Condition~\ref{cond:model}(a) makes the fit in this residual independent of row $i$ and its noise. Apply Cauchy--Schwarz conditional on that fit, using the $2q$th-moment row-norm bound and \eqref{eq:conditional-subgaussian-moments}; the integrand is bounded by
$C_qp^{q/2}\E[1+\|\boldsymbol{\beta}_*-\widehat{\boldsymbol{\beta}}_u^{(-(\mathcal I\cup\{i\}))}\|^q]$.
Thus \eqref{eq:pathbounds} proves
\begin{equation}\label{eq:stability}
 \E\sup_{t\le T}\|\boldsymbol{D}_{i,\mathcal I}(t)\|^q\le C_{q,T}n^{-q/2}.
\end{equation}
The factor $1/n$ in the deleted gradient, the bound $\|\boldsymbol{X}_i\|=O_{L^q}(\sqrt p)$ for each fixed $q\ge2$, and the bounded moments of the held-out residual give the rate $O(n^{-1/2})$. Equation~\eqref{eq:stability} applies both when passing from the full fit to a one-deletion fit and when passing from a one-deletion fit to a two-deletion fit.

\subsection{Pointwise Consistency Using Two Deleted Observations}
We use two deleted observations to control dependence between residual cross-products and prove pointwise criterion consistency.

Let $\boldsymbol{B}_t^{(-\mathcal I)}=\boldsymbol{\beta}_*-\widehat{\boldsymbol{\beta}}_t^{(-\mathcal I)}$ and
$K_n^{(-\mathcal I)}(s,t)=(\boldsymbol{B}_s^{(-\mathcal I)})^\top\mat R_n\boldsymbol{B}_t^{(-\mathcal I)}$.
Fix deterministic $s,t$ throughout this subsection and set
\[
 \Xi_i=e_i(s)e_i(t)-\sigma^2-K_n^{(-i)}(s,t).
\]
The decomposition \eqref{eq:risk-estimator-decomposition} separates the target error into
\[
 \widehat K_n(s,t)-\sigma^2-K_n(s,t)
 =\frac1n\sum_i\Xi_i
  +\frac1n\sum_i\{K_n^{(-i)}(s,t)-K_n(s,t)\}.
\]
We first control the average of the centered terms, which are dependent because their training samples overlap. We then use stability for the second average.

\paragraph{Step 1: center each term and bound its second moment.}
Conditional on data excluding $i$, the deleted fit is fixed and the omitted row is independent of it. The row second moment is $\E\boldsymbol{X}_i\boldsymbol{X}_i^\top=\mat R_n$. Its independent error has mean zero and variance $\sigma^2$, so $\E[\varepsilon_i\boldsymbol{X}_i]=\boldsymbol{0}$ and $\E[\Xi_i\mid\mathcal D_{-i}]=0$, without centering the covariates. Equation~\eqref{eq:conditional-subgaussian-moments} with $q=4$, together with \eqref{eq:pathbounds}, gives $\E\Xi_i^2\le C_T$.

\paragraph{Step 2: obtain independent reference terms by deleting both observations.}
For $i\ne j$, define
\[
 e_i^{(-j)}(u)=Y_i-\boldsymbol{X}_i^\top\widehat{\boldsymbol{\beta}}_u^{(-\{i,j\})},\qquad
 \Xi_i^{(-j)}=e_i^{(-j)}(s)e_i^{(-j)}(t)-\sigma^2-K_n^{(-\{i,j\})}(s,t).
\]
Conditional on data excluding both observations, the fits are fixed. Then $\Xi_i^{(-j)}$ depends only on observation $i$, and $\Xi_j^{(-i)}$ on observation $j$. The terms are independent and centered, with zero expected product. To compare them with the original terms, write the residual difference as
\[
 e_i(u)-e_i^{(-j)}(u)=-\boldsymbol{X}_i^\top
 (\widehat{\boldsymbol{\beta}}_u^{(-i)}-\widehat{\boldsymbol{\beta}}_u^{(-\{i,j\})}).
\]
The coefficient difference $\boldsymbol{D}=\widehat{\boldsymbol{\beta}}_u^{(-i)}-\widehat{\boldsymbol{\beta}}_u^{(-\{i,j\})}$ is independent of row $i$. By \eqref{eq:conditional-subgaussian-moments} and \eqref{eq:stability},
\[
 \E|e_i(u)-e_i^{(-j)}(u)|^4
 \le C_4K_Z^4\E(\boldsymbol{D}^\top\mat R_n\boldsymbol{D})^2
 \le C_4K_Z^4C^2\E\|\boldsymbol{D}\|^4=O(n^{-2}).
\]
To bound the product difference, put $\delta_i(u)=e_i(u)-e_i^{(-j)}(u)$. Then
\[
 e_i(s)e_i(t)-e_i^{(-j)}(s)e_i^{(-j)}(t)
 =\delta_i(s)e_i(t)+e_i^{(-j)}(s)\delta_i(t).
\]
Residual fourth moments are bounded by \eqref{eq:conditional-subgaussian-moments}, while the preceding inequality gives $\|\delta_i(u)\|_{L^4}=O(n^{-1/2})$. Consequently,
\begin{align*}
 \|\Xi_i-\Xi_i^{(-j)}\|_{L^2}
 &\le\|\delta_i(s)\|_{L^4}\|e_i(t)\|_{L^4}
     +\|e_i^{(-j)}(s)\|_{L^4}\|\delta_i(t)\|_{L^4}\\
 &\quad+\|K_n^{(-i)}(s,t)-K_n^{(-\{i,j\})}(s,t)\|_{L^2}.
\end{align*}
For the last term, keep the deletion indices explicit. The identity
\begin{align*}
 &K_n^{(-i)}(s,t)-K_n^{(-\{i,j\})}(s,t)\\
 &\quad=(\boldsymbol{B}_s^{(-i)}-\boldsymbol{B}_s^{(-\{i,j\})})^\top\mat R_n\boldsymbol{B}_t^{(-i)}\\
 &\qquad\quad+(\boldsymbol{B}_s^{(-\{i,j\})})^\top\mat R_n
          (\boldsymbol{B}_t^{(-i)}-\boldsymbol{B}_t^{(-\{i,j\})})
\end{align*}
and the fourth-moment stability bound give another $O(n^{-1/2})$ term. Combining the residual-product and cross-risk bounds gives
\[
 \|\Xi_i-\Xi_i^{(-j)}\|_{L^2}\le C_Tn^{-1/2}.
\]

\paragraph{Step 3: control the covariance and average over observations.}
Subtract the zero-mean product of the two reference terms. This gives the exact identity
\begin{align*}
 \E(\Xi_i\Xi_j)
 &=\E\{(\Xi_i-\Xi_i^{(-j)})\Xi_j\}
   +\E\{\Xi_i^{(-j)}(\Xi_j-\Xi_j^{(-i)})\},\\
 |\E(\Xi_i\Xi_j)|
 &\le\|\Xi_i-\Xi_i^{(-j)}\|_{L^2}\|\Xi_j\|_{L^2}
    +\|\Xi_i^{(-j)}\|_{L^2}\|\Xi_j-\Xi_j^{(-i)}\|_{L^2}.
\end{align*}
The reference terms also have bounded second moments, by Step 1 applied to the twice-deleted fits. The right-hand side is therefore $O(n^{-1/2})$, uniformly in $i\ne j$. The diagonal and off-diagonal contributions to the second moment of the average satisfy
\[
 \E\left|\frac1n\sum_i\Xi_i\right|^2
 =\frac1{n^2}\sum_i\E\Xi_i^2
     +\frac1{n^2}\sum_{i\ne j}\E(\Xi_i\Xi_j)
 \le C_T(n^{-1}+n^{-1/2}).
\]
\paragraph{Step 4: replace deleted-fit cross-risk by full-fit cross-risk.}
The fourth-moment version of \eqref{eq:stability}, the bounded fourth moments of the coefficient paths, and H\"older's inequality also give
\[
 \left\|\sup_{s,t\le T}|K_n^{(-i)}(s,t)-K_n(s,t)|\right\|_{L^2}
 \le C_Tn^{-1/2}.
\]
Applying Minkowski's inequality to decomposition \eqref{eq:risk-estimator-decomposition} now proves, uniformly over deterministic $s,t\in[0,T]$,
\begin{equation}\label{eq:point-rate}
 \|\widehat K_n(s,t)-\sigma^2-K_n(s,t)\|_{L^2}\le C_T n^{-1/4}.
\end{equation}
The $n^{-1/4}$ rate comes from taking the square root of the $O(n^{-1/2})$ second-moment bound in Step 3. The $O(n^{-1/2})$ deletion error in Step 4 is smaller. For a deterministic dictionary, the square of the maximum over its $K^2$ entries is at most the sum of their squares, giving
\[
 \|\Gamma_{n,K}\|_{L^2}\le C_T K n^{-1/4}.
\]

\subsection{A Uniform Rate in Both Times}
We control the error between neighboring time points and balance that error against the maximum over a deterministic mesh. This produces a bound that does not depend on how many checkpoints are later selected.

\paragraph{Step 1: control variation between nearby time points.}
Together with the residual envelope $\Psi_n$ of Proposition~\ref{prop:residual-accuracy}, consider the residual-derivative energy $\Phi_n$:
\[
 \Psi_n=\frac1n\sum_i\sup_{u\le T}|e_i(u)|^2,\qquad
 \Phi_n=\frac1n\sum_i\int_0^T|\dot e_i(u)|^2du.
\]
Conditional on the sample excluding $i$, apply \eqref{eq:conditional-subgaussian-moments} to $\dot e_i(u)=-\boldsymbol{X}_i^\top\dot{\widehat{\boldsymbol{\beta}}}_u^{(-i)}$. For each fixed $q\ge1$, Jensen's inequality, followed by this conditional moment bound and \eqref{eq:pathbounds}, gives
\begin{align*}
 \E\Phi_n^q
 &\le\frac{T^{q-1}}n\sum_{i=1}^n\int_0^T\E|\dot e_i(u)|^{2q}\,du\\
 &\le\frac{C_{q,T}}n\sum_{i=1}^n\int_0^T
       \E\|\dot{\widehat{\boldsymbol{\beta}}}_u^{(-i)}\|^{2q}\,du
 \le C_{q,T}\E[(L_nV_n)^q]\le C_{q,T}.
\end{align*}
The conditional bound uses independence of $\boldsymbol{X}_i$ and the deleted sample; the full-data envelope in \eqref{eq:pathbounds} is applied after taking expectation over that sample. Since $e_i(0)=Y_i$, calculus gives
\begin{equation}\label{eq:residualbounds}
 \Psi_n\le2V_n+2T\Phi_n.
\end{equation}
Thus $\Psi_n$ has bounded fixed moments too. For $|s-s'|,|t-t'|\le h$, Cauchy--Schwarz over time and observations gives
\[
 |\widehat K_n(s,t)-\widehat K_n(s',t')|\le2\sqrt{h\Psi_n\Phi_n}.
\]
The true kernel satisfies
\[
 |K_n(s,t)-K_n(s',t')|\le2C(B+\sqrt{TV_n})\sqrt{L_nV_n}\,h.
\]
The random coefficients in these two continuity bounds have bounded second moments.

\paragraph{Step 2: balance the mesh error and the error between nodes.}
Choose a deterministic regular time mesh with spacing at most $h$ and $O(h^{-1})$ nodes. There are $O(h^{-2})$ pairs of nodes, so the maximum-versus-sum bound multiplies the pointwise $L^2$ rate by $O(h^{-1})$. Every pair $(s,t)$ lies within distance $h$ in each coordinate of a mesh pair. Applying the two continuity bounds to bridge that distance gives
\[
 \|\Gamma_n\|_{L^2}\le C_T\{h^{-1}n^{-1/4}+h^{1/2}+h\}.
\]
The first term is the error on the mesh, the second is the residual-kernel variation, and the third is the true-kernel variation. Balancing $h^{-1}n^{-1/4}$ with $h^{1/2}$ gives $h\asymp n^{-1/6}$ and
\[
 \|\Gamma_n\|_{L^2}=O(n^{-1/12}).
\]
Since $\Gamma_{n,K}\le\Gamma_n$, the two bounds give the claimed rate
\[
 a_{n,K}=\min\{K n^{-1/4},n^{-1/12}\}.
\]
The exponent $1/12$ reflects the H\"older-$1/2$ bound on the residual-kernel variation and the union bound over mesh pairs; it is not claimed to be sharp. Theorem~\ref{thm:checkpoint-dominance} uses only $\Gamma_n\pto0$, and Theorem~\ref{thm:relative} uses the rate only through Condition~\ref{cond:continuum}(b), which holds with $r_n=1$ whenever the path-oracle risk stays bounded away from zero.

\subsection{Concentration Around the Noise-Averaged Risk}
We bound fluctuations of the realized cross-risk kernel around its conditional average over training noise.

\paragraph{Step 1: condition on the design and separate the noise terms.}
For analysis only, write
\[
 \boldsymbol{A}_t=e^{-t\mat S}\boldsymbol{\beta}_*,\qquad
 \mat J_t=g_t(\mat S)\mat X^\top/n,\qquad
 \boldsymbol{B}_t=\boldsymbol{A}_t-\mat J_t\boldsymbol{\varepsilon}.
\]
Here $\mat J_t\in\R^{p\times n}$, $\|\boldsymbol{A}_t\|\le B$,
$\|\mat J_t\|_{\op}^2\le T/n$, and $\|\mat J_t\|_F^2\le T$; the last two inequalities follow from $\mu g_t(\mu)^2\le T$ and $\operatorname{rank}(\mat J_t)\le n$.
Define $K_n^\circ(s,t):=\E_\varepsilon[K_n(s,t)\mid\mat X]$. The conditional expectation of the kernel is
\begin{equation}\label{eq:noise-kernel}
 K_n^\circ(s,t)=\boldsymbol{A}_s^\top\mat R_n\boldsymbol{A}_t
     +\sigma^2\operatorname{tr}(\mat J_s^\top\mat R_n\mat J_t).
\end{equation}
On a dictionary satisfying Condition~\ref{cond:dictionary}(b), it generates $\mat A_n^\circ$.

The formula \eqref{eq:noise-kernel} uses only $\E_\varepsilon[\boldsymbol{\varepsilon}\mid\mat X]=\boldsymbol{0}$ and $\E_\varepsilon[\boldsymbol{\varepsilon}\boldsymbol{\varepsilon}^\top\mid\mat X]=\sigma^2\mat I_n$. Conditional on $\mat X$, the centered kernel is a linear term plus a centered quadratic form:
\begin{align*}
 K_n(s,t)-K_n^\circ(s,t)
 &=-\boldsymbol{\varepsilon}^\top(\mat J_t^\top\mat R_n\boldsymbol{A}_s
                         +\mat J_s^\top\mat R_n\boldsymbol{A}_t)\\
 &\quad+\boldsymbol{\varepsilon}^\top\mat J_s^\top\mat R_n\mat J_t\boldsymbol{\varepsilon}
       -\sigma^2\operatorname{tr}(\mat J_s^\top\mat R_n\mat J_t).
\end{align*}
Let
\[
 \boldsymbol{A}_{s,t}=\mat J_t^\top\mat R_n\boldsymbol{A}_s+\mat J_s^\top\mat R_n\boldsymbol{A}_t,
 \qquad
 \mat D_{s,t}=\tfrac12(\mat J_s^\top\mat R_n\mat J_t+\mat J_t^\top\mat R_n\mat J_s).
\]
\paragraph{Step 2: bound the conditional second moment at fixed times.}
The norm bounds above imply
$\|\boldsymbol{A}_{s,t}\|^2\le4C^2B^2T/n$ and
$\|\mat D_{s,t}\|_F^2\le C^2T^2/n$.
The symmetrization defining $\mat D_{s,t}$ does not change the quadratic form or its trace. Thus the centered kernel is
\[
 -\boldsymbol{A}_{s,t}^{\top}\boldsymbol{\varepsilon}
 +\boldsymbol{\varepsilon}^{\top}\mat D_{s,t}\boldsymbol{\varepsilon}
 -\sigma^2\operatorname{tr}\mat D_{s,t}.
\]
Write $A_{s,t;i}=[\boldsymbol{A}_{s,t}]_i$ and $D_{s,t;ii}=[\mat D_{s,t}]_{ii}$. Let $m_{\varepsilon,3}=\E\varepsilon_i^3$ and $m_{\varepsilon,4}=\E\varepsilon_i^4$; these moments may depend on $n$. Expanding the square, using independence across errors, and retaining the linear--quadratic covariance gives
\begin{align}\label{eq:nongaussian-kernel-variance}
 &\E_\varepsilon[\{K_n(s,t)-K_n^\circ(s,t)\}^2\mid\mat X]\nonumber\\
 &\quad=\sigma^2\|\boldsymbol{A}_{s,t}\|^2+2\sigma^4\|\mat D_{s,t}\|_F^2\nonumber\\
 &\qquad+(m_{\varepsilon,4}-3\sigma^4)\sum_i D_{s,t;ii}^2
       -2m_{\varepsilon,3}\sum_i A_{s,t;i}D_{s,t;ii}.
\end{align}
Indeed, the variance of the quadratic term is
$2\sigma^4\|\mat D_{s,t}\|_F^2+(m_{\varepsilon,4}-3\sigma^4)\sum_iD_{s,t;ii}^2$,
and its covariance with $\boldsymbol{A}_{s,t}^\top\boldsymbol{\varepsilon}$ is
$m_{\varepsilon,3}\sum_i A_{s,t;i}D_{s,t;ii}$. The minus sign in the linear term explains the last term of \eqref{eq:nongaussian-kernel-variance}. It records the contribution of asymmetric error distributions through $m_{\varepsilon,3}$.

Condition~\ref{cond:model}(a) implies $|m_{\varepsilon,3}|\le C_{K_\varepsilon}\sigma^3$ and $m_{\varepsilon,4}\le C_{K_\varepsilon}\sigma^4$. Since
\[
 \sum_iD_{s,t;ii}^2\le\|\mat D_{s,t}\|_F^2,\qquad
 \left|\sum_i A_{s,t;i}D_{s,t;ii}\right|
       \le\|\boldsymbol{A}_{s,t}\|\|\mat D_{s,t}\|_F,
\]
Cauchy--Schwarz and $2ab\le a^2+b^2$ bound \eqref{eq:nongaussian-kernel-variance} by
\[
 C_{K_\varepsilon}\{\sigma^2\|\boldsymbol{A}_{s,t}\|^2
                       +\sigma^4\|\mat D_{s,t}\|_F^2\}
 \le \frac{C_T}{n}.
\]
The Hanson--Wright inequality \citep[Theorem~1.1]{rudelson2013} gives the same order for the centered quadratic term under independent sub-Gaussian errors; the explicit expansion also records the linear--quadratic covariance.
Thus
\[
 \sup_{s,t\le T}\|K_n(s,t)-K_n^\circ(s,t)\|_{L^2}\le C_Tn^{-1/2}.
\]
For the $K^2$ deterministic dictionary pairs in Condition~\ref{cond:dictionary}(b), the pointwise bound gives an $L^2$ bound $C_T K n^{-1/2}$ for their maximum. Step 3 extends the bound to the full interval.

\paragraph{Step 3: extend the noise bound to all times.}
The continuity bound for $|K_n(s,t)-K_n(s',t')|$ in the preceding subsection has coefficient $2C(B+\sqrt{TV_n})\sqrt{L_nV_n}$ with bounded $L^2$ norm. Taking conditional expectations given $\mat X$ and applying Jensen's inequality gives the same property for $K_n^\circ$. A deterministic regular mesh with $O(h^{-1})$ nodes and spacing at most $h$ consequently gives
\[
 \left\|\sup_{s,t\le T}|K_n(s,t)-K_n^\circ(s,t)|\right\|_{L^2}
 \le C_T\{h^{-1}n^{-1/2}+h\}.
\]
Here both kernels have a Lipschitz continuity bound, so the between-node error is $O(h)$ rather than $O(h^{1/2})$. Balancing the two terms gives $h\asymp n^{-1/4}$ and a uniform rate $O(n^{-1/4})$. Combining it with the finite-dictionary rate $O(K n^{-1/2})$ gives $b_{n,K}=\min\{K n^{-1/2},n^{-1/4}\}$. Together with the bounds for $\Gamma_n$ and $\Gamma_{n,K}$, this proves Lemma~\ref{thm:kernel}.

\section{Accuracy of the Rank-One Residual Computation}\label{app:residual-accuracy}
The computed residuals determine the matrix $\check{\mat A}_n$ used to select AWARE's weights. We first show how residual errors propagate to this matrix, proving Proposition~\ref{prop:residual-accuracy}. We then bound those errors in terms of the rank-one spectral calculation in Section~\ref{sec:rank-one}. These bounds give sufficient conditions for the computational accuracy required by the oracle results.

\subsection{From Residual Errors to the Criterion}
We first prove a deterministic product bound and then use residual moments to obtain the stated stochastic rate. The argument is uniform over the time interval, so it also covers data-selected checkpoint times.

Write $\delta_i(t)=\check e_i(t)-e_i(t)$. Expanding a product gives
\[
 \check e_i(s)\check e_i(t)-e_i(s)e_i(t)
 =e_i(s)\delta_i(t)+\delta_i(s)e_i(t)+\delta_i(s)\delta_i(t).
\]
For example, one of the two mixed terms satisfies
\[
 \sup_{s,t\le T}\frac1n\sum_i|e_i(s)\delta_i(t)|
 \le\left\{\frac1n\sum_i\sup_{s\le T}|e_i(s)|^2\right\}^{1/2}
     \left\{\frac1n\sum_i\sup_{t\le T}|\delta_i(t)|^2\right\}^{1/2}
 =\sqrt{\Psi_n}D_n^{\rm e}.
\]
The other mixed term has the same bound, and the last product is bounded by $(D_n^{\rm e})^2$. Averaging the expansion and applying these three bounds proves \eqref{eq:residual-gram-bound}.

For the stochastic conclusion, \eqref{eq:residualbounds} shows that $\Psi_n$ has bounded fixed moments under Condition~\ref{cond:model}. H\"older's inequality therefore gives
\[
 \left\|2\sqrt{\Psi_n}D_n^{\rm e}+(D_n^{\rm e})^2\right\|_{L^2}
 \le2\|\Psi_n\|_{L^2}^{1/2}\|D_n^{\rm e}\|_{L^4}
       +\|D_n^{\rm e}\|_{L^4}^2
 =O(\eta_n+\eta_n^2).
\]
This proves Proposition~\ref{prop:residual-accuracy}. It also implies the required bound on any finite dictionary, including one chosen after observing the data.

\subsection{Accuracy of Secular Evaluation}
We give sufficient error bounds for the scalar spectral representation and an invariant perturbation bound that remains useful near repeated eigenvalues.

\paragraph{Roots and scalar coefficients.}
Use the exact deflation in Step~4 of Section~\ref{supp:rank-one}. Let $\check{\mu}_{-i,k}\ge0$ and $\check A_{ik}^{\rm loo}$ denote the computed counterparts of $\widehat{\mu}_{-i,k}$ and $A_{ik}^{\rm loo}$ in \eqref{eq:rank-one-residual}, with $R_i$ terms after deflation. Let $\mathsf E_i^{\rm eval}$ bound the remaining scalar evaluation and summation error uniformly over $t\le T$. Since
\[
 |g_t(\mu)|\le T,\qquad |\partial_\mu g_t(\mu)|\le T^2/2,\qquad \mu\ge0,\quad t\le T,
\]
split each error term as
\begin{align*}
 \check A_{ik}^{\rm loo}g_t(\check{\mu}_{-i,k})-A_{ik}^{\rm loo}g_t(\widehat{\mu}_{-i,k})
 &=(\check A_{ik}^{\rm loo}-A_{ik}^{\rm loo})g_t(\check{\mu}_{-i,k})\\
 &\quad+A_{ik}^{\rm loo}\{g_t(\check{\mu}_{-i,k})-g_t(\widehat{\mu}_{-i,k})\}.
\end{align*}
The first term is controlled by the coefficient error and the second by the root error. Summing over $k$ and adding the scalar evaluation error gives
\begin{equation}\label{eq:secular-residual-error}
 \begin{split}
 \sup_{t\le T}|\check e_i(t)-e_i(t)|
 &\le T\sum_k|\check A_{ik}^{\rm loo}-A_{ik}^{\rm loo}|+\mathsf E_i^{\rm eval}\\
 &\quad+\frac{T^2}{2}\max_k|\check{\mu}_{-i,k}-\widehat{\mu}_{-i,k}|
                         \sum_k|A_{ik}^{\rm loo}|.
 \end{split}
\end{equation}
The inequalities follow from $g_t(\mu)=\int_0^t e^{-u\mu}\,du$. They include zero roots. If $R_i=0$, the spectral sums and the root-error term are defined to be zero; the residual is then $Y_i$. The root and coefficient errors are measured relative to the exact data, so they include errors propagated from the shared decomposition and coordinate projections.

\paragraph{A bound independent of eigenvalue gaps.}
In a common reduced coordinate system, let $\check{\mat J}_i\succeq0$, $\check{\boldsymbol{V}}_i$, and $\check{\boldsymbol{C}}_i$ describe a perturbed spectral calculation. An exactly deflated calculation can be lifted back to the full reduced space; numerical deflation is then included in the perturbations. Equation~\eqref{eq:matrix-function-stability} bounds the matrix-function error without requiring eigenvalue gaps.
To compare the two scalar projections, change the vector $\boldsymbol{V}_i$, the matrix argument, and then the vector $\boldsymbol{C}_i$:
\begin{align*}
 &\check{\boldsymbol{V}}_i^\top g_t(\check{\mat J}_i)\check{\boldsymbol{C}}_i
        -\boldsymbol{V}_i^\top g_t(\mat J_i)\boldsymbol{C}_i\\
 &\quad=(\check{\boldsymbol{V}}_i-\boldsymbol{V}_i)^\top g_t(\mat J_i)\boldsymbol{C}_i\\
 &\qquad+\check{\boldsymbol{V}}_i^\top\{g_t(\check{\mat J}_i)-g_t(\mat J_i)\}\boldsymbol{C}_i\\
 &\qquad+\check{\boldsymbol{V}}_i^\top g_t(\check{\mat J}_i)(\check{\boldsymbol{C}}_i-\boldsymbol{C}_i).
\end{align*}
Use $\|g_t(\mat J_i)\|_{\op},\|g_t(\check{\mat J}_i)\|_{\op}\le T$ for the first and third terms, and the matrix perturbation bound for the middle term. If $\mathsf E_i^{\rm eval}$ also bounds the remaining evaluation error relative to this perturbed calculation, this proves
\begin{equation}\label{eq:rank-one-backward-bound}
 \begin{split}
 \sup_{t\le T}|\check e_i(t)-e_i(t)|
 \le\mathsf E_i^{\rm eval}+\sqrt n\bigg\{&T\|\check{\boldsymbol{V}}_i-\boldsymbol{V}_i\|\|\boldsymbol{C}_i\|\\
 &+\frac{T^2}{2}\|\check{\boldsymbol{V}}_i\|\|\boldsymbol{C}_i\|
                         \|\check{\mat J}_i-\mat J_i\|_{\op}\\
 &+T\|\check{\boldsymbol{V}}_i\|
                         \|\check{\boldsymbol{C}}_i-\boldsymbol{C}_i\|\bigg\}.
 \end{split}
\end{equation}
The bound covers spectral perturbations, including numerical deflation, provided the perturbed matrix is positive semidefinite \citep{gueisenstat1994}. If the root-mean-square over observations of either \eqref{eq:secular-residual-error} or \eqref{eq:rank-one-backward-bound} has $L^4$ norm $O(\eta_n)$, Proposition~\ref{prop:residual-accuracy} gives the corresponding criterion error.

\section{Additional Numerical Results and Checks}\label{supp:simulation-extension}
Tables~\ref{tab:original-fullrank}--\ref{tab:lowrank-numerics} give the simulation risks, paired differences, and OLS tail summaries for Section~\ref{sec:numerics}. All summaries include every repetition.

\subsection{Simulation Design and Oracle Comparisons}\label{supp:simulation-protocol}
Within each repetition, all methods use the same sample, and AWARE and checkpoint selection use the same positive grid $t_k=kT/K$, $k=1,\ldots,K$. Unless specified otherwise below, the predictors and noise are Gaussian, and the signal and noise variances are one. The low-rank study uses noise variance $0.7$. The two full-rank studies also include settings with noise variance $1/4$ or $4$, and a setting with Rademacher entries of $\mat Z$ and $\boldsymbol\varepsilon$ at $p=n$.

\begin{center}
{\linespread{1.15}\selectfont\footnotesize\setlength{\tabcolsep}{3pt}
\begin{tabular}{@{}p{0.2\linewidth}p{0.21\linewidth}p{0.26\linewidth}p{0.13\linewidth}p{0.13\linewidth}@{}}
\toprule
\raggedright Study & \raggedright $(n,p)$ & \raggedright Covariance and signal & \raggedright Repetitions & \raggedright $(T,K,M)$\tabularnewline
\midrule
\raggedright Low rank (Section~\ref{sec:simulation-lowrank}) & \raggedright $n\in\{32,128,512,2048\}$, $p=2n$ & \raggedright rank-two design \eqref{eq:lowrank-simulation-design} & \raggedright 400 per $n$ & \raggedright $(2\log2,16,3)$\tabularnewline
\raggedright Full rank (Section~\ref{sec:simulation-fullrank}) & \raggedright $n=640$, $p/n\in\{1/2,1,2\}$ & \raggedright eigenvalues 0.1 and 1.9 with weak, balanced, or strong signal; or $\mat I_p$ with balanced signal & \raggedright 200 per setting & \raggedright $(6,24,3)$\tabularnewline
\raggedright Sample size (Section~\ref{sec:simulation-sensitivity}) & \raggedright $n=p\in\{80,160,320,640\}$ & \raggedright eigenvalues 0.1 and 1.9; weak signal & \raggedright 200 per $n$ & \raggedright $(6,24,3)$\tabularnewline
\raggedright Tuning (Section~\ref{sec:simulation-sensitivity}) & \raggedright $n=p=640$ & \raggedright eigenvalues 0.1 and 1.9; weak or balanced signal & \raggedright 100 per signal & \raggedright $T=6$; $K$ or $M$ varied\tabularnewline
\raggedright Initial (Table~\ref{tab:original-fullrank}) & \raggedright $n=160$, $p/n\in\{1/2,1,2\}$ & \raggedright $\mat I_p$ with balanced signal; or eigenvalues 0.2 and 1.8 with weak, balanced, or strong signal & \raggedright 200 per setting & \raggedright $(6,24,3)$\tabularnewline
\bottomrule
\end{tabular}}
\end{center}
\paragraph{Low-rank design.}
Let $\mat V_n$ contain the two orthonormal loadings in \eqref{eq:lowrank-simulation-design}, $\boldsymbol b=(0.8,0.6)^\top$, and $\mat F$ be the $n\times 2$ matrix of independent standard Gaussian factors. Then $\mat X=\mat F\mat V_n^\top$ and $\boldsymbol Y=\mat F\boldsymbol b+\boldsymbol\varepsilon$, where $\boldsymbol\varepsilon\sim N(\boldsymbol 0,0.7\mat I_n)$ is independent of $\mat F$. If $\widehat{\boldsymbol b}_t$ is the gradient-flow fit in factor coordinates, the ambient fit is $\mat V_n\widehat{\boldsymbol b}_t$, also after deleting an observation. The same relation holds for minimum-norm OLS. Both representations therefore give the same predictions and leave-one-out residuals, and orthonormality gives the excess risk $\|\widehat{\boldsymbol b}-\boldsymbol b\|^2$ for a fit with factor coefficients $\widehat{\boldsymbol b}$.

\paragraph{Full-rank designs.}
The initial $n=160$ comparison in Table~\ref{tab:original-fullrank} motivated the $n=640$ study. The settings of the latter were fixed before drawing its samples. The two-block covariance has eigenvalues 0.2 and 1.8 in the initial study and 0.1 and 1.9 in the subsequent study, each with equal multiplicities.

\begin{table}[htbp]
\centering\small\setlength{\tabcolsep}{4pt}
\caption{Initial full-rank comparison at $n=160$. Entries are mean excess risks (SEs) over 200 repetitions per setting. Unless indicated, $p=n$ and $\sigma^2=1$.}\label{tab:original-fullrank}
\begin{tabular}{lcccc}
\toprule
Setting & OLS & Selection & AWARE & Oracle average \\
\midrule
Isotropic, $p/n=1/2$ & $0.988$ ($0.0162$) & 0.439 (0.005) & 0.438 (0.005) & 0.397 (0.004) \\
Isotropic, $p/n=1$ & $7.95\times 10^{5}$ ($7.63\times 10^{5}$) & 0.660 (0.006) & 0.669 (0.005) & 0.615 (0.004) \\
Isotropic, $p/n=2$ & $1.51$ ($0.0126$) & 0.812 (0.005) & 0.827 (0.004) & 0.776 (0.003) \\
Two-block, balanced & $3.68\times 10^{4}$ ($2.21\times 10^{4}$) & 0.527 (0.006) & 0.533 (0.005) & 0.481 (0.004) \\
Two-block, weak & $6.88\times 10^{3}$ ($2.39\times 10^{3}$) & 1.034 (0.005) & 0.884 (0.004) & 0.849 (0.003) \\
Two-block, strong & $2.02\times 10^{4}$ ($7.06\times 10^{3}$) & 0.447 (0.005) & 0.457 (0.005) & 0.412 (0.004) \\
Isotropic, $\sigma^2=1/4$ & $4.70\times 10^{3}$ ($2.22\times 10^{3}$) & 0.415 (0.004) & 0.408 (0.004) & 0.385 (0.003) \\
Isotropic, $\sigma^2=4$ & $1.32\times 10^{6}$ ($1.24\times 10^{6}$) & 0.868 (0.008) & 0.949 (0.009) & 0.814 (0.004) \\
Isotropic, Rademacher & $4.41\times 10^{4}$ ($2.40\times 10^{4}$) & 0.661 (0.006) & 0.668 (0.005) & 0.615 (0.004) \\
\bottomrule
\end{tabular}

\end{table}

\paragraph{Oracle benchmarks and paired standard errors.}
The oracle average minimizes $\calE_n(\boldsymbol w)$ over $\mathcal W_{K,M}$ using the known $\mat C_n$ and $\boldsymbol\beta_*$. Table~\ref{tab:simulation-paired} also reports the oracle checkpoint risk $\min_{1\le k\le24}\calE_n(t_k)$. Checkpoint selection minimizes the mean squared leave-one-out residual on the same grid. In five weak-direction settings, the two checkpoints have the same mean risk to the precision shown in Tables~\ref{tab:fullrank-numerics} and~\ref{tab:simulation-paired}. In each of these settings that risk exceeds one, the risk of the zero predictor at $t=0$. Standard errors for method differences use the paired risks within each repetition.

\begin{table}[htbp]
\centering\small\setlength{\tabcolsep}{4pt}
\caption{Additional full-rank comparisons: means (SEs), over 200 paired repetitions. The last two columns subtract the risk of checkpoint selection and OLS, respectively, from the risk of AWARE.}\label{tab:simulation-paired}
\begin{tabular}{lccc}
\toprule
Setting & Oracle checkpoint & AWARE minus selection & AWARE minus OLS \\
\midrule
Weak, $p/n=1/2$ & 0.9618 (0.0039) & -0.3024 (0.0027) & $-0.321$ ($0.00799$) \\
Weak, $p/n=1$ & 1.0749 (0.0006) & -0.1521 (0.0012) & $-2.92\times10^{4}$ ($1.07\times10^{4}$) \\
Weak, $p/n=2$ & 1.1619 (0.0008) & -0.1196 (0.0010) & $-3.45$ ($0.0197$) \\
Balanced signal & 0.4697 (0.0022) & -0.0040 (0.0009) & $-1.29\times10^{5}$ ($7.70\times10^{4}$) \\
Strong signal & 0.4201 (0.0021) & -0.0054 (0.0008) & $-3.48\times10^{5}$ ($1.76\times10^{5}$) \\
Weak, $\sigma^2=1/4$ & 1.0296 (0.0004) & -0.1732 (0.0014) & $-1.31\times10^{4}$ ($6.37\times10^{3}$) \\
Weak, $\sigma^2=4$ & 1.2581 (0.0019) & -0.2372 (0.0020) & $-2.37\times10^{7}$ ($2.36\times10^{7}$) \\
Weak, Rademacher & 1.0759 (0.0006) & -0.1496 (0.0011) & $-8.90\times10^{5}$ ($8.25\times10^{5}$) \\
Isotropic control & 0.6264 (0.0020) & -0.0010 (0.0008) & $-9.30\times10^{4}$ ($5.95\times10^{4}$) \\
\bottomrule
\end{tabular}

\end{table}

Supplementary Table~\ref{tab:figure-fullrank} gives the full-rank sample-size results displayed in Figure~\ref{fig:simulation-comparisons}(b,c). The final column reports the risk of AWARE minus that of checkpoint selection, with its paired SE. The $n=640$ row exactly reuses the weak-direction row of Table~\ref{tab:fullrank-numerics}.

\begin{table}[htbp]
\centering\footnotesize\setlength{\tabcolsep}{4pt}
\caption{Full-rank weak-direction comparison for Figure~\ref{fig:simulation-comparisons}(b,c): mean $\calE_n$ (SE) over 200 repetitions per sample size. The final column gives the risk of AWARE minus that of checkpoint selection, with a paired SE.}\label{tab:figure-fullrank}\label{tab:sample-size-numerics}
\begin{tabular}{rccccc}
\toprule
$n=p$ & OLS & Selection & AWARE & Oracle average & \shortstack{AWARE minus\\selection} \\
\midrule
80 & $5.33\times10^{3}$ ($2.66\times10^{3}$) & 1.0905 (0.0081) & 0.9853 (0.0071) & 0.9045 (0.0034) & -0.1052 (0.0074) \\
160 & $2.04\times10^{4}$ ($1.40\times10^{4}$) & 1.0803 (0.0061) & 0.9542 (0.0043) & 0.9110 (0.0024) & -0.1261 (0.0054) \\
320 & $3.45\times10^{4}$ ($1.19\times10^{4}$) & 1.0754 (0.0010) & 0.9352 (0.0025) & 0.9149 (0.0014) & -0.1402 (0.0024) \\
640 & $2.92\times10^{4}$ ($1.07\times10^{4}$) & 1.0749 (0.0006) & 0.9227 (0.0013) & 0.9129 (0.0011) & -0.1521 (0.0012) \\
\bottomrule
\end{tabular}

\end{table}

\paragraph{OLS risk at $p=n$.}
Small singular values of the design matrix can produce extreme risks for minimum-norm OLS. Tables~\ref{tab:ols-tail} and~\ref{tab:original-ols-tail} show how strongly these extremes affect the means. For example, in the initial isotropic setting with $p=n$ and unit noise variance, the median OLS risk was 339, the mean was $7.95\times10^5$, and the largest of the 200 risks was $1.53\times10^8$.

\begin{table}[htbp]
\centering\small\setlength{\tabcolsep}{4pt}
\caption{Distribution of OLS excess risk in the full-rank experiments: empirical median, 95th percentile, and maximum over the same 200 repetitions as Table~\ref{tab:fullrank-numerics}. All repetitions are retained.}\label{tab:ols-tail}
\begin{tabular}{lccc}
\toprule
Setting & Median & 95th percentile & Maximum \\
\midrule
Weak, $p/n=1/2$ & $0.993$ & $1.21$ & $1.35$ \\
Weak, $p/n=1$ & $1.47\times10^{3}$ & $6.14\times10^{4}$ & $1.61\times10^{6}$ \\
Weak, $p/n=2$ & $4.47$ & $4.99$ & $5.18$ \\
Balanced signal & $1.81\times10^{3}$ & $7.41\times10^{4}$ & $1.44\times10^{7}$ \\
Strong signal & $1.42\times10^{3}$ & $1.43\times10^{5}$ & $2.72\times10^{7}$ \\
Weak, $\sigma^2=1/4$ & $348$ & $4.96\times10^{4}$ & $1.24\times10^{6}$ \\
Weak, $\sigma^2=4$ & $6.22\times10^{3}$ & $5.88\times10^{5}$ & $4.72\times10^{9}$ \\
Weak, Rademacher & $1.38\times10^{3}$ & $5.48\times10^{4}$ & $1.65\times10^{8}$ \\
Isotropic control & $1.70\times10^{3}$ & $9.97\times10^{4}$ & $1.13\times10^{7}$ \\
\bottomrule
\end{tabular}

\end{table}

\begin{table}[htbp]
\centering\small\setlength{\tabcolsep}{4pt}
\caption{OLS tail summaries for the original $n=160$ experiments in Table~\ref{tab:original-fullrank}: empirical median, 95th percentile, and maximum over 200 repetitions.}\label{tab:original-ols-tail}
\begin{tabular}{lccc}
\toprule
Setting & Median & 95th percentile & Maximum \\
\midrule
Isotropic, $p/n=1/2$ & $0.948$ & $1.37$ & $1.98$ \\
Isotropic, $p/n=1$ & $339$ & $7.84\times 10^{4}$ & $1.53\times 10^{8}$ \\
Isotropic, $p/n=2$ & $1.52$ & $1.80$ & $2.17$ \\
Two-block, balanced & $345$ & $7.17\times 10^{4}$ & $4.25\times 10^{6}$ \\
Two-block, weak & $385$ & $2.60\times 10^{4}$ & $4.30\times 10^{5}$ \\
Two-block, strong & $373$ & $5.29\times 10^{4}$ & $1.13\times 10^{6}$ \\
Isotropic, $\sigma^2=1/4$ & $82.4$ & $2.21\times 10^{4}$ & $4.26\times 10^{5}$ \\
Isotropic, $\sigma^2=4$ & $1.82\times 10^{3}$ & $1.39\times 10^{5}$ & $2.47\times 10^{8}$ \\
Isotropic, Rademacher & $306$ & $3.94\times 10^{4}$ & $4.49\times 10^{6}$ \\
\bottomrule
\end{tabular}

\end{table}

\subsection{Sensitivity to the Averaging Class}\label{supp:simulation-class}
Table~\ref{tab:simulation-sensitivity} gives the risks plotted in Figure~\ref{fig:tuning-sensitivity}. For each signal we use the first 100 of the 200 repetitions in Table~\ref{tab:fullrank-numerics} throughout, varying $K\in\{6,12,24,48\}$ at $M=3$ and $M\in\{1,1.5,2,3,5\}$ at $K=24$. At fixed $K$, changing $M$ affects only the ensemble. For both signals the mean $\|\widetilde{\boldsymbol w}\|_1$ equals its upper bound $M$ to three decimal places at every setting. Increasing $M$ from 1 to 5 reduces the mean AWARE risk from 1.0771 to 0.8734 for the weak-direction signal and raises it from 0.4678 to 0.4740 for the balanced signal.

\begin{table}[htbp]
\centering\small\setlength{\tabcolsep}{5pt}
\caption{Sensitivity to $K$ and $M$ under the covariance of Section~\ref{sec:simulation-fullrank}: mean excess risk (SE) over 100 paired repetitions per signal at $n=p=640$. Both signals have population variance one; the covariance eigenvalues are 0.1 and 1.9 in equal proportions. Checkpoint selection and AWARE use the same positive time grid in every row.}\label{tab:simulation-sensitivity}
\begin{tabular}{lrrcccc}
\toprule
Signal & $K$ & $M$ & OLS & Selection & AWARE & Mean $\|\widetilde{\boldsymbol w}\|_1$ \\
\midrule
Weak & 24 & 1 & $3.94\times10^{4}$ ($1.97\times10^{4}$) & 1.0751 (0.0009) & 1.0771 (0.0011) & 1.000 \\
Weak & 24 & 1.5 & $3.94\times10^{4}$ ($1.97\times10^{4}$) & 1.0751 (0.0009) & 1.0312 (0.0010) & 1.500 \\
Weak & 24 & 2 & $3.94\times10^{4}$ ($1.97\times10^{4}$) & 1.0751 (0.0009) & 0.9885 (0.0011) & 2.000 \\
Weak & 24 & 3 & $3.94\times10^{4}$ ($1.97\times10^{4}$) & 1.0751 (0.0009) & 0.9237 (0.0014) & 3.000 \\
Weak & 24 & 5 & $3.94\times10^{4}$ ($1.97\times10^{4}$) & 1.0751 (0.0009) & 0.8734 (0.0021) & 5.000 \\
Weak & 6 & 3 & $3.94\times10^{4}$ ($1.97\times10^{4}$) & 1.4356 (0.0042) & 1.2996 (0.0031) & 3.000 \\
Weak & 12 & 3 & $3.94\times10^{4}$ ($1.97\times10^{4}$) & 1.2125 (0.0022) & 1.0465 (0.0015) & 3.000 \\
Weak & 48 & 3 & $3.94\times10^{4}$ ($1.97\times10^{4}$) & 1.0167 (0.0003) & 0.8872 (0.0016) & 3.000 \\
Balanced & 24 & 1 & $1.85\times10^{4}$ ($9.37\times10^{3}$) & 0.4759 (0.0036) & 0.4678 (0.0034) & 1.000 \\
Balanced & 24 & 1.5 & $1.85\times10^{4}$ ($9.37\times10^{3}$) & 0.4759 (0.0036) & 0.4696 (0.0034) & 1.500 \\
Balanced & 24 & 2 & $1.85\times10^{4}$ ($9.37\times10^{3}$) & 0.4759 (0.0036) & 0.4708 (0.0034) & 2.000 \\
Balanced & 24 & 3 & $1.85\times10^{4}$ ($9.37\times10^{3}$) & 0.4759 (0.0036) & 0.4722 (0.0034) & 3.000 \\
Balanced & 24 & 5 & $1.85\times10^{4}$ ($9.37\times10^{3}$) & 0.4759 (0.0036) & 0.4740 (0.0035) & 5.000 \\
Balanced & 6 & 3 & $1.85\times10^{4}$ ($9.37\times10^{3}$) & 0.4950 (0.0037) & 0.4821 (0.0036) & 3.000 \\
Balanced & 12 & 3 & $1.85\times10^{4}$ ($9.37\times10^{3}$) & 0.4803 (0.0034) & 0.4718 (0.0035) & 3.000 \\
Balanced & 48 & 3 & $1.85\times10^{4}$ ($9.37\times10^{3}$) & 0.4739 (0.0035) & 0.4727 (0.0034) & 3.000 \\
\bottomrule
\end{tabular}

\end{table}

\FloatBarrier
\subsection{Accuracy of the Leave-One-Out Residuals}\label{supp:simulation-accuracy}
We compared the rank-one residual formula \eqref{eq:rank-one-residual} with direct leave-one-out refits on an isotropic sample with $n=p=160$. Across all 160 deletions and 24 checkpoints, the largest absolute difference between residuals was $3.2\times10^{-14}$. The largest absolute difference between entries of the corresponding residual cross-product matrices was $4.6\times10^{-15}$.

\subsection{Low-Rank Prediction Risks}\label{supp:simulation-values}
Table~\ref{tab:lowrank-numerics} gives the mean excess risks and SEs underlying the low-rank comparison in Figure~\ref{fig:simulation-comparisons}(a).

\begin{table}[htbp]
\centering\small
\caption{Low-rank prediction: Selection denotes checkpoint selection; entries are mean $\calE_n$ (SE) over 400 repetitions. AWARE and the oracle averages use $M=3$.}\label{tab:lowrank-numerics}
\begin{tabular}{rcccc}
\toprule
$n$ & OLS & Selection & AWARE & Oracle average \\
\midrule
32 & $0.0457$ ($0.00253$) & 0.10809 (0.00406) & 0.05415 (0.00288) & 0.02627 (0.00215) \\
128 & $0.0110$ ($0.000498$) & 0.07873 (0.00194) & 0.01238 (0.00056) & 0.00594 (0.00042) \\
512 & $0.00251$ ($0.000114$) & 0.06629 (0.00083) & 0.00278 (0.00013) & 0.00142 (0.00010) \\
2048 & $0.000689$ ($3.65\times 10^{-5}$) & 0.06373 (0.00044) & 0.00076 (0.00004) & 0.00040 (0.00003) \\
\bottomrule
\end{tabular}

\end{table}

\FloatBarrier
\section{Prediction of Cell Proportions in ADNI}\label{supp:real-data}
Tables~\ref{tab:adni} and~\ref{tab:adni-cd4t} give the held-out prediction errors for the B-cell and CD4 T-cell analyses in Section~\ref{sec:real-data}.

\subsection{Data and Cross-Validation Folds}\label{supp:real-data-protocol}
The same 611 participants had complete measurements for both analyses. The B-cell panel contained 401 methylation predictors and the CD4 T-cell panel contained 348. Both proportions were strictly between zero and one for every participant. We modeled their natural log-odds, kept the predictors on their original scales, and fitted an unpenalized intercept using training-set means.

In each of 20 repetitions, we randomly divided the participants into five folds of 122 or 123. Each outcome, method, and grid used the same folds, so comparisons are paired. Tables~\ref{tab:adni} and~\ref{tab:adni-cd4t} report each combination of $K\in\{5,10,20,50\}$ and $c_T\in\{10,20,50\}$ separately. For each combination, both methods used the same $K$ times $t_k=kT/K$ with $T=c_T/\sqrt p$. Within the training set, checkpoint selection used leave-one-out error to choose one of these times, and AWARE used the same residuals to estimate weights with $M=3$. The OLS benchmark used the minimum-norm slope fitted to the centered training data.

\subsection{Leave-One-Out Residuals with a Refitted Intercept}\label{supp:real-data-intercept}
Consider one outer training set of size $n_{\rm tr}>1$, and write
\[
 \boldsymbol{X}_{c,i}=\boldsymbol{X}_i-\overline{\boldsymbol{X}},\qquad
 Y_{c,i}=Y_i-\overline Y,\qquad
 \mat S_c=\frac{\mat X_c^\top\mat X_c}{n_{\rm tr}},\qquad
 \boldsymbol{F}_c=\frac{\mat X_c^\top\boldsymbol{Y}_c}{n_{\rm tr}},
\]
where the bars denote training means, $\mat X_c$ has rows $\boldsymbol{X}_{c,i}^\top$, and $\boldsymbol{Y}_c=(Y_{c,i})_{i=1}^{n_{\rm tr}}$. The full-training slope is $\widehat{\boldsymbol{\beta}}_{c,t}=g_t(\mat S_c)\boldsymbol{F}_c$, and the prediction at a new vector $\boldsymbol{x}$ is
\[
 \widehat f_t(\boldsymbol{x})=\overline Y+
 (\boldsymbol{x}-\overline{\boldsymbol{X}})^\top
 \widehat{\boldsymbol{\beta}}_{c,t}.
\]
For the deleted fit, recompute both means on the remaining observations and retain the denominator $n_{\rm tr}$ in the quadratic loss, as in the main-text deletion convention. The resulting centered Gram matrix and forcing vector are
\begin{equation}\label{eq:real-data-centered-delete}
 \mat S_{c,-i}=\mat S_c-
 \frac{\boldsymbol{X}_{c,i}\boldsymbol{X}_{c,i}^\top}{n_{\rm tr}-1},\qquad
 \boldsymbol{F}_{c,-i}=\boldsymbol{F}_c-
 \frac{\boldsymbol{X}_{c,i}Y_{c,i}}{n_{\rm tr}-1}.
\end{equation}
To verify these identities, note that the centered training rows and responses sum to zero. Removing observation $i$ shifts the predictor mean by $-\boldsymbol{X}_{c,i}/(n_{\rm tr}-1)$ and the response mean by $-Y_{c,i}/(n_{\rm tr}-1)$. Expanding the recentered sums of products gives \eqref{eq:real-data-centered-delete}. The held-out predictor and response relative to these deleted means are $n_{\rm tr}/(n_{\rm tr}-1)$ times their full-training centered values. Consequently the exact deleted residual is
\begin{equation}\label{eq:real-data-centered-residual}
 e_i(t)=\frac{n_{\rm tr}}{n_{\rm tr}-1}
 \left\{Y_{c,i}-\boldsymbol{X}_{c,i}^\top
 g_t(\mat S_{c,-i})\boldsymbol{F}_{c,-i}\right\}.
\end{equation}
At $t=0$, this reduces to $n_{\rm tr}Y_{c,i}/(n_{\rm tr}-1)$, the residual from the deleted training-mean predictor.

The update in \eqref{eq:real-data-centered-delete} has rank at most one, so the computation in Section~\ref{sec:rank-one} applies to the centered fit. For times $s$ and $t$ on the grid, the criterion matrix has entry $n_{\rm tr}^{-1}\sum_i e_i(s)e_i(t)$. Because the ensemble weights sum to one, averaging the checkpoint predictions preserves the training mean $\overline Y$. The recovery identity for the centered slopes therefore also gives the recursive prediction with the intercept restored.

\subsection{Prediction Errors and Percentage Gains}\label{supp:real-data-values}\label{supp:real-data-checks}
For each outcome and each pair $(c_T,K)$, we pool the held-out squared errors over all 611 participants within each repetition and divide their mean by the sample variance of the log-odds response. Let $S_b$ and $A_b$ be the resulting NMSEs for checkpoint selection and AWARE in repetition $b$, and let $\overline S$ and $\overline A$ be their means over the $B_{\rm cv}=20$ partitions. Tables~\ref{tab:adni} and~\ref{tab:adni-cd4t} report these means, their SEs (the sample standard deviation across partitions divided by $\sqrt{B_{\rm cv}}$), and the percentage gain $\widehat G=100(1-\overline A/\overline S)$. The corresponding OLS results are in Sections~\ref{sec:real-data-results} and~\ref{sec:real-data-cd4t}.

Figure~\ref{fig:adni-prediction} also shows the SE of the percentage gain. Because both methods use the same partitions, its paired delta-method SE is
\[
 \widehat{\operatorname{SE}}(\widehat G)
 =\left\{\frac{\sum_{b=1}^{B_{\rm cv}} U_b^2}{B_{\rm cv}(B_{\rm cv}-1)}\right\}^{1/2},
 \qquad
 U_b=100\left\{\frac{\overline A}{\overline S^2}(S_b-\overline S)
              -\frac{A_b-\overline A}{\overline S}\right\}.
\]
Pairing retains the covariance of the two errors within each partition. All SEs here describe variation across partitions of the observed participants.

\begin{table}[htbp]
\centering\small
\caption{Prediction of B-cell log-odds using $p=401$ methylation measurements. Entries are mean held-out NMSE (SE) over 20 five-fold partitions, with $T=c_T/\sqrt p$ and $M=3$. Gain is the percentage reduction in mean NMSE from checkpoint selection to AWARE.}\label{tab:adni}
\begin{tabular}{lrrr}
\toprule
Grid size & Selection & AWARE & Gain (\%) \\
\midrule
\multicolumn{4}{l}{\emph{Fixed $c_T=10$, $M=3$}} \\
$K=5$ & 0.4631 (0.0006) & 0.3813 (0.0009) & 17.66 \\
$K=10$ & 0.4631 (0.0006) & 0.3808 (0.0009) & 17.77 \\
$K=20$ & 0.4631 (0.0006) & 0.3806 (0.0009) & 17.81 \\
$K=50$ & 0.4631 (0.0006) & 0.3806 (0.0009) & 17.81 \\
\midrule
\multicolumn{4}{l}{\emph{Fixed $c_T=20$, $M=3$}} \\
$K=5$ & 0.3691 (0.0007) & 0.3317 (0.0010) & 10.12 \\
$K=10$ & 0.3691 (0.0007) & 0.3309 (0.0010) & 10.36 \\
$K=20$ & 0.3691 (0.0007) & 0.3303 (0.0010) & 10.52 \\
$K=50$ & 0.3691 (0.0007) & 0.3298 (0.0010) & 10.64 \\
\midrule
\multicolumn{4}{l}{\emph{Fixed $c_T=50$, $M=3$}} \\
$K=5$ & 0.3067 (0.0009) & 0.2916 (0.0012) & 4.92 \\
$K=10$ & 0.3067 (0.0009) & 0.2906 (0.0012) & 5.23 \\
$K=20$ & 0.3067 (0.0009) & 0.2905 (0.0012) & 5.27 \\
$K=50$ & 0.3067 (0.0009) & 0.2905 (0.0012) & 5.27 \\
\bottomrule
\end{tabular}

\end{table}

\begin{table}[htbp]
\centering\small
\caption{Prediction of CD4 T-cell log-odds using $p=348$ methylation measurements. Entries are mean held-out NMSE (SE) over 20 five-fold partitions, with $T=c_T/\sqrt p$ and $M=3$. Gain is the percentage reduction in mean NMSE from checkpoint selection to AWARE.}\label{tab:adni-cd4t}
\begin{tabular}{lrrr}
\toprule
Grid size & Selection & AWARE & Gain (\%) \\
\midrule
\multicolumn{4}{l}{\emph{Fixed $c_T=10$, $M=3$}} \\
$K=5$ & 0.2460 (0.0005) & 0.1993 (0.0005) & 18.97 \\
$K=10$ & 0.2460 (0.0005) & 0.1983 (0.0005) & 19.38 \\
$K=20$ & 0.2460 (0.0005) & 0.1975 (0.0005) & 19.71 \\
$K=50$ & 0.2460 (0.0005) & 0.1968 (0.0005) & 20.01 \\
\midrule
\multicolumn{4}{l}{\emph{Fixed $c_T=20$, $M=3$}} \\
$K=5$ & 0.1875 (0.0005) & 0.1655 (0.0005) & 11.73 \\
$K=10$ & 0.1875 (0.0005) & 0.1651 (0.0005) & 11.94 \\
$K=20$ & 0.1875 (0.0005) & 0.1651 (0.0005) & 11.98 \\
$K=50$ & 0.1875 (0.0005) & 0.1651 (0.0005) & 11.99 \\
\midrule
\multicolumn{4}{l}{\emph{Fixed $c_T=50$, $M=3$}} \\
$K=5$ & 0.1528 (0.0006) & 0.1448 (0.0006) & 5.22 \\
$K=10$ & 0.1528 (0.0006) & 0.1445 (0.0006) & 5.40 \\
$K=20$ & 0.1528 (0.0006) & 0.1444 (0.0006) & 5.46 \\
$K=50$ & 0.1528 (0.0006) & 0.1445 (0.0006) & 5.44 \\
\bottomrule
\end{tabular}

\end{table}

\end{document}